\documentclass{article} 
\usepackage{iclr2027_conference,times}

\usepackage{amsmath,amsfonts,bm}

\def\eqref#1{equation~\ref{#1}}

\def\1{\bm{1}}

\DeclareMathAlphabet{\mathsfit}{\encodingdefault}{\sfdefault}{m}{sl}
\SetMathAlphabet{\mathsfit}{bold}{\encodingdefault}{\sfdefault}{bx}{n}

\newcommand{\E}{\mathbb{E}}

\newcommand{\R}{\mathbb{R}}

\newcommand{\Var}{\mathrm{Var}}

\newcommand{\Cov}{\mathrm{Cov}}

\PassOptionsToPackage{numbers,square,sort&compress}{natbib}
\usepackage{hyperref}
\usepackage{url}

\usepackage[utf8]{inputenc} 
\usepackage[T1]{fontenc}    
\usepackage{hyperref}       
\hypersetup{hidelinks}
\usepackage{url}            
\usepackage{amsfonts}       
\usepackage{nicefrac}       
\usepackage{microtype}      
\usepackage{amsmath,amssymb,amsthm,bm}
\usepackage[capitalise]{cleveref}
\renewcommand{\eqref}[1]{\cref{#1}}
\usepackage{enumerate}
\usepackage[ruled,lined]{algorithm2e}
\usepackage{tikz}
\usetikzlibrary{shapes.geometric, arrows.meta, positioning, backgrounds, fit, calc, shapes, arrows, arrows.meta,positioning,decorations.pathmorphing, decorations.markings,calc,backgrounds,fit,shapes.geometric, patterns, decorations.pathreplacing}
\usepackage{subcaption}
\usepackage{makecell}

\newcommand{\bLambda}{\boldsymbol{\Lambda}}
\newcommand{\PL}{\mathbf P_{\boldsymbol{\Lambda}}}
\newcommand{\QL}{\mathbf Q_{\boldsymbol{\Lambda}}}

\usepackage{booktabs}
\usepackage{multirow}
\usepackage{array}
\usepackage{graphicx}
\usepackage{adjustbox}
\usepackage{capt-of} 
\usepackage{siunitx}
\usepackage[table]{xcolor}
\usepackage{colortbl}

\colorlet{blue}{black}

\providecolor{ink}{RGB}{30,30,30}
\providecolor{muted}{RGB}{90,90,90}
\providecolor{tealL}{RGB}{102,194,165}
\providecolor{gray2}{gray}{0.75}

\newcommand{\pmnum}[2]{\ensuremath{\num{#1} \pm \num{#2}}}

\newcommand{\revision}[1]{#1}

\title{Probabilistic End-to-End Hierarchical \\ Forecasting with Conditional Flow Matching}

\author{%
  \normalfont
  \parbox[t]{\dimexpr\textwidth-2\tabcolsep\relax}{%
    \centering
    \begin{tabular*}{\linewidth}[t]{@{\extracolsep{\fill}}ccc@{}}
      \textbf{Gabriel della Maggiora}\textsuperscript{3}\thanks{Equal contribution.} &
      \textbf{Glenn Anta Bucagu}\textsuperscript{1}\footnotemark[1]\kern.45em\thanks{Work done while at Amazon.} &
      \textbf{Filippo Fedeli}\textsuperscript{3} \\
      \small\texttt{gedella@amazon.com} &
      \small\texttt{gbucagu@iis.ee.ethz.ch} &
      \small\texttt{filfedel@amazon.com} \\[7pt]
      \textbf{Nicholas Richardson}\textsuperscript{3} &
      \textbf{Deniz Gunduz}\textsuperscript{2}\footnotemark[2] &
      \textbf{I\~naki Estella Aguerri}\textsuperscript{3} \\
      \small\texttt{nchls@amazon.com} &
      \small\texttt{d.gunduz@imperial.ac.uk} &
      \small\texttt{iaguerri@amazon.com}
    \end{tabular*}\\[9pt]
    \small
    \textsuperscript{1}\,ETH Integrated Systems Laboratory,
      Department of Information Technology and Electrical Engineering\\
    \textsuperscript{2}\,Imperial College London,
      Dept of Electrical and Electronic Engineering\\
    \textsuperscript{3}\,Amazon\strut
  }%
}

\iclrfinalcopy
\begin{document}

\maketitle
\lhead{Preprint}

\begin{abstract}
Probabilistic forecasting in hierarchical settings requires generating distributions over future trajectories that satisfy strict aggregation constraints while capturing complex uncertainty. We propose Hierarchical Conditional Flow Matching (HCFM), an end-to-end framework in which future trajectories are generated by integrating a continuous-time dynamical system that combines a learnable residual flow with explicit terms for past consistency and hierarchical coherence. The framework supports two complementary instantiations: projected dynamics that preserve sample-wise coherence throughout integration, and soft-guided dynamics with exact endpoint reconciliation. In both cases, HCFM produces individually coherent forecast samples without committing to a fixed parametric output family. \revision{Across six public benchmarks, a single configuration (HCFM-UNet) attains the lowest mean overall scaled Continuous Ranked Probability Score (sCRPS) on four of the six datasets we tested, while being comparable to the previous state-of-the-art in the rest, achieving an average relative reduction of 13.4\% against CLOVER across all six datasets and competitive point-forecast accuracy.}

\end{abstract}

\section{Introduction}
\label{sec:introduction}

Many applications in industry require forecasts at multiple levels of granularity simultaneously. A retailer plans inventory at the product, category and store level; an energy operator balances load across substations, regions and the national grid; a transport authority allocates capacity from individual routes up to the network level. In all these cases, the quantities of interest are connected through known aggregation relations: the category forecast must equal the sum of its constituent products, the regional load must equal the sum of its substations, and so on. A forecast that violates these relations is called incoherent, and incoherent forecasts can lead to contradictory plans. Hierarchical forecasting addresses this problem: given a collection of time series organized by an aggregation structure, produce forecasts that are coherent; that is, they satisfy aggregation constraints at every forecast horizon \citep{hyndman2011optimal, athanasopoulos2024forecast}.

The classical approach decouples forecasting from coherence. A base model generates independent forecasts for each series, and a reconciliation step projects the result onto the coherent subspace \citep{hyndman2011optimal, wicker2019mint}. While this simple and modular approach produces coherent point estimates, it is fundamentally limited when the goal is probabilistic forecasting; that is, when we want to identify the range of plausible futures and quantify their likelihoods. While reconciling a point forecast is a simple linear projection, reconciling a full predictive distribution is intrinsically harder, as projecting individual samples can distort the learned uncertainty structure.

Recent end-to-end probabilistic methods \citep{rangapuram2021e2e,olivares2023dpmn,olivares2024clover,utkarsh2025probharde2e} enforce coherence within the forecasting model rather than relying on a separate reconciliation stage. However, they often do so through explicit parametric assumptions on the predictive distribution. HierE2E \citep{rangapuram2021e2e}, for example, draws samples from independent Gaussian marginals and reconciles them through a projection step, while CLOVER \citep{olivares2024clover} imposes a multivariate Gaussian factor model to obtain coherence by construction. These choices are effective, but they restrict the class of forecast distributions that can be represented and may be poorly matched to settings with heavy tails, multimodality, or complex temporal dependence.

Generative models provide a natural alternative because they represent the predictive law through a learned sampling mechanism rather than a fixed parametric output family \citep{gouttes2021probabilistic,goodfellow2020generative}. This gives them greater flexibility, but the resulting distribution is implicit: moments, quantiles, dependence structure, and scoring-rule estimates must be recovered from generated samples rather than read off from closed-form parameters \citep{diggle1984monte,cranmer2020frontier}. In hierarchical forecasting, this suggests viewing the task as conditional generation: given the observed past of a multivariate time series, generate future trajectories that follow the conditional predictive distribution and satisfy the aggregation constraints. This viewpoint recasts probabilistic hierarchical forecasting as a structured inverse problem, where past values are the partial observation, future values are the unknown trajectory, and coherence is a hard linear constraint that every generated solution must satisfy.

Continuous-time generative frameworks are well-suited to this formulation. Diffusion-style generators have shown strong performance in forecasting \citep{su2025diffusion}, but they can struggle in limited-data regimes often experienced in hierarchical forecasting, where overfitting and performance deterioration are common \citep{moon2022finetuningdiffusion,zhang_mixed-type_2024}. This motivates a different design choice: enforcing structural constraints directly within the generative process rather than after sampling or through restrictive parameterizations. We therefore seek an end-to-end conditional generator that preserves the flexibility of sample-based modeling while enforcing past consistency and hierarchical coherence within the generation dynamics.

We propose Hierarchical Conditional Flow Matching (HCFM), an end-to-end framework for coherent probabilistic hierarchical forecasting. HCFM combines a learned trajectory generator, an $L_1$ objective for robust training, and explicit past-consistency and coherence mechanisms. This modular formulation supports full-hierarchy generation and reduced HCFM configurations.

Our main contributions are:
\begin{enumerate}
    \item We introduce HCFM, a flow-matching framework for coherent probabilistic hierarchical forecasting, combining an $L_1$ objective for robust training with a past--future trajectory formulation anchored to the observed history.

    \item We develop soft-guided dynamics with exact endpoint reconciliation and projected-residual dynamics that preserve forecast-horizon coherence throughout sampling.

    \item Across six benchmarks, HCFM-UNet \textcolor{blue}{achieves large sCRPS gains on three datasets, comparable results to CLOVER on \texttt{Labour} and \texttt{Favorita}}, and competitive relSE and per-level scores. Several reduced HCFM configurations retain lower mean sCRPS than the previous state of the art in hierarchical forecasting.
\end{enumerate}

\section{Related Work}
\label{sec:related-work}

Work on coherent probabilistic hierarchical forecasting can be grouped into several broad families. One line of research aims to produce coherent forecast distributions within a single trainable model. HierE2E \citep{rangapuram2021e2e} generates Gaussian forecasts and enforces coherence through a differentiable orthogonal projection at the output layer. CLOVER \citep{olivares2024clover} instead achieves coherence by construction through a multivariate Gaussian factor model defined at the bottom level and aggregated upward. ProbHardE2E \citep{utkarsh2025probharde2e} extends this perspective to a differentiable layer acting on distribution parameters and can accommodate nonlinear constraints. Related approaches include deep Poisson mixture networks \citep{olivares2023dpmn} and top-down probabilistic decompositions \citep{das23b}. \revision{PROFHiT \citep{Profhit} uses a functional neural process to produce conditional Gaussian forecasts for each node, refines them using information across nodes, and augments its variational training objective with a soft distributional consistency penalty. This tolerates datasets whose observations violate the hierarchy, but its forecasts need not be coherent, and the penalty treats sibling series as independent.} These methods avoid post-hoc reconciliation, but coherence remains tied to a prescribed parametric family, most often Gaussian or a simple mixture model. 

\revision{Closer to our work are end-to-end models that replace parametric outputs with normalizing flows. Hier-Transformer-CNF/FRT \citep{wang2022hiertransformercnf,FRT} conditions a RealNVP flow on all-level forecasts from a transformer, while NeuralReconciler \citep{NeuralReconciler} applies RealNVP to a recurrent model and uses attention to map all-level samples to the bottom level. Unlike these autoregressive, coupling-layer approaches where coherence is imposed only via final aggregation, HCFM generates the full trajectory jointly via simulation-free flow matching and enforces coherence within the generative dynamics.}

A second family follows the classical reconciliation paradigm, in which base forecasts are first produced and then projected onto the coherent subspace \citep{hyndman2011optimal, wicker2019mint, athanasopoulos2024forecast}. These methods are principled for point forecasting, but they separate forecasting from reconciliation. As a result, the effect of the projection on uncertainty is difficult to characterize, and the framework is naturally better suited to coherent point forecasts than to coherent forecast distributions \citep{panagiotelis2023_survey}.

A third direction uses generative forecasting models based on diffusion, score matching, and continuous-time flows \citep{su2025diffusion, rasul21a, shen2023timediff, tong2023cfm, kollovieh2025tsflow}. These models provide flexible conditional generators, but do not by themselves account for hierarchical structure. Related constrained-generation methods therefore impose hard constraints at inference time: diffusion posterior sampling applies gradient-based measurement corrections \citep{chung2022dps}, while PCFM and ECI sampling constrain pretrained flows through continuous corrections or alternating extrapolation, correction, and interpolation steps \citep{utkarsh2025pcfm, cheng2024eci}. This strategy is effective, but assumes a strong pretrained generator and can be problematic in the limited-data regimes common to organisation-, region-, or hierarchy-specific forecasting.

\section{Problem Setup}
\label{sec:problem_setup}

Hierarchical and grouped time series arise when measured quantities aggregate across a known structure. We consider a fixed hierarchy with $D$ series and a total trajectory length $L=T+H$, which combines a past context window of length $T$ and a forecast horizon of length $H$. Let $\widetilde{\mathbf{Y}}_{\mathrm{past}}\in\mathbb{R}^{D\times T}$ denote the fixed, observed historical data.

We formulate our generative problem over a full reconstructed trajectory state:
\[
\mathbf{X}
=
\big[\mathbf{Y}_{\mathrm{past}},\mathbf{Y}_{\mathrm{future}}\big]
\in\mathbb{R}^{D\times L},
\qquad
\mathbf{X}_{1:T}:=\mathbf{X}_{[:,1:T]},
\quad
\mathbf{X}_{T+1:L}:=\mathbf{X}_{[:,T+1:L]}.
\]
Here, $\mathbf{Y}_{\mathrm{future}}\in\mathbb{R}^{D\times H}$ represents the generated forecast, and $\mathbf{Y}_{\mathrm{past}}\in\mathbb{R}^{D\times T}$ is an auxiliary reconstruction anchored to the observed history $\widetilde{\mathbf{Y}}_{\mathrm{past}}$ by the past-consistency term. This term corrects model and solver drift. Co-evolving both blocks provides an inductive bias for learning past--future dependence (Appendix~\ref{app:past_future_cogeneration}). Conditioning and coherence are independent choices: a fixed past block also supports either coherence mechanism. We write $\mathbf{x}_\ell\in\mathbb{R}^D$ for the $\ell$-th column of $\mathbf{X}$.

\subsection{Hierarchy and Coherence}

Coherence is a linear constraint defined by the hierarchy's aggregation relations. Let $\mathcal{C}\subseteq\mathbb{R}^D$ denote the coherent subspace induced by the hierarchy, and let $\mathbf{P}\in\mathbb{R}^{D\times D}$ be a projector onto $\mathcal{C}$. We write $\mathbf{Q}:=\mathbf{I}-\mathbf{P}$ for the complementary projector, so that $\mathbf{P}\mathbf{z}$ is coherent and $\mathbf{Q}\mathbf{z}$ is the incoherent residual of any series vector $\mathbf{z}\in\mathbb{R}^D$. A trajectory is coherent if and only if it is coherent at every time step,
\[
\mathbf{Q}\mathbf{x}_\ell=\mathbf{0}
\quad \forall \ell\in\{1,\dots,L\},
\qquad
\text{equivalently}
\qquad
\mathbf{Q}\mathbf{X}=\mathbf{0}.
\]
In our experiments, $\mathbf{P}$ is the bottom-up projector, which enforces coherence by summing bottom-level series up the hierarchy \citep{BottomUpReco}. The generative dynamics act on per-series normalized trajectories
$\boldsymbol{\Lambda}^{-1}\mathbf X$, where
$\boldsymbol{\Lambda}=\operatorname{diag}(s_1,\dots,s_D)$ holds scales estimated from the
observed context. In these coordinates we use
$\mathbf P_{\boldsymbol{\Lambda}}:=\boldsymbol{\Lambda}^{-1}\mathbf P\boldsymbol{\Lambda}$ and
$\mathbf Q_{\boldsymbol{\Lambda}}:=\mathbf I-\mathbf P_{\boldsymbol{\Lambda}}$; since
$\mathbf Q_{\boldsymbol{\Lambda}}(\boldsymbol{\Lambda}^{-1}\mathbf X)=\boldsymbol{\Lambda}^{-1}\mathbf Q\mathbf X$,
coherence in normalized coordinates is exactly coherence in original units
(Appendix~\ref{app:coherence_projectors}). From Section~\ref{sec:method} on, $\mathbf X$,
$\widetilde{\mathbf X}$ and $\widetilde{\mathbf Y}^{\mathrm{past}}$ denote normalized quantities.

\subsection{Hierarchical Reconstruction as an Inverse Problem}

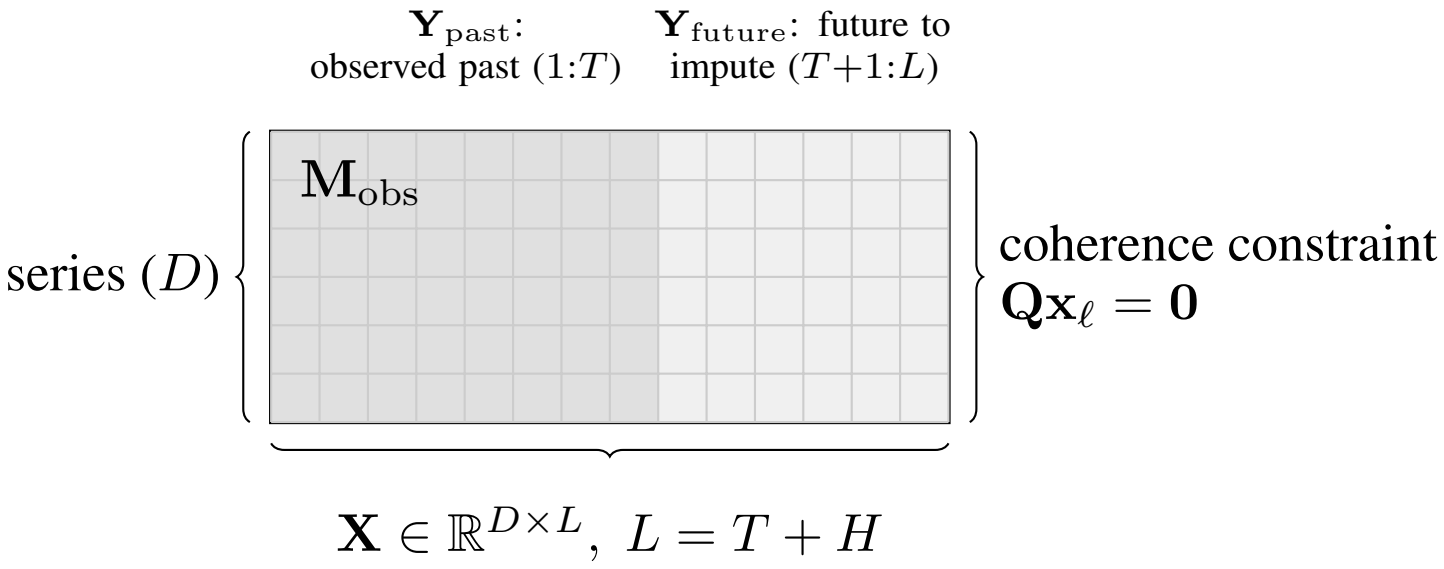
\begin{figure}
    \centering
\begin{tikzpicture}[x=0.32cm,y=0.32cm,>=Latex]
  \def\D{6}   
  \def\L{14}  
  \def\T{8}   

  \pgfmathsetmacro{\Tc}{\T/2}
  \pgfmathsetmacro{\Fc}{\T+(\L-\T)/2}

  \draw[thick] (0,0) rectangle (\L,\D);

  \fill[blue!12] (0,0) rectangle (\T,\D);
  \fill[gray!12] (\T,0) rectangle (\L,\D);

  \draw[step=1,gray!40] (0,0) grid (\L,\D);

  \node[anchor=south,align=center,font=\scriptsize,text width=2.7cm] at (\Tc,\D+0.55) {$\mathbf{Y}_{\mathrm{past}}$: \\observed past ($1{:}T$)};
  \node[anchor=south,align=center,font=\scriptsize,text width=2.7cm] at (\Fc,\D+0.55) {$\mathbf{Y}_{\mathrm{future}}$: future to impute ($T{+}1{:}L$)};

  \draw[decorate,decoration={brace,raise=4pt}]
    (0,0) -- (0,\D)
    node[midway,left=6pt] {series ($D$)};
  \draw[decorate,decoration={brace,mirror,raise=4pt}]
    (0,0) -- (\L,0);

  \node[anchor=north west,text=blue!60!black] at (0.2,\D-0.2) {$\mathbf{M}_{\mathrm{obs}}$};

  \draw[decorate,decoration={brace,mirror,raise=4pt}]
    (\L,0) -- (\L,\D)
    node[midway,right=6pt,align=left] {coherence constraint\\$\mathbf{Q}\mathbf{x}_\ell=\mathbf{0}$};

  \node[anchor=north] at (\L/2,-1.35) {$\mathbf{X}\in\mathbb{R}^{D\times L},\; L=T+H$};
\end{tikzpicture}
    \caption{Hierarchical reconstruction task. We observe a past segment (first $T$ columns) and must impute the future (last $H$ columns) while enforcing coherence at every time step.}
    \label{fig:inv-task}
\end{figure}

We treat forecasting as trajectory imputation under coherence constraints. The first $T$ columns of $\mathbf{X}$ should agree with the observed context $\widetilde{\mathbf{Y}}_{\mathrm{past}}$, while the final $H$ columns are unobserved and must be generated. To express the observation model over the full trajectory, define
\[
\widetilde{\mathbf{X}}
=
\big[\widetilde{\mathbf{Y}}_{\mathrm{past}},\mathbf{0}_{D\times H}\big],
\qquad
\mathbf{M}_{\mathrm{obs}}
=
\big[\mathbf{1}_{D\times T},\mathbf{0}_{D\times H}\big]
\in\{0,1\}^{D\times L}.
\]
The data-consistency term is
\[
\big\|
\mathbf{M}_{\mathrm{obs}}\odot(\mathbf{X}-\widetilde{\mathbf{X}})
\big\|_F^2
=
\big\|
\mathbf{X}_{1:T}-\widetilde{\mathbf{Y}}_{\mathrm{past}}
\big\|_F^2,
\]
where $\odot$ denotes entry-wise multiplication. Figure~\ref{fig:inv-task} illustrates this formulation.

Combining data consistency with coherence gives the point-estimate reconstruction problem
\begin{equation}
    \min_{\mathbf{X}\in\mathbb{R}^{D\times L}}
    \big\|
    \mathbf{M}_{\mathrm{obs}}\odot(\mathbf{X}-\widetilde{\mathbf{X}})
    \big\|_F^2
    \qquad
    \text{s.t.}
    \qquad
    \mathbf{Q}\mathbf{X}=\mathbf{0}.
    \label{eq:inverse_problem_fro}
\end{equation}

The objective enforces agreement with the observed past, while the constraint enforces exact hierarchical coherence at every time index. In forecasting, exact coherence is typically required on the generated future block; here, it is imposed on the full concatenated trajectory used for generation.

In the probabilistic setting, we adopt a sample-wise notion of coherence. A forecast distribution $\pi$ over concatenated trajectories is coherent if
\[
\pi\big(
\{\mathbf{X}\in\mathbb{R}^{D\times L}:\mathbf{Q}\mathbf{X}=\mathbf{0}\}
\big)=1,
\]
so that every generated trajectory is coherent at every time step. The problem in \eqref{eq:inverse_problem_fro} is ill-posed because many future blocks can be consistent with the same observed context and coherence constraints. Our goal is therefore to sample
\[
\mathbf{X}
=
\big[
\mathbf{Y}_{\mathrm{past}},
\mathbf{Y}_{\mathrm{future}}
\big]
\sim
\pi(\mathbf{X}\mid\widetilde{\mathbf{Y}}_{\mathrm{past}}),
\]
and use the generated future block $\mathbf{X}_{T+1:L}$ as a draw from the forecast distribution.
\section{Method}
\label{sec:method}


\definecolor{cPast}{HTML}{0C7B5F}
\definecolor{cPastLight}{HTML}{D4EFDF}
\definecolor{cFuture}{HTML}{1565C0}
\definecolor{cFutureLight}{HTML}{DBEAF9}
\definecolor{cResidual}{HTML}{6A3EC4}
\definecolor{cResidualLight}{HTML}{E8DFF6}
\definecolor{cCoherence}{HTML}{D84315}
\definecolor{cConsist}{HTML}{0C7B5F}
\definecolor{cPlane}{HTML}{8E79CC}
\definecolor{cGray}{HTML}{666666}
\definecolor{cLightGray}{HTML}{F2F1ED}
\definecolor{cTrainBorder}{HTML}{8C7A6B}
\definecolor{cTrainFill}{HTML}{F5F0EB}
\definecolor{cInfBorder}{HTML}{5F6B7A}
\definecolor{cInfFill}{HTML}{ECF0F5}

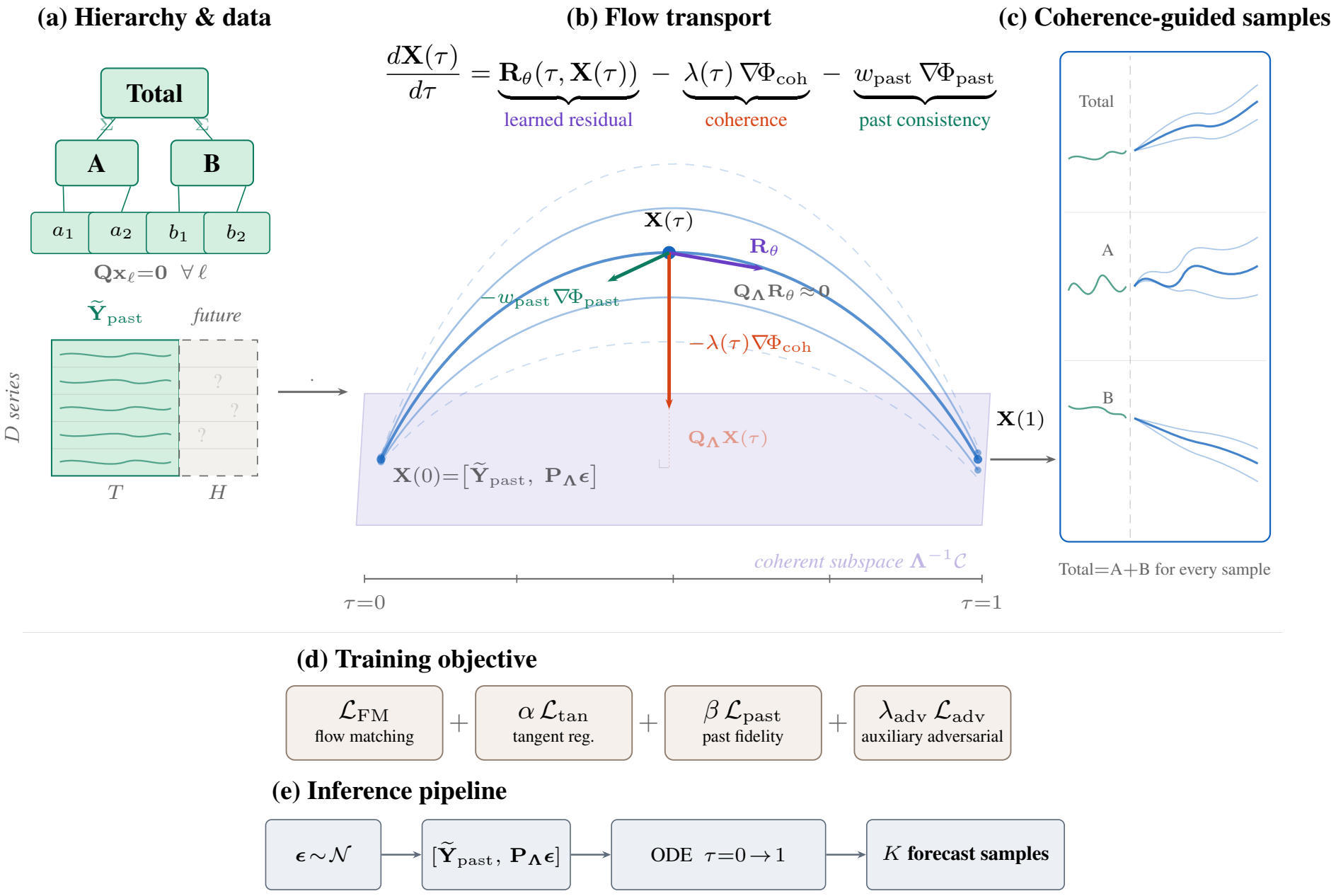
\begin{figure*}[!ht]
\centering
\resizebox{0.9\textwidth}{!}{%
\begin{tikzpicture}[
    >=Stealth,
    every node/.style={font=\small},
  ]

  \node[font=\small\bfseries] at (1.1,6.8) {(a) Hierarchy \& data};
  \node[font=\small\bfseries] at (7.35,6.8) {(b) Flow transport};
  \node[font=\small\bfseries] at (13.37,6.8) {(c) Coherence-guided samples};

  \node[anchor=center, inner sep=0pt] at (7.6,5.95) {%
    $\displaystyle\frac{d\mathbf{X}(\tau)}{d\tau}
      = \underbrace{\mathbf{R}_\theta(\tau,\mathbf{X}(\tau))}_{\color{cResidual}\text{\scriptsize learned residual}}
      \;-\; \underbrace{\lambda(\tau)\,\nabla\!\Phi_{\mathrm{coh}}}_{\color{cCoherence}\text{\scriptsize coherence}}
      \;-\; \underbrace{w_{\mathrm{past}}\,\nabla\!\Phi_{\mathrm{past}}}_{\color{cConsist}\text{\scriptsize past consistency}}$};

  \node[draw=cPast, fill=cPastLight, rounded corners=2pt,
    minimum width=13mm, minimum height=6mm, line width=0.5pt,
    font=\footnotesize\bfseries] (root) at (1.1,5.9) {Total};
  \node[draw=cPast, fill=cPastLight, rounded corners=2pt,
    minimum width=10mm, minimum height=5.5mm, line width=0.5pt,
    font=\footnotesize\bfseries] (A) at (0.4,5.05) {A};
  \node[draw=cPast, fill=cPastLight, rounded corners=2pt,
    minimum width=10mm, minimum height=5.5mm, line width=0.5pt,
    font=\footnotesize\bfseries] (B) at (1.8,5.05) {B};
  \node[draw=cPast, fill=cPastLight, rounded corners=1.5pt,
    minimum width=8mm, minimum height=5mm, line width=0.4pt,
    font=\scriptsize] (a1) at (0.0,4.2) {$a_1$};
  \node[draw=cPast, fill=cPastLight, rounded corners=1.5pt,
    minimum width=8mm, minimum height=5mm, line width=0.4pt,
    font=\scriptsize] (a2) at (0.7,4.2) {$a_2$};
  \node[draw=cPast, fill=cPastLight, rounded corners=1.5pt,
    minimum width=8mm, minimum height=5mm, line width=0.4pt,
    font=\scriptsize] (b1) at (1.4,4.2) {$b_1$};
  \node[draw=cPast, fill=cPastLight, rounded corners=1.5pt,
    minimum width=8mm, minimum height=5mm, line width=0.4pt,
    font=\scriptsize] (b2) at (2.1,4.2) {$b_2$};

  \draw[cPast, line width=0.4pt] (root.south west) ++(0.18,0) -- (A.north);
  \draw[cPast, line width=0.4pt] (root.south east) ++(-0.18,0) -- (B.north);
  \draw[cPast, line width=0.4pt] (A.south west) ++(0.1,0) -- (a1.north);
  \draw[cPast, line width=0.4pt] (A.south east) ++(-0.1,0) -- (a2.north);
  \draw[cPast, line width=0.4pt] (B.south west) ++(0.1,0) -- (b1.north);
  \draw[cPast, line width=0.4pt] (B.south east) ++(-0.1,0) -- (b2.north);

  \node[font=\tiny, cPast, opacity=0.6] at (0.52,5.52) {$\Sigma$};
  \node[font=\tiny, cPast, opacity=0.6] at (1.68,5.52) {$\Sigma$};

  \node[font=\scriptsize, cGray] at (1.05, 3.7)
    {$\mathbf{Q}\mathbf{x}_\ell{=}\mathbf{0}\;\;\forall\,\ell$};

  \fill[cPastLight] (-0.15,1.25) rectangle (1.4,2.9);
  \draw[cPast, line width=0.5pt] (-0.15,1.25) rectangle (1.4,2.9);
  \fill[cLightGray] (1.4,1.25) rectangle (2.35,2.9);
  \draw[cGray, line width=0.4pt, dashed] (1.4,1.25) rectangle (2.35,2.9);

  \foreach \y in {1.58, 1.91, 2.24, 2.57} {
    \draw[cGray, line width=0.12pt, opacity=0.2] (-0.15,\y) -- (2.35,\y);
  }

  \draw[cPast, line width=0.55pt, opacity=0.65]
    (-0.05,2.72) .. controls (0.2,2.78) and (0.5,2.64) .. (0.75,2.72)
    .. controls (0.95,2.78) and (1.15,2.66) .. (1.3,2.72);
  \draw[cPast, line width=0.55pt, opacity=0.65]
    (-0.05,2.40) .. controls (0.25,2.33) and (0.55,2.47) .. (0.8,2.39)
    .. controls (1.0,2.33) and (1.2,2.45) .. (1.3,2.40);
  \draw[cPast, line width=0.55pt, opacity=0.65]
    (-0.05,2.07) .. controls (0.2,2.13) and (0.5,1.99) .. (0.75,2.07)
    .. controls (0.95,2.13) and (1.15,2.01) .. (1.3,2.07);
  \draw[cPast, line width=0.55pt, opacity=0.65]
    (-0.05,1.75) .. controls (0.25,1.69) and (0.55,1.81) .. (0.8,1.74)
    .. controls (1.0,1.69) and (1.2,1.80) .. (1.3,1.75);
  \draw[cPast, line width=0.55pt, opacity=0.65]
    (-0.05,1.42) .. controls (0.2,1.48) and (0.5,1.34) .. (0.75,1.42)
    .. controls (0.95,1.48) and (1.15,1.36) .. (1.3,1.42);

  \node[font=\scriptsize, cGray, opacity=0.25] at (1.87,2.40) {?};
  \node[font=\scriptsize, cGray, opacity=0.25] at (1.67,1.75) {?};
  \node[font=\scriptsize, cGray, opacity=0.25] at (2.07,2.05) {?};

  \node[font=\scriptsize, cPast, anchor=south] at (0.63,2.95)
    {$\widetilde{\mathbf{Y}}_{\mathrm{past}}$};
  \node[font=\scriptsize\itshape, cGray, anchor=south] at (1.87,2.95)
    {future};
  \node[font=\scriptsize\itshape, cGray, rotate=90, anchor=south]
    at (-0.42,2.07) {$D$ series};
  \node[font=\scriptsize\itshape, cGray] at (0.63,1.05) {$T$};
  \node[font=\scriptsize\itshape, cGray] at (1.87,1.05) {$H$};

  \draw[-{Stealth[length=3.5pt]}, line width=0.7pt, cGray]
    (2.6,2.27) -- node[above, font=\tiny\itshape, cGray] {.} (3.45,2.27);

  \fill[cPlane, opacity=0.155]
    (3.55,0.65) -- (11.15,0.65) -- (11.25,2.25) -- (3.65,2.25) -- cycle;
  \draw[cPlane, line width=0.4pt, opacity=0.35]
    (3.55,0.65) -- (11.15,0.65) -- (11.25,2.25) -- (3.65,2.25) -- cycle;
  \node[font=\scriptsize\itshape, cPlane, opacity=0.55, anchor=north east]
    at (11.1,0.48) {coherent subspace $\bLambda^{-1}\mathcal{C}$};

  \draw[cGray, line width=0.5pt] (3.65,0.0) -- (11.15,0.0);
  \foreach \x in {3.65, 5.5, 7.4, 9.3, 11.15} {
    \draw[cGray, line width=0.4pt] (\x,0.05) -- (\x,-0.05);
  }
  \node[font=\scriptsize, cGray] at (3.65,-0.28) {$\tau{=}0$};
  \node[font=\scriptsize, cGray] at (11.15,-0.28) {$\tau{=}1$};

  \draw[cFuture, line width=1.0pt, opacity=0.72]
    (3.85,1.45) .. controls (5.5,4.8) and (9.2,4.8) .. (11.1,1.45);

  \draw[cFuture, line width=0.65pt, opacity=0.40]
    (3.85,1.48) .. controls (5.5,5.5) and (9.2,5.5) .. (11.1,1.53);
  \draw[cFuture, line width=0.65pt, opacity=0.40]
    (3.85,1.42) .. controls (5.5,4.1) and (9.2,4.1) .. (11.1,1.32);

  \draw[cFuture, line width=0.45pt, opacity=0.22, dashed]
    (3.85,1.50) .. controls (5.5,6.2) and (9.2,6.2) .. (11.1,1.60);
  \draw[cFuture, line width=0.45pt, opacity=0.22, dashed]
    (3.85,1.40) .. controls (5.5,3.4) and (9.2,3.4) .. (11.1,1.22);

  \node[font=\scriptsize, black, anchor=west, fill=none, fill opacity=0.6, inner sep=1pt] at (3.95,1.25)
    {$\mathbf{X}(0){=}\bigl[\widetilde{\mathbf{Y}}_{\mathrm{past}},\;\PL\bm{\epsilon}\bigr]$};

  \fill[cFuture, opacity=0.75] (3.85,1.45) circle (1.5pt);
  \fill[cFuture, opacity=0.45] (3.85,1.48) circle (1.2pt);
  \fill[cFuture, opacity=0.45] (3.85,1.42) circle (1.2pt);

  \fill[cFuture, opacity=0.80] (11.1,1.45) circle (1.5pt);
  \fill[cFuture, opacity=0.50] (11.1,1.53) circle (1.2pt);
  \fill[cFuture, opacity=0.50] (11.1,1.32) circle (1.2pt);

  \node[font=\scriptsize, black, anchor=south west] at (11.2,1.68)
    {$\mathbf{X}(1)$};

  \coordinate (xtau) at (7.35, 3.96); 
  \fill[cFuture] (xtau) circle (2.3pt);
  \node[font=\scriptsize, black, anchor=south] at (7.35,4.09) {$\mathbf{X}(\tau)$};

  \draw[-{Stealth[length=3.5pt, width=2.5pt]}, cResidual, line width=1.2pt]
    (xtau) -- ++(1.15, -0.2);
  \node[font=\scriptsize\itshape, cResidual, anchor=south west] at (8.2, 3.8)
    {$\mathbf{R}_\theta$};

  \draw[-{Stealth[length=3.5pt, width=2.5pt]}, cCoherence, line width=1.2pt]
    (xtau) -- ++(0.0, -1.9);
  \node[font=\scriptsize\itshape, cCoherence, anchor=north west] at (7.45, 3.1)
    {$-\lambda(\tau)\nabla\!\Phi_{\mathrm{coh}}$};

  \draw[-{Stealth[length=3.5pt, width=2.5pt]}, cConsist, line width=1.2pt]
    (xtau) -- ++(-0.75, -0.35);
  \node[font=\scriptsize\itshape, cConsist, anchor=east] at (6.9, 3.4)
    {$-w_{\mathrm{past}}\nabla\!\Phi_{\mathrm{past}}$};

  \draw[cCoherence, line width=0.3pt, densely dotted, opacity=0.40]
    (7.35, 2.06) -- (7.35, 1.35);
  \node[font=\tiny\itshape, cCoherence, opacity=0.50, anchor=west]
    at (7.45, 1.7) {$\QL\mathbf{X}(\tau)$};

  \node[font=\tiny\itshape, cGray, anchor=north west] at (8.0, 3.7)
    {$\QL\mathbf{R}_\theta\!\approx\!\mathbf{0}$};

  \draw[cGray, line width=0.25pt, opacity=0.3]
    (7.23, 1.45) -- (7.23, 1.35) -- (7.35, 1.35);  
  \draw[-{Stealth[length=3.5pt]}, line width=0.7pt, cGray]
    (11.25,1.45) -- (12.05,1.45);

  \fill[white] (12.1,0.45) rectangle (14.65,6.4);
  \draw[cFuture, line width=0.55pt, rounded corners=3pt]
    (12.1,0.45) rectangle (14.65,6.4);

  \draw[cGray, line width=0.3pt, densely dashed, opacity=0.35]
    (12.95,0.50) -- (12.95,6.35);

  \node[font=\tiny, cGray, anchor=east] at (12.88,5.8) {Total};
  \draw[cPast, line width=0.6pt, opacity=0.7]
    (12.2,5.1) .. controls (12.35,5.2) and (12.50,5.0) ..
    (12.65,5.15) .. controls (12.75,5.25) and (12.85,5.1) .. (12.9,5.2);
  \draw[cFuture, line width=0.75pt, opacity=0.80]
    (13.0,5.2) .. controls (13.3,5.35) and (13.6,5.55) ..
    (13.85,5.5) .. controls (14.1,5.45) and (14.35,5.7) .. (14.5,5.8);
  \draw[cFuture, line width=0.45pt, opacity=0.35]
    (13.0,5.2) .. controls (13.3,5.25) and (13.6,5.4) ..
    (13.85,5.35) .. controls (14.1,5.3) and (14.35,5.5) .. (14.5,5.58);
  \draw[cFuture, line width=0.45pt, opacity=0.35]
    (13.0,5.2) .. controls (13.3,5.45) and (13.6,5.7) ..
    (13.85,5.65) .. controls (14.1,5.6) and (14.35,5.9) .. (14.5,6.0);

  \node[font=\tiny, cGray, anchor=east] at (12.88,4.0) {A};
  \draw[cPast, line width=0.6pt, opacity=0.7]
    (12.2,3.5) .. controls (12.3,3.8) and (12.4,3.2) ..
    (12.55,3.6) .. controls (12.65,3.9) and (12.75,3.3) .. (12.9,3.55);
  \draw[cFuture, line width=0.75pt, opacity=0.80]
    (13.0,3.55) .. controls (13.2,3.85) and (13.4,3.3) ..
    (13.6,3.7) .. controls (13.8,4.0) and (14.0,3.5) .. (14.5,3.8);
  \draw[cFuture, line width=0.45pt, opacity=0.35]
    (13.0,3.55) .. controls (13.2,3.75) and (13.4,3.45) ..
    (13.6,3.5) .. controls (13.8,3.55) and (14.0,3.3) .. (14.5,3.45);
  \draw[cFuture, line width=0.45pt, opacity=0.35]
    (13.0,3.55) .. controls (13.2,3.95) and (13.4,3.5) ..
    (13.6,3.9) .. controls (13.8,4.2) and (14.0,3.8) .. (14.5,4.15);

  \node[font=\tiny, cGray, anchor=east] at (12.88,2.2) {B};
  \draw[cPast, line width=0.6pt, opacity=0.7]
    (12.2,2.1) .. controls (12.35,2.0) and (12.50,2.15) ..
    (12.65,2.05) .. controls (12.75,1.95) and (12.85,2.05) .. (12.9,1.95);
  \draw[cFuture, line width=0.75pt, opacity=0.80]
    (13.0,1.95) .. controls (13.25,1.85) and (13.55,1.7) ..
    (13.8,1.65) .. controls (14.05,1.6) and (14.3,1.5) .. (14.5,1.4);
  \draw[cFuture, line width=0.45pt, opacity=0.35]
    (13.0,1.95) .. controls (13.25,1.90) and (13.55,1.80) ..
    (13.8,1.78) .. controls (14.05,1.75) and (14.3,1.68) .. (14.5,1.58);
  \draw[cFuture, line width=0.45pt, opacity=0.35]
    (13.0,1.95) .. controls (13.25,1.80) and (13.55,1.58) ..
    (13.8,1.50) .. controls (14.05,1.42) and (14.3,1.3) .. (14.5,1.18);

  \draw[cGray, line width=0.15pt, opacity=0.15]
    (12.15,4.45) -- (14.6,4.45);
  \draw[cGray, line width=0.15pt, opacity=0.15]
    (12.15,2.65) -- (14.6,2.65);

  \node[font=\tiny, cGray, anchor=north] at (13.37,0.32)
    {Total${=}$A${+}$B for every sample};

  \draw[cGray, line width=0.2pt, opacity=0.2]
    (-0.5,-0.65) -- (14.8,-0.65);

  \node[font=\small\bfseries, anchor=west] at (2.7,-1.0) {(d) Training objective};

  \node[draw=cTrainBorder, fill=cTrainFill, rounded corners=3pt,
    minimum width=19mm, minimum height=9mm, line width=0.45pt,
    font=\footnotesize, align=center, inner sep=2pt]
    at (3.65,-1.75) {$\mathcal{L}_{\mathrm{FM}}$\\[-2pt]
    {\tiny flow matching}};
  \node[font=\small, cGray] at (4.8,-1.75) {$+$};
  \node[draw=cTrainBorder, fill=cTrainFill, rounded corners=3pt,
    minimum width=19mm, minimum height=9mm, line width=0.45pt,
    font=\footnotesize, align=center, inner sep=2pt]
    at (5.95,-1.75) {$\alpha\,\mathcal{L}_{\mathrm{tan}}$\\[-2pt]
    {\tiny tangent reg.}};
  \node[font=\small, cGray] at (7.1,-1.75) {$+$};
  \node[draw=cTrainBorder, fill=cTrainFill, rounded corners=3pt,
    minimum width=19mm, minimum height=9mm, line width=0.45pt,
    font=\footnotesize, align=center, inner sep=2pt]
    at (8.25,-1.75) {$\beta\,\mathcal{L}_{\mathrm{past}}$\\[-2pt]
    {\tiny past fidelity}};
  \node[font=\small, cGray] at (9.4,-1.75) {$+$};
  \node[draw=cTrainBorder, fill=cTrainFill, rounded corners=3pt,
    minimum width=19mm, minimum height=9mm, line width=0.45pt,
    font=\footnotesize, align=center, inner sep=2pt]
    at (10.55,-1.75) {$\lambda_{\mathrm{adv}}\,\mathcal{L}_{\mathrm{adv}}$\\[-2pt]
    {\tiny auxiliary adversarial}};

  \node[font=\small\bfseries, anchor=west] at (2.4,-2.6) {(e) Inference pipeline};

  \node[draw=cInfBorder, fill=cInfFill, rounded corners=2pt,
    minimum width=14mm, minimum height=8.5mm, line width=0.4pt,
    font=\scriptsize, inner sep=2pt]
    (noise) at (3.15,-3.35) {$\bm{\epsilon}\!\sim\!\mathcal{N}$};

  \node[draw=cInfBorder, fill=cInfFill, rounded corners=2pt,
    minimum width=18mm, minimum height=8.5mm, line width=0.4pt,
    font=\scriptsize, inner sep=2pt]
    (xinit) at (5.25,-3.35) {$[\widetilde{\mathbf{Y}}_{\mathrm{past}},\,\PL\bm{\epsilon}]$};

  \node[draw=cInfBorder, fill=cInfFill, rounded corners=2pt,
    minimum width=26mm, minimum height=8.5mm, line width=0.4pt,
    font=\scriptsize, inner sep=2pt]
    (ode) at (7.95,-3.35) {ODE $\;\tau{=}0\!\to\!1$};

  \node[draw=cInfBorder, fill=cInfFill, rounded corners=2pt,
    minimum width=24mm, minimum height=8.5mm, line width=0.4pt,
    font=\scriptsize\bfseries, inner sep=2pt]
    (outbox) at (10.95,-3.35) {$K$ forecast samples};

  \draw[-{Stealth[length=3pt, width=2.5pt]}, cInfBorder, line width=0.6pt]
    (noise.east) -- (xinit.west);
  \draw[-{Stealth[length=3pt, width=2.5pt]}, cInfBorder, line width=0.6pt]
    (xinit.east) -- (ode.west);
  \draw[-{Stealth[length=3pt, width=2.5pt]}, cInfBorder, line width=0.6pt]
    (ode.east) -- (outbox.west);

\end{tikzpicture}%
}
\caption{\textbf{Hierarchical Conditional Flow Matching (HCFM).}
\textbf{(a)}~A $D{=}7$ hierarchy ($\Sigma$: aggregation) enforces $\mathbf{Q}\mathbf{x}_\ell{=}\mathbf{0}$, with $T$ observed and $H$ forecast steps.
\textbf{(b)}~From $\mathbf{X}(0){=}[\widetilde{\mathbf{Y}}_{\mathrm{past}},\PL\bm{\epsilon}]$, transport toward the coherent subspace $\bLambda^{-1}\mathcal{C}$ combines a tangent residual ${\color{cResidual}\mathbf{R}_\theta}$ with coherence ${\color{cCoherence}{-}\lambda(\tau)\nabla\!\Phi_{\mathrm{coh}}}$ and past-consistency ${\color{cConsist}{-}w_{\mathrm{past}}\nabla\!\Phi_{\mathrm{past}}}$ gradients.
\textbf{(c)}~Projected residuals or soft-variant reconciliation yield $K$ exactly coherent forecasts.
\textbf{(d)}~Training combines flow matching with tangent, past-fidelity, and optional adversarial regularization.
\textbf{(e)}~Inference integrates the ODE over $\tau\in[0,1]$.}
\label{fig:hcfm}
\end{figure*}

\subsection{Vector Field Dynamics and Soft Coherence}
\label{sec:dynamics}

The generative vector field is decomposed into explicit structural forces and a learned residual field $\mathbf{R}_\theta$ (Figure~\ref{fig:hcfm}). The structural terms enforce data consistency with the observed past and hierarchical coherence, while $\mathbf{R}_\theta$ captures the remaining distributional correction needed to match the data. This decomposition is inspired by unrolled and plug-and-play methods for inverse problems \citep{romano2017red, aggarwal2019modl, hammernik2018variationalnetwork}, where alternating consistency updates and learned refinements admit the continuous-time form
\[
\frac{d\mathbf{X}(\tau)}{d\tau} = \mathbf{R}_\theta(\tau, \mathbf{X}(\tau)) - \nabla_{\mathbf{X}}\Phi(\mathbf{X}(\tau)),
\]
$\tau \in [0,1]$ is the flow-matching integration time, a continuous variable that parameterizes the transport from the initial state $\mathbf{X}(0)$ to the generated endpoint $\mathbf{X}(1)$, and $\mathbf{X}(\tau) \in \mathbb{R}^{D \times L}$ is the flow state at arbitrary time $\tau$. $\mathbf{R}_\theta: [0,1] \times \mathbb{R}^{D \times L} \rightarrow \mathbb{R}^{D \times L}$ is a learnable vector field, parameterized by $\theta$, that maps the flow time $\tau$ and the current trajectory state $\mathbf{X}(\tau)$ to a velocity correction. The full derivation is given in Appendix~\ref{app:pnp_to_continuous}. We encode the two structural requirements as quadratic penalties with closed-form linear gradients. Recalling that $\mathbf{x}_\ell$ denotes the $\ell$-th column of a generic trajectory matrix $\mathbf{X}$, hierarchical coherence is enforced by

\begin{equation}
\Phi_{\mathrm{coh}}(\mathbf X)\triangleq\frac12\sum_{\ell=1}^{L}
\big\|\mathbf Q_{\boldsymbol{\Lambda}}\mathbf x_\ell\big\|_2^2,
\qquad
\nabla_{\mathbf X}\Phi_{\mathrm{coh}}(\mathbf X)
=\mathbf Q_{\boldsymbol{\Lambda}}^\top\mathbf Q_{\boldsymbol{\Lambda}}\mathbf X.
\label{eq:coh}
\end{equation}

Agreement with the observed past is enforced by
\begin{equation}
    \Phi_{\mathrm{past}}(\mathbf{X}) \triangleq \frac{1}{2} \big\| \mathbf{M}_{\mathrm{obs}} \odot (\mathbf{X} - \widetilde{\mathbf{X}}) \big\|_F^2, \qquad \nabla_{\mathbf{X}} \Phi_{\mathrm{past}}(\mathbf{X}) = \mathbf{M}_{\mathrm{obs}} \odot (\mathbf{X} - \widetilde{\mathbf{X}}),
    \label{eq:phi_past}
\end{equation}
where $\mathbf{M}_{\mathrm{obs}} \in \{0,1\}^{D \times L}$ selects the observed past block and $\widetilde{\mathbf{X}} = [\widetilde{\mathbf{Y}}_{\mathrm{past}}, \mathbf{0}_{D \times H}]$ is the padded observation trajectory.

Putting these pieces together, we define the soft-guided HCFM dynamics as
\begin{equation}
    \mathbf{v}_\theta(\tau, \mathbf{X}(\tau)) = \mathbf{R}_\theta(\tau, \mathbf{X}(\tau)) - \lambda(\tau) \nabla_{\mathbf{X}} \Phi_{\mathrm{coh}}(\mathbf{X}(\tau)) - w_{\mathrm{past}} \nabla_{\mathbf{X}} \Phi_{\mathrm{past}}(\mathbf{X}(\tau)),
    \label{eq:hcfm_vecfield}
\end{equation}
where $\lambda(\tau)\ge 0$ is a time-dependent coherence-guidance weight and
$w_{\mathrm{past}}\ge 0$ is the past-consistency weight. We keep
$w_{\mathrm{past}}$ fixed and parameterize $\lambda(\tau)$ as a learned positive
piecewise-constant schedule over flow time; details are given in Appendix \ref{app:implementation_details}.

The method is modular with respect to the parameterization of $\mathbf{R}_\theta$. We study two choices: HCFM-MQCNN uses a one-dimensional temporal CNN applied independently to each series, following the MQCNN backbone of~\citet{olivares2024clover}. HCFM-UNet uses a two-dimensional U-Net that operates jointly on the $D \times L$ series-by-time grid, using multiscale convolutions to capture interactions across both series and time. Architectural details are presented in Appendix~\ref{app:implementation_details}.

\subsection{Projected Residual}
\label{sec:variants}

The field in \cref{eq:hcfm_vecfield} enforces coherence softly, through the guidance gradient. We also introduce a projected residual variant that enforces exact coherence on the generated future block by construction:
\begin{equation}
\mathbf v^{\mathrm{proj}}_\theta(\tau,\mathbf X(\tau))
=\mathbf P_{\boldsymbol{\Lambda}}\mathbf R_\theta(\tau,\mathbf X(\tau))
-w_{\mathrm{past}}\nabla_{\mathbf X}\Phi_{\mathrm{past}}(\mathbf X(\tau)).
\label{eq:proj}
\end{equation}
On any future column $\ell>T$ the past gradient vanishes, so
$d\mathbf x_\ell/d\tau=(\mathbf P_{\boldsymbol{\Lambda}}\mathbf R_\theta)_\ell
\in\operatorname{range}(\mathbf P_{\boldsymbol{\Lambda}})$. Since the future is initialized
with $\mathbf Q_{\boldsymbol{\Lambda}}\mathbf x_\ell(0)=\mathbf 0$ (Section~\ref{sec:training_inference}),
$\mathbf Q_{\boldsymbol{\Lambda}}\mathbf x_\ell(\tau)=\mathbf 0$ for all $\tau\in[0,1]$:
forecasts are exactly coherent in original units at each integration step, at the
cost of one application of $\mathbf P_{\boldsymbol{\Lambda}}$ per residual evaluation. The soft-guided variant (\cref{eq:hcfm_vecfield}) uses the schedule $\lambda(\tau)$ to control coherence strength (Appendix~\ref{app:coherence_guidance}). Appendix~\ref{app:tangent_vs_eci} bounds the curvature-dependent deviations introduced by ECI-style extrapolation--projection--interpolation corrections, motivating direct tangent integration.

\subsection{Training and Inference}
\label{sec:training_inference}

To learn the generative model, we build on conditional flow matching (CFM)~\citep{lipman2022flowmatching,tong2023cfm}, which trains a continuous-time conditional generator by regressing a vector field to a target transport velocity along an interpolant between sampled endpoints (Appendix~\ref{app:cfm_background}). For training, as illustrated in~\Cref{fig:hcfm}(d), we construct paired flow endpoints over the concatenated state
\[
\mathbf{X}^{\mathrm{data}}
=
\big[
\widetilde{\mathbf{Y}}_{\mathrm{past}},
\mathbf{Y}_{\mathrm{future}}
\big]
\in \mathbb{R}^{D \times L},
\]
using the observed past as the data-consistency block and coherent noise on the unobserved future block:
\begin{equation}
    \mathbf{X}(1) = \mathbf{X}^{\mathrm{data}}, \qquad \mathbf{X}(0) = \mathbf{M}_{\mathrm{obs}} \odot \widetilde{\mathbf{X}} + (\mathbf{1}_{D \times L} - \mathbf{M}_{\mathrm{obs}}) \odot \PL\boldsymbol{\epsilon}, \qquad \boldsymbol{\epsilon} \sim \mathcal{N}(\mathbf{0}, \mathbf{I}),
    \label{eq:endpoints}
\end{equation}
where $\mathbf{M}_{\mathrm{obs}} \in \{0,1\}^{D \times L}$ is the full observation selector, $\widetilde{\mathbf{X}} = [\widetilde{\mathbf{Y}}_{\mathrm{past}}, \mathbf{0}_{D \times H}]$ is the masked observed trajectory, $\boldsymbol{\epsilon} \in \mathbb{R}^{D \times L}$ has i.i.d. standard normal entries, and $\PL\boldsymbol{\epsilon}$ applies $\PL$ column-wise. We then draw $\tau \sim \mathcal{U}([0, 1])$ and interpolate $\mathbf{X}(\tau) = (1 - \tau) \mathbf{X}(0) + \tau \mathbf{X}(1)$, using the flow-matching target $\mathbf{X}(1) - \mathbf{X}(0)$.

Both endpoints share the observed history, so $\mathbf{X}_{1:T}(\tau)=\widetilde{\mathbf{Y}}_{\mathrm{past}}$ along the training interpolant and the past-block target velocity is zero. The paired full-trajectory objective trains $\mathbf{R}_\theta$ to use the observed history when generating the future. During sampling, the past-consistency force anchors the auxiliary history as both blocks evolve.

We regress the vector field with an entrywise $L_1$ loss for robustness (Appendix~\ref{app:l1-loss-ana}):
\begin{equation}
    \mathcal{L}_{\mathrm{FM}}(\theta) = \mathbb{E}_{(\mathbf{X}(0), \mathbf{X}(1)), \tau} \Big[ \big\| \mathbf{v}_\theta(\tau, \mathbf{X}(\tau)) - (\mathbf{X}(1) - \mathbf{X}(0)) \big\|_1 \Big].
    \label{eq:flow_loss}
\end{equation}
Two residual regularizers align $\mathbf{R}_\theta(\tau, \mathbf{X}(\tau))$ with the structural forces: a tangency penalty that discourages incoherent residual motion, and a past penalty that suppresses residual motion on the observed context:

\begin{equation}
\mathcal L_{\mathrm{tan}}(\theta)=\mathbb E\big[\|\mathbf Q_{\boldsymbol{\Lambda}}
\mathbf R_\theta(\tau,\mathbf X(\tau))\|_F^2\big],
\qquad
\mathcal L_{\mathrm{past}}(\theta)=\mathbb E\big[\|\mathbf M_{\mathrm{obs}}\odot
\mathbf R_\theta(\tau,\mathbf X(\tau))\|_F^2\big].
\label{eq:reg}
\end{equation}
We use squared Frobenius penalties here to provide a low-variance training signal, while keeping the main regression \eqref{eq:flow_loss} robust under $L_1$. The base objective is
\begin{equation}
    \mathcal{L}_{\mathrm{base}}(\theta) = \mathcal{L}_{\mathrm{FM}}(\theta) + \alpha \mathcal{L}_{\mathrm{tan}}(\theta) + \beta \mathcal{L}_{\mathrm{past}}(\theta),
    \label{eq:base_loss}
\end{equation}
with weights $\alpha, \beta \geq 0$.

For any idempotent $\mathbf{P}$, Appendix~\ref{app:coherence_guidance} bounds future incoherence by an exponentially damped initial error plus accumulated residual leakage, motivating the tangency regularizer in \cref{eq:reg}.

Entrywise $L_1$ regression can induce within-mode contraction (Appendix~\ref{app:l1-loss-ana}). We include an optional auxiliary adversarial regularizer to mitigate this underdispersion. A hinge-loss discriminator $d_\psi$ scores rectified endpoints $\widehat{\mathbf{X}}_1(\tau)=\mathbf{X}(\tau)+(1-\tau)\mathbf{v}_\theta(\tau,\mathbf X(\tau))$, with generator loss $\mathcal{L}_{\mathrm{adv}}(\theta)=-\mathbb{E}[d_\psi(\widehat{\mathbf{X}}_1(\tau))]$. The objective is
\begin{equation}
    \mathcal{L}(\theta) = \mathcal{L}_{\mathrm{base}}(\theta) + \lambda_{\mathrm{adv}} \mathcal{L}_{\mathrm{adv}}(\theta)
    \label{eq:full_loss}
\end{equation}
The default configuration uses $\lambda_{\mathrm{adv}}=0.1$; setting $\lambda_{\mathrm{adv}}=0$ recovers the base objective. Calibration and dispersion ablations appear in Appendix~\ref{app:adversarial}, Table~\ref{tab:calibration_sharpness}.

At inference time (\Cref{fig:hcfm}), we initialize
$\mathbf{X}(0)=[\widetilde{\mathbf{Y}}_{\mathrm{past}},\PL\boldsymbol{\epsilon}_{\mathrm{future}}]$
with fresh noise $\boldsymbol{\epsilon}_{\mathrm{future}}\sim\mathcal{N}(\mathbf{0},\mathbf{I})$ and
integrate $d\mathbf{X}(\tau)/d\tau=\mathbf{v}_\theta(\tau,\mathbf{X}(\tau))$ from $\tau=0$ to $\tau=1$ using 20 Heun steps (Appendix~\ref{app:ode_solver}).
The forecast is the future block of $\bLambda\mathbf{X}(1)$. Projected residuals preserve
forecast-horizon coherence throughout integration; soft guidance applies $\mathbf{P}$ to the
unscaled forecast. Raw-endpoint coherence errors are reported in
Table~\ref{tab:coh_err_future_mean}.
\section{Experiments}
\label{sec:experiments}

We evaluate HCFM against coherent forecasters and examine internal HCFM ablations, covering forecast accuracy, hierarchical context, past evolution, coherence mechanisms, multivariate quality, loss terms, and sampling cost. \revision{The implementation details can be found in \Cref{app:implementation_details}.}

\newcommand{\secondbest}[1]{\underline{#1}}

\subsection{Datasets}
\label{sec:datasets}

We evaluate HCFM on six public hierarchical forecasting datasets (Table~\ref{tab:dataset_summary}). \texttt{Favorita} provides 4{,}036 product hierarchies (4 levels) with daily sales. The remaining datasets each contain a single hierarchy: \texttt{Tourism-S/L} (Australian tourism by geography and purpose), \texttt{Traffic} (daily San Francisco Bay Area highway occupancy), \texttt{Labour} (monthly Australian employment), and \texttt{Wiki} (daily page views by country, topic, and access type). See \Cref{app:dataset_details} for details.

\begin{table*}[!t]
\centering
\caption{Hierarchical forecasting datasets. Items is the number of independent hierarchical instances (each with the same hierarchy template). $D$ denotes the total number of series per instance, consistent with the notation in Section~\ref{sec:method}. $H$ denotes the forecast horizon.}
\label{tab:dataset_summary}
\begin{adjustbox}{max width=\textwidth}
\begin{tabular}{l|ccccccc}
\toprule
Dataset & Items & Bottom-level series & Levels & Total series ($D$) & Time range & Frequency & Horizon ($H$) \\
\midrule
\texttt{Labour}    & 1    & 32  & 4   & 57  & 2/1978--12/2019 & Monthly   & 12 \\
\texttt{Traffic}   & 1    & 200 & 4   & 207 & \revision{1/2008--12/2008}  & Daily     & 1  \\
\texttt{Tourism-S} & 1    & 56  & 4   & 89  & 1998--2006      & Quarterly & 4  \\
\texttt{Tourism-L} & 1    & 304 & 4/5 & 555 & 1998--2016      & Monthly   & 12 \\
\texttt{Wiki}      & 1    & 150 & 5   & 199 & 1/2016--12/2016 & Daily     & 7  \\
\texttt{Favorita}  & 4036 & 54  & 4   & 93  & 1/2013--8/2017  & Daily     & 34 \\
\bottomrule
\end{tabular}
\end{adjustbox}
\end{table*}

\subsection{Baselines}
\label{sec:baselines}

\textcolor{blue}{We compare HCFM with \revision{five} state-of-the-art coherent probabilistic forecasters: CLOVER \citep{olivares2024clover}, HierE2E \citep{rangapuram2021e2e}, ProbHardE2E \citep{utkarsh2025probharde2e}, \revision{Hier-Transformer-CNF/FRT} \citep{wang2022hiertransformercnf,FRT}, and the classical reconciliation baseline PERMBU-MinT \citep{wicker2019mint, taieb2017coherent}. \Cref{app:baseline_configuration_and_training} gives each method's code source and tuning}. For PERMBU-MinT, the unreconciled base forecasts are produced by ARIMA, using MinT reconciliation. HCFM-MQCNN and HCFM-UNet use bottom-up reconciliation and soft guidance. Projected residuals are evaluated in \cref{app:coherence_ablation}. \textcolor{blue}{~\cref{app:general_forecasters} adds same-backbone leaf-only, N-HiTS (with bottom-up reconciliation)~\citep{NHiTS}, and PROFHiT~\citep{Profhit} baselines.}

\subsection{Evaluation Protocol}
\label{sec:protocol}

Prior work often evaluates a single held-out window (averaging over seeds) \citep{rangapuram2021e2e, olivares2024clover, utkarsh2025probharde2e}, which captures optimisation variance but not temporal robustness. \textcolor{blue}{We therefore evaluate on the final three consecutive, non-overlapping $H$-length test blocks, retraining a validation-selected model for each block using only preceding data;} reported mean and standard deviation reflect variation across periods.

We report several complementary metrics. The primary metric is the scaled Continuous Ranked Probability Score (sCRPS), which measures distributional accuracy at each level of the hierarchy. The Continuous Ranked Probability Score for a target $y$ and forecast distribution $\widetilde{Y}$ is $\mathrm{CRPS}(y, \widetilde{Y}) = \mathbb{E}|\widetilde{Y}-y| - \tfrac{1}{2}\mathbb{E}|\widetilde{Y}-\widetilde{Y}'|$, where $\widetilde{Y}'$ is an independent copy of $\widetilde{Y}$. It is a strictly proper scoring rule \citep{Gneiting2007}. Let $\mathcal{G}$ be the set of hierarchical levels, and for a level $g \in \mathcal{G}$, let $\mathcal{I}_g$ be the set of series indices at that level. For a test window with forecast origin index $\ell_0$ and horizon $H$, the level-$g$ sCRPS is
\begin{equation}
    \mathrm{sCRPS}_g = \frac{\sum_{i \in \mathcal{I}_g} \sum_{\eta=1}^{H} \mathrm{CRPS}\!\big(y_{i, \ell_0+\eta},\, \widetilde{Y}_{i, \ell_0+\eta}\big)}{\sum_{i \in \mathcal{I}_g} \sum_{\eta=1}^{H} |y_{i, \ell_0+\eta}|},
    \label{eq:scrps}
\end{equation}
where $y_{i, \ell_0+\eta}$ is the observed value of series $i$ at horizon step $\eta$ and $\widetilde{Y}_{i, \ell_0+\eta}$ is the corresponding forecast distribution. The denominator normalises by the total absolute target magnitude at level $g$, making sCRPS scale-invariant across levels.

We also report the relative Squared Error (relSE), which compares the mean forecast $\bar{Y}_{i, \ell_0+\eta} = \mathbb{E}[\widetilde{Y}_{i, \ell_0+\eta}]$ to a naive last-value baseline that repeats the final observed value $y_{i, \ell_0}$ across the horizon:
\begin{equation}
    \mathrm{relSE}_g = \frac{\sum_{i \in \mathcal{I}_g} \sum_{\eta=1}^{H} \big(y_{i, \ell_0+\eta} - \bar{Y}_{i, \ell_0+\eta}\big)^2}{\sum_{i \in \mathcal{I}_g} \sum_{\eta=1}^{H} \big(y_{i, \ell_0+\eta} - y_{i, \ell_0}\big)^2}.
    \label{eq:relse}
\end{equation}
A value of $\mathrm{relSE}_g < 1$ indicates the mean forecast improves on the naive baseline at level $g$. For both metrics, lower is better.
We select all final models according to their validation performance. \revision{\Cref{app:evaluation_protocol,app:score_computation} detail the protocol and scores}.

\cref{app:point_forecasts} reports relSE, \cref{app:multivariate_evaluation} \revision{evaluates multivariate forecast quality using the energy score and spatial and temporal variogram scores}, and \cref{app:significance_tests} \textcolor{blue}{reports statistical tests, their limitations, and the extended \texttt{Traffic} evaluations over 21 daily origins at $H=1$ and at a seven-day horizon $H=7$ (\Cref{tab:traffic_origin_vs_horizon}).} Forecast visualizations appear in ~\cref{app:visualizing_forecasts}.

\subsection{Results}
\label{sec:results}
\textbf{Forecast accuracy.} HCFM-UNet \textcolor{blue}{achieves a 13.4\% average reduction in overall mean sCRPS across six datasets (\Cref{tab:all_scrps_updated}) against CLOVER, 
the strongest \Cref{tab:all_scrps_updated} baseline} (\textcolor{blue}{computed from the displayed means, with datasets weighted equally}). Gains are largest on \texttt{Traffic}, \texttt{Wiki}, and \texttt{Tourism-L}. \revision{On \texttt{Labour} and \texttt{Favorita}, HCFM-UNet and CLOVER are comparable}. HCFM-UNet outperforms HCFM-MQCNN on five datasets. Sparse quarterly data and a small hierarchy favor MQCNN on \texttt{Tourism-S}, where CLOVER leads at the top level.

\textbf{Point accuracy.} HCFM's main gains concern distributional accuracy. CLOVER has the lowest relSE on \texttt{Traffic}, \texttt{Tourism-S}, and is competitive in \texttt{Favorita}. HCFM-UNet leads on \texttt{Wiki} and \texttt{Tourism-L}, and PERMBU-MinT is competitive on \texttt{Labour} (\Cref{tab:all_relmse}).

\textbf{Multivariate quality.} With hierarchy levels pooled, an HCFM variant achieves the lowest mean for each of the energy (ES) and spatial variogram (VS) scores on all five datasets (\Cref{tab:es_comparison,tab:vs_comparison}). CLOVER leads leaf-level ES on \texttt{Tourism-S}. \revision{For pooled temporal VS, HCFM variants attain the lowest mean on \texttt{Labour}, \texttt{Traffic}, and \texttt{Wiki}, with close results on Tourism-S; CLOVER attains the lowest mean on Tourism-L (\Cref{tab:vs_comparison}).} \textcolor{blue}{On \texttt{Traffic}, with all four methods trained and evaluated at $H=7$, HCFM-UNet achieves approximately 69\% and 72\% lower mean pooled temporal VS than CLOVER and HierE2E, respectively (\Cref{tab:vs_comparison}), alongside approximately 58\% lower mean overall sCRPS than both (\Cref{tab:traffic_h7_scrps}).}

\begin{table*}[t]
\centering
\caption{Empirical evaluation of coherent probabilistic forecasts. Each cell reports mean scaled CRPS (sCRPS) $\pm$ standard deviation across 3 rolling chained cross-validated windows. HCFM entries use the default soft-guided dynamics in \eqref{eq:hcfm_vecfield}. Best and second-best results are determined from the unrounded mean; the reported standard deviations are descriptive and are not used as a tie-breaker.}
\label{tab:all_scrps_updated}
\begin{adjustbox}{max width=\textwidth}
\scriptsize
\begin{tabular}{llccccccc}
\toprule
Dataset & Level / Hierarchy & HCFM-MQCNN & HCFM-UNet & CLOVER & HierE2E & ProbHardE2E & \revision{Hier-Transformer-CNF/FRT} & PERMBU-MinT$^{*}$ \\
\midrule
\multirow{5}{*}{Traffic}& Overall & \pmnum{0.093582}{0.014232} & \textbf{\pmnum{0.024452}{0.012240}} & \secondbest{\pmnum{0.041862}{0.022913}} & \pmnum{0.072727}{0.010010} & \pmnum{0.077730}{0.011567} & \pmnum{0.114785}{0.013211} & \pmnum{0.135064}{0.084771} \\
& Level1 & \pmnum{0.061115}{0.011858} & \textbf{\pmnum{0.012471}{0.004978}} & \secondbest{\pmnum{0.018085}{0.009274}} & \pmnum{0.036498}{0.018614} & \pmnum{0.028418}{0.015222} & \pmnum{0.097403}{0.019451} & \pmnum{0.098224}{0.102712} \\
& Level2 & \pmnum{0.059371}{0.010577} & \textbf{\pmnum{0.012786}{0.004894}} & \secondbest{\pmnum{0.018485}{0.008610}} & \pmnum{0.038159}{0.017775} & \pmnum{0.034389}{0.011303} & \pmnum{0.097792}{0.017524} & \pmnum{0.101108}{0.093405} \\
& Level3 & \pmnum{0.061500}{0.004292} & \textbf{\pmnum{0.017189}{0.008462}} & \secondbest{\pmnum{0.023334}{0.015627}} & \pmnum{0.045490}{0.018795} & \pmnum{0.043049}{0.008225} & \pmnum{0.098030}{0.015453} & \pmnum{0.100091}{0.087057} \\
& Level4 & \pmnum{0.192343}{0.034902} & \textbf{\pmnum{0.055362}{0.035576}} & \secondbest{\pmnum{0.107544}{0.062124}} & \pmnum{0.170761}{0.014038} & \pmnum{0.205066}{0.026838} & \pmnum{0.165913}{0.008213} & \pmnum{0.240833}{0.068183} \\
\midrule
\multirow{5}{*}{Tourism-S}& Overall & \textbf{\pmnum{0.075194}{0.018304}} & \pmnum{0.080762}{0.011676} & \secondbest{\pmnum{0.076866}{0.009194}} & \pmnum{0.089217}{0.013994} & \pmnum{0.094080}{0.047641} & \pmnum{0.111987}{0.025824} & \pmnum{0.115998}{0.019707} \\
& Country & \secondbest{\pmnum{0.040264}{0.034085}} & \pmnum{0.040273}{0.019759} & \textbf{\pmnum{0.039210}{0.021162}} & \pmnum{0.044351}{0.031381} & \pmnum{0.052680}{0.051901} & \pmnum{0.067532}{0.036559} & \pmnum{0.080518}{0.033080} \\
& Country/Purpose & \secondbest{\pmnum{0.060077}{0.020053}} & \textbf{\pmnum{0.059164}{0.014335}} & \pmnum{0.060362}{0.007105} & \pmnum{0.077118}{0.013328} & \pmnum{0.079961}{0.053307} & \pmnum{0.097743}{0.027232} & \pmnum{0.097950}{0.025993} \\
& Country/Purpose/State & \textbf{\pmnum{0.089926}{0.012647}} & \pmnum{0.101291}{0.009974} & \secondbest{\pmnum{0.093455}{0.004740}} & \pmnum{0.107751}{0.005641} & \pmnum{0.110909}{0.044322} & \pmnum{0.132463}{0.020667} & \pmnum{0.134204}{0.018869} \\
& Country/Purpose/State/CityNonCity & \textbf{\pmnum{0.110509}{0.010446}} & \pmnum{0.122321}{0.009462} & \secondbest{\pmnum{0.114437}{0.010287}} & \pmnum{0.127649}{0.008178} & \pmnum{0.132770}{0.042927} & \pmnum{0.150213}{0.021223} & \pmnum{0.151319}{0.013554} \\
\midrule
\multirow{9}{*}{Tourism-L}& Overall & \secondbest{\pmnum{0.146600}{0.016484}} & \textbf{\pmnum{0.136625}{0.006918}} & \pmnum{0.148886}{0.027113} & \pmnum{0.287163}{0.216782} & \pmnum{0.229240}{0.082976} & \pmnum{0.221629}{0.037953} & -- \\
& Country & \secondbest{\pmnum{0.066735}{0.018570}} & \textbf{\pmnum{0.052867}{0.006591}} & \pmnum{0.076553}{0.041537} & \pmnum{0.233770}{0.262539} & \pmnum{0.118819}{0.039806} & \pmnum{0.173326}{0.059714} & -- \\
& Country/State & \secondbest{\pmnum{0.085328}{0.011219}} & \textbf{\pmnum{0.078742}{0.010043}} & \pmnum{0.095086}{0.030030} & \pmnum{0.246364}{0.239166} & \pmnum{0.152172}{0.049735} & \pmnum{0.169576}{0.044976} & -- \\
& Country/Purpose & \pmnum{0.098408}{0.026963} & \textbf{\pmnum{0.082460}{0.011725}} & \secondbest{\pmnum{0.098387}{0.038954}} & \pmnum{0.260215}{0.234151} & \pmnum{0.188427}{0.084145} & \pmnum{0.201125}{0.057173} & -- \\
& Country/State/Zone & \pmnum{0.130042}{0.013610} & \textbf{\pmnum{0.120524}{0.007809}} & \secondbest{\pmnum{0.129554}{0.023405}} & \pmnum{0.266883}{0.218504} & \pmnum{0.201898}{0.074812} & \pmnum{0.192585}{0.034681} & -- \\
& Country/State/Purpose & \secondbest{\pmnum{0.137951}{0.019634}} & \textbf{\pmnum{0.126873}{0.010693}} & \pmnum{0.140418}{0.028269} & \pmnum{0.283124}{0.216117} & \pmnum{0.238183}{0.097831} & \pmnum{0.216742}{0.038906} & -- \\
& Country/State/Zone/Region & \pmnum{0.172122}{0.012699} & \textbf{\pmnum{0.163752}{0.005323}} & \secondbest{\pmnum{0.170073}{0.019764}} & \pmnum{0.291955}{0.193618} & \pmnum{0.253410}{0.092459} & \pmnum{0.222834}{0.027887} & -- \\
& Country/State/Zone/Purpose & \pmnum{0.207703}{0.016764} & \textbf{\pmnum{0.198255}{0.008422}} & \secondbest{\pmnum{0.205599}{0.019973}} & \pmnum{0.330058}{0.194724} & \pmnum{0.302606}{0.106464} & \pmnum{0.267312}{0.027421} & -- \\
& Country/State/Zone/Region/Purpose & \secondbest{\pmnum{0.274512}{0.013952}} & \textbf{\pmnum{0.269522}{0.005509}} & \pmnum{0.275416}{0.015667} & \pmnum{0.384932}{0.175892} & \pmnum{0.378406}{0.120584} & \pmnum{0.329527}{0.018513} & -- \\
\midrule
\multirow{5}{*}{Labour}& Overall & \pmnum{0.009561}{0.001348} & \textbf{\pmnum{0.009255}{0.000289}} & \secondbest{\pmnum{0.009478}{0.000457}} & \pmnum{0.009514}{0.001142} & \pmnum{0.016477}{0.003079} & \pmnum{0.013608}{0.001413} & \pmnum{0.021839}{0.006529} \\
& Country & \pmnum{0.005913}{0.002890} & \secondbest{\pmnum{0.004922}{0.001230}} & \pmnum{0.006337}{0.000165} & \textbf{\pmnum{0.002580}{0.000165}} & \pmnum{0.011074}{0.002422} & \pmnum{0.008561}{0.002974} & \pmnum{0.020252}{0.010412} \\
& Country/Region & \textbf{\pmnum{0.007776}{0.001297}} & \secondbest{\pmnum{0.008075}{0.000064}} & \pmnum{0.008162}{0.000656} & \pmnum{0.009491}{0.001242} & \pmnum{0.016176}{0.003998} & \pmnum{0.012555}{0.001593} & \pmnum{0.021477}{0.006726} \\
& Country/Gender/Region & \pmnum{0.009744}{0.000455} & \secondbest{\pmnum{0.009483}{0.000389}} & \textbf{\pmnum{0.009045}{0.000775}} & \pmnum{0.010051}{0.001366} & \pmnum{0.016823}{0.003429} & \pmnum{0.013638}{0.001236} & \pmnum{0.021083}{0.005572} \\
& Country/Employment/Gender/Region & \pmnum{0.014812}{0.000811} & \secondbest{\pmnum{0.014541}{0.000538}} & \textbf{\pmnum{0.014371}{0.000884}} & \pmnum{0.015933}{0.002269} & \pmnum{0.021835}{0.002927} & \pmnum{0.019678}{0.000489} & \pmnum{0.024546}{0.004202} \\
\midrule
\multirow{6}{*}{Wiki}& Overall & \secondbest{\pmnum{0.190658}{0.099735}} & \textbf{\pmnum{0.183756}{0.098082}} & \pmnum{0.275253}{0.007913} & \pmnum{0.328522}{0.001834} & \pmnum{0.365373}{0.100029} & \pmnum{0.443084}{0.162995} & \pmnum{0.482356}{0.143572} \\
& Views & \secondbest{\pmnum{0.116297}{0.120958}} & \textbf{\pmnum{0.112071}{0.111485}} & \pmnum{0.128281}{0.031561} & \pmnum{0.174095}{0.068349} & \pmnum{0.235347}{0.075306} & \pmnum{0.355880}{0.177997} & \pmnum{0.183468}{0.126434} \\
& Views/Country & \secondbest{\pmnum{0.159667}{0.103756}} & \textbf{\pmnum{0.152152}{0.105800}} & \pmnum{0.229034}{0.019307} & \pmnum{0.252124}{0.051046} & \pmnum{0.283584}{0.069685} & \pmnum{0.396377}{0.190176} & \pmnum{0.338888}{0.159516} \\
& Views/Country/Access & \secondbest{\pmnum{0.197933}{0.096633}} & \textbf{\pmnum{0.189214}{0.095652}} & \pmnum{0.279715}{0.011891} & \pmnum{0.312644}{0.014096} & \pmnum{0.327172}{0.069547} & \pmnum{0.439668}{0.146087} & \pmnum{0.476633}{0.109713} \\
& Views/Country/Access/Agent & \secondbest{\pmnum{0.201453}{0.098001}} & \textbf{\pmnum{0.192547}{0.096863}} & \pmnum{0.295892}{0.025260} & \pmnum{0.336238}{0.023763} & \pmnum{0.349546}{0.059629} & \pmnum{0.444845}{0.145979} & \pmnum{0.491262}{0.110379} \\
& Views/Country/Access/Agent/Topic & \secondbest{\pmnum{0.277941}{0.080761}} & \textbf{\pmnum{0.272796}{0.080746}} & \pmnum{0.443341}{0.023024} & \pmnum{0.567508}{0.142681} & \pmnum{0.631216}{0.228867} & \pmnum{0.578650}{0.155987} & \pmnum{0.921526}{0.219103} \\
\midrule
\multirow{5}{*}{Favorita}& Overall & \pmnum{0.343712}{0.004804} & \textbf{\textcolor{blue}{\pmnum{0.335075}{0.011054}}} & \secondbest{\pmnum{0.335364}{0.010325}} & \pmnum{0.478778}{0.009010} & \pmnum{0.487125}{0.021586} & \pmnum{0.785744}{0.032378} & \pmnum{0.489608}{0.050142} \\
& Country & \pmnum{0.258840}{0.009445} & \secondbest{\textcolor{blue}{\pmnum{0.246508}{0.009521}}} & \textbf{\pmnum{0.231192}{0.011436}} & \pmnum{0.382068}{0.015767} & \pmnum{0.387996}{0.028146} & \pmnum{0.725398}{0.264657} & \pmnum{0.380900}{0.058291} \\
& Country/State & \pmnum{0.324492}{0.004673} & \secondbest{\textcolor{blue}{\pmnum{0.320608}{0.008046}}} & \textbf{\pmnum{0.315617}{0.009247}} & \pmnum{0.456002}{0.008668} & \pmnum{0.463794}{0.022662} & \pmnum{0.762732}{0.063801} & \pmnum{0.479098}{0.049042} \\
& Country/State/City & \pmnum{0.343630}{0.004268} & \textbf{\textcolor{blue}{\pmnum{0.334441}{0.016022}}} & \secondbest{\pmnum{0.339433}{0.011521}} & \pmnum{0.487979}{0.008045} & \pmnum{0.496902}{0.021024} & \pmnum{0.779808}{0.028182} & \pmnum{0.499593}{0.050403} \\
& Country/State/City/Store & \secondbest{\pmnum{0.447884}{0.003792}} & \textbf{\textcolor{blue}{\pmnum{0.438741}{0.013005}}} & \pmnum{0.455092}{0.010029} & \pmnum{0.588935}{0.007480} & \pmnum{0.599678}{0.017301} & \pmnum{0.874944}{0.230909} & \pmnum{0.598726}{0.044581} \\
\bottomrule
\end{tabular}
\end{adjustbox}
\vspace{0.1cm}
\footnotesize{$^{*}$PERMBU-MinT requires a strict hierarchy and does not support grouped hierarchies like Tourism-L.}
\end{table*}

\section{Analysis and Discussion}
\label{sec:discussion}

\textbf{Shared forecasting formulation and hierarchical context.} Leaves Only, Past-Frozen, and HCFM without the auxiliary adversarial loss retain lower mean overall sCRPS than CLOVER on \texttt{Traffic} and \texttt{Wiki} (\Cref{tab:all_scrps_updated,tab:HCFM-UNet_leaves_full_vs_nhits_bottom_up,tab:conditioning_vs_cogeneration,tab:calibration_sharpness}). Leaves Only retains our $L_1$ trajectory forecaster and past consistency, with bottom-up aggregation ensuring coherence. Full-hierarchy Projected Residual lowers \texttt{Traffic} sCRPS from $0.0324\pm0.0089$ to $0.0209\pm0.0049$ (\Cref{tab:HCFM-UNet_leaves_full_vs_nhits_bottom_up,tab:ablation_overall_scrps}). Both multivariate scores improve on \texttt{Traffic} and \texttt{Tourism-L}, with comparable results on \texttt{Labour}, \texttt{Tourism-S}, and \texttt{Wiki} (\Cref{tab:multivariate_ablation}). Bottom-up aggregation preserves leaf values, so these gains arise during generation. HCFM-MQCNN processes each series independently within $\mathbf{R}_\theta$, while HCFM-UNet models multiscale interactions across the full $D\times L$ series--time grid, consistent with cross-series MLP gains \citep{olivares2024clover}. Smaller backbone gaps on \texttt{Tourism-S} and \texttt{Labour} suggest that past-consistency and coherence terms already capture more of the relevant structure.

\textbf{Past evolution and coherence mechanisms.} For the trained \textcolor{blue}{projected-residual HCFM-UNet sampler}, co-evolution lowers mean sCRPS, ES, and VS on all five datasets versus inference-time past freezing (\Cref{tab:conditioning_vs_cogeneration,tab:multivariate_ablation}). Soft-guided and projected-residual dynamics show dataset-dependent accuracy tradeoffs (\Cref{tab:ablation_overall_scrps,tab:coh_err_future_mean}). Both yield exactly coherent endpoints: soft guidance uses final reconciliation, while projected residuals preserve forecast-horizon coherence throughout integration.

\textbf{Regression loss and predictive dispersion.} The $L_1$ objective lowers mean overall sCRPS and relSE for both backbones on \texttt{Wiki} (\Cref{tab:wiki-l1-l2}). The auxiliary adversarial term lowers CCE and widens intervals on four of five datasets, consistent with mitigating the contraction discussed in \Cref{app:l1-loss-ana}. On \texttt{Labour}, CCE increases and intervals narrow (\Cref{tab:calibration_sharpness}).

\textbf{Practical tradeoffs.} Sampling uses 20 Heun steps by default. Latency grows with neural function evaluations. The MQCNN solver study reports the accuracy--latency tradeoff (\Cref{tab:ablation_ode_steps_overall,tab:ode_step_cost}). The implementation assumes a fixed hierarchy and series ordering.

\section{Conclusion}
\label{sec:conclusion}

\textcolor{blue}{We introduce HCFM, a conditional flow-matching framework for probabilistic hierarchical forecasting that builds past consistency and hierarchical coherence in continuous-time generative dynamics. The projected-residual variant is exact on the forecast horizon, while the soft-guided variant enforces coherence via guidance and tangency regularization and then applies exact endpoint reconciliation. The framework is modular with respect to the residual-field architecture.}

HCFM-UNet \textcolor{blue}{is comparable to CLOVER on \texttt{Favorita}} (Table~\ref{tab:all_scrps_updated}) and reduces overall sCRPS by $\textcolor{blue}{13.4\%}$ on average relative to CLOVER, weighting datasets equally. It is usually competitive at the per-level granularity, with \texttt{Tourism-S} favoring HCFM-MQCNN. The largest gains are on \texttt{Traffic} (42\%), \texttt{Wiki} (33\%), and \texttt{Tourism-L} (8\%), highlighting the value of joint modeling over the series-by-time grid when the hierarchy is sufficiently structured. These results support incorporating known linear structure directly into generative dynamics in small-data hierarchical settings.

HCFM has limitations because ODE sampling cost scales with neural function evaluations, which may limit large-scale or high-frequency use (\cref{app:ode_solver}), and because the fixed hierarchy, reconciliation, and series ordering reduce robustness to structural change and restrict coherence to linear aggregation. \revision{Exactly enforcing nonlinear aggregates such as maxima or quantiles would require a nonlinear projection, and future work could explore distilled samplers, permutation-equivariant or graph-based residuals, nonlinear projections, and variable-horizon forecasting.}

\subsection*{AI use statement}

We used generative AI tools to assist with coding and manuscript editing, including copyediting, improving readability, and standardizing mathematical notation. The core logical structure and steps of the proofs were conceived entirely by the authors. AI assistance supported the written presentation of these proofs through editorial and notation refinements. Generative AI also assisted with reviewing the interpretation and presentation of experimental results. The authors take full responsibility for the final manuscript and accompanying code, including all mathematical claims, experimental results, and AI-assisted content.

\clearpage

\appendix
\crefalias{section}{appendix}
\crefalias{subsection}{subappendix}
\section{Tangent Flows vs. Projection Corrections}
\label{app:tangent_vs_eci}

In Appendices~\ref{app:tangent_vs_eci} and~\ref{app:coherence_guidance}, $\mathbf P$ and $\mathbf Q$ denote the
normalized-coordinate operators $\mathbf P_{\boldsymbol{\Lambda}}$ and
$\mathbf Q_{\boldsymbol{\Lambda}}$ of Appendix~\ref{app:coherence_projectors}; only idempotence is used.

The hard constraint set for a trajectory is the linear subspace where coherence is satisfied at every time step,
\[
\mathcal{C}_L := \{\mathbf{X} \in \mathbb{R}^{D \times L} : \mathbf{Q}\mathbf{X} = \mathbf{0}\}.
\]
We denote by $\mathbf{P}$ an idempotent projection onto $\mathcal{C}_L$, with $\mathbf{Q}=\mathbf{I}-\mathbf{P}$.

Consider an ideal constrained ODE
\begin{equation}
\frac{d \mathbf{X}_\tau^\star}{d\tau} = \mathbf{v}^\star(\tau, \mathbf{X}_\tau^\star),
\qquad
\mathbf{X}_\tau^\star\in\mathcal{C}_L\;\;\forall \tau\in[0,1].
\label{eq:ideal_constrained_ode_app}
\end{equation}
Since $\mathbf{Q}$ is a linear operator, feasibility along the trajectory is equivalent to the tangency condition
\begin{equation}
\mathbf{Q}\mathbf{v}^\star(\tau, \mathbf{X}_\tau^\star)=\mathbf{0}
\quad\text{for all }\tau.
\label{eq:tangent_condition_app}
\end{equation}

\subsection{ECI correction map and the induced deviation}

An ECI correction at time $\tau\in[0,1)$ replaces the current state $\mathbf{X}_\tau$ by
\begin{equation}
\mathcal{T}_\tau(\mathbf{X}_\tau)
:=
(1-\tau)\,\mathbf{X}_0 + \tau\,\mathbf{P}\!\Big(\mathbf{X}_\tau + (1-\tau)\,\mathbf{v}(\tau, \mathbf{X}_\tau)\Big),
\label{eq:eci_map_app}
\end{equation}
defined for an arbitrary vector field $\mathbf{v}(\tau, \mathbf{X}_\tau)$, where $\mathbf{X}_0$ is the fixed conditional initialization for that sample. In the analysis below we evaluate this map on the ideal trajectory using the ideal field $\mathbf{v}^\star$ (i.e., set $\mathbf{v}=\mathbf{v}^\star$). This is the mechanism used in hard-constraint rectified-flow guidance: form a rectified endpoint estimate, project it, then map it back to time $\tau$.

Fix a sample with initialization $\mathbf{X}_0$ and terminal state $\mathbf{X}_1^\star$ and define the time-dependent effective endpoint
\[
\mathbf{X}_{1\mid \tau}^\star := \mathbf{X}_0 + \frac{\mathbf{X}_\tau^\star-\mathbf{X}_0}{\tau},
\qquad \tau\in(0,1].
\]
Then
\[
\mathbf{X}_\tau^\star = (1-\tau)\mathbf{X}_0 + \tau\,\mathbf{X}_{1\mid \tau}^\star.
\]
Because $\mathcal{C}_L$ is a linear subspace and both $\mathbf{X}_0$ and $\mathbf{X}_\tau^\star$ lie in $\mathcal{C}_L$ (for the future block where exact coherence is required), we also have $\mathbf{X}_{1\mid \tau}^\star\in\mathcal{C}_L$.

Apply \cref{eq:eci_map_app} at time $\tau$ to the ideal state $\mathbf{X}_\tau^\star$, using the ideal vector field $\mathbf{v}^\star$. Define the rectified endpoint estimate (computed at time $\tau$)
\[
\widehat{\mathbf{X}}_{1\mid \tau}^\star := \mathbf{X}_\tau^\star + (1-\tau)\,\mathbf{v}^\star\!\big(\tau, \mathbf{X}_\tau^\star\big).
\]
Then, substituting $\mathbf{X}_\tau^\star$ into \cref{eq:eci_map_app} yields
\[
\mathcal{T}_\tau(\mathbf{X}_\tau^\star)
=
(1-\tau)\mathbf{X}_0 + \tau\,\mathbf{P}(\widehat{\mathbf{X}}_{1\mid \tau}^\star).
\]
Subtracting $\mathbf{X}_\tau^\star=(1-\tau)\mathbf{X}_0+\tau \mathbf{X}_{1\mid \tau}^\star$ gives the exact deviation identity
\begin{equation}
\mathcal{T}_\tau(\mathbf{X}_\tau^\star) - \mathbf{X}_\tau^\star
=
\tau\big(\mathbf{P}(\widehat{\mathbf{X}}_{1\mid \tau}^\star) - \mathbf{X}_{1\mid \tau}^\star\big),
\qquad
\big\|\mathcal{T}_\tau(\mathbf{X}_\tau^\star) - \mathbf{X}_\tau^\star\big\|_F
=
\tau\,\big\|\mathbf{P}(\widehat{\mathbf{X}}_{1\mid \tau}^\star) - \mathbf{X}_{1\mid \tau}^\star\big\|_F.
\label{eq:eci_deviation_exact_app}
\end{equation}
This is the perturbation term induced by a single ECI correction.

\subsection{Second-order error of rectified endpoint extrapolation}

Assume $\mathbf{X}^\star$ is twice differentiable and define
\[
\kappa(\tau) := \sup_{s\in[0,\tau]}\Big\|\frac{d^2 \mathbf{X}_s^\star}{ds^2}\Big\|_F.
\]
Using the fundamental theorem of calculus and integration by parts,
\[
\mathbf{X}_\tau^\star - \mathbf{X}_0
=
\int_0^\tau \frac{d \mathbf{X}_s^\star}{ds}\,ds
=
\tau\,\frac{d \mathbf{X}_\tau^\star}{d\tau}
-
\int_0^\tau s\,\frac{d^2 \mathbf{X}_s^\star}{ds^2}\,ds.
\]
Since
\[
\mathbf{X}_{1\mid \tau}^\star = \mathbf{X}_0 + \frac{\mathbf{X}_\tau^\star-\mathbf{X}_0}{\tau},
\qquad
\widehat{\mathbf{X}}_{1\mid \tau}^\star = \mathbf{X}_\tau^\star + (1-\tau)\frac{d \mathbf{X}_\tau^\star}{d\tau},
\]
it follows that
\[
\mathbf{X}_{1\mid \tau}^\star-\widehat{\mathbf{X}}_{1\mid \tau}^\star
=
(1-\tau)\Big(\frac{\mathbf{X}_\tau^\star-\mathbf{X}_0}{\tau} - \frac{d \mathbf{X}_\tau^\star}{d\tau}\Big)
=
-\frac{1-\tau}{\tau}\int_0^\tau s\,\frac{d^2 \mathbf{X}_s^\star}{ds^2}\,ds.
\]
Taking Frobenius norms and bounding $\Big\|\frac{d^2 \mathbf{X}_s^\star}{ds^2}\Big\|_F$ by $\kappa(\tau)$ yields
\begin{equation}
\|\mathbf{X}_{1\mid \tau}^\star-\widehat{\mathbf{X}}_{1\mid \tau}^\star\|_F
\le
\frac{1}{2}\,\kappa(\tau)\,\tau(1-\tau).
\label{eq:rectified_second_order_bound_app}
\end{equation}
Unless $\frac{d^2 \mathbf{X}_s^\star}{ds^2}\equiv \mathbf{0}$ on $[0,\tau]$ (constant-velocity flow), the right-hand side is strictly positive for some $\tau$, so the rectified endpoint extrapolation has an unavoidable curvature-controlled error.

\subsection{Bounding the ECI perturbation and comparing with tangent flows}

By construction, $\mathbf{X}_\tau^\star\in\mathcal{C}_L$. Moreover, by the tangency condition \cref{eq:tangent_condition_app},
\[
\mathbf{Q}\mathbf{v}^\star(\tau,\mathbf{X}_\tau^\star)=\mathbf{0}.
\]
Therefore,
\[
\mathbf{Q}\widehat{\mathbf{X}}_{1\mid \tau}^\star
=
\mathbf{Q}\mathbf{X}_\tau^\star
+
(1-\tau)\mathbf{Q}\mathbf{v}^\star(\tau,\mathbf{X}_\tau^\star)
=
\mathbf{0}.
\]
Thus $\widehat{\mathbf{X}}_{1\mid \tau}^\star\in\mathcal{C}_L$, and since $\mathbf{P}$ is a projection onto $\mathcal{C}_L$,
\[
\mathbf{P}(\widehat{\mathbf{X}}_{1\mid \tau}^\star)
=
\widehat{\mathbf{X}}_{1\mid \tau}^\star.
\]
Hence
\[
\|\mathbf{P}(\widehat{\mathbf{X}}_{1\mid \tau}^\star) - \mathbf{X}_{1\mid \tau}^\star\|_F
=
\|\widehat{\mathbf{X}}_{1\mid \tau}^\star - \mathbf{X}_{1\mid \tau}^\star\|_F.
\]
Combining this equality with \cref{eq:eci_deviation_exact_app} and \cref{eq:rectified_second_order_bound_app} gives
\begin{equation}
\big\|\mathcal{T}_\tau(\mathbf{X}_\tau^\star) - \mathbf{X}_\tau^\star\big\|_F
\le
\tau\,\|\mathbf{X}_{1\mid \tau}^\star-\widehat{\mathbf{X}}_{1\mid \tau}^\star\|_F
\le
\frac{\tau^2}{2}\,\kappa(\tau)\,(1-\tau).
\label{eq:eci_extra_term_app}
\end{equation}

\Cref{eq:eci_extra_term_app} is the additional perturbation term referenced in the main text discussion in Section~\ref{sec:variants}. The comparison with tangent constrained flows is immediate: solving \cref{eq:ideal_constrained_ode_app} does not apply any instantaneous replacement map, so it does not incur this term.
\section{Continuous Coherence Guidance Bound}
\label{app:coherence_guidance}

This appendix derives \cref{eq:hcfm_incoh_bound} on the forecast horizon and states the corresponding trajectory-level version.

Assume that \(\mathbf{X}(\tau)\) is absolutely continuous in \(\tau\), that the residual terms below are integrable along the trajectory, and that
\[
\lambda(\tau)\ge 0
\quad
\text{for almost every } \tau\in[0,1].
\]
All differential identities and inequalities below are understood to hold almost everywhere. Define
\[
\Gamma(\tau):=\int_0^\tau \lambda(u)\,du.
\]

Fix a future time index \(\ell>T\). By~\cref{eq:phi_past},
\[
\big(\nabla_{\mathbf X}\Phi_{\mathrm{past}}(\mathbf X(\tau))\big)_\ell
=
\mathbf 0.
\]
Assume that \(\mathbf P\) is idempotent and define
\[
\mathbf Q:=\mathbf I-\mathbf P.
\]
Then
\[
\mathbf P^2=\mathbf P,
\qquad
\mathbf Q^2=\mathbf Q,
\qquad
\mathbf Q\mathbf P=\mathbf 0.
\]

For the Euclidean coherence penalty in ~\cref{eq:coh},
\[
\nabla_{\mathbf X}\Phi_{\mathrm{coh}}(\mathbf X)
=
\mathbf Q^\top\mathbf Q\mathbf X.
\]
When \(\mathbf P\) is orthogonal, this reduces to \(\mathbf Q\mathbf X\). The argument below only uses idempotence.

On a future slice \(\ell>T\), the guided dynamics satisfy
\[
\frac{d\mathbf x_\ell(\tau)}{d\tau}
=
\big(\mathbf R_\theta(\tau,\mathbf X(\tau))\big)_\ell
-
\lambda(\tau)
\mathbf Q^\top\mathbf Q\mathbf x_\ell(\tau).
\]
Multiplying by \(\mathbf Q\) gives
\[
\frac{d}{d\tau}
\big(\mathbf Q\mathbf x_\ell(\tau)\big)
=
\mathbf Q
\big(\mathbf R_\theta(\tau,\mathbf X(\tau))\big)_\ell
-
\lambda(\tau)
\mathbf Q\mathbf Q^\top\mathbf Q\mathbf x_\ell(\tau).
\]

Taking the Euclidean inner product with \(\mathbf Q\mathbf x_\ell(\tau)\), we obtain
\[
\begin{aligned}
\frac12
\frac{d}{d\tau}
\|\mathbf Q\mathbf x_\ell(\tau)\|_2^2
&=
\left\langle
\mathbf Q\mathbf x_\ell(\tau),
\mathbf Q
\big(\mathbf R_\theta(\tau,\mathbf X(\tau))\big)_\ell
\right\rangle
\\
&\quad
-
\lambda(\tau)
\left\langle
\mathbf Q\mathbf x_\ell(\tau),
\mathbf Q\mathbf Q^\top\mathbf Q\mathbf x_\ell(\tau)
\right\rangle .
\end{aligned}
\]

The key point is that the damping term controls the incoherent component since \(\mathbf Q^2=\mathbf Q\), we have:
\[
\|\mathbf Q\mathbf x_\ell(\tau)\|_2^2
=
\left\langle
\mathbf Q\mathbf x_\ell(\tau),
\mathbf Q^2\mathbf x_\ell(\tau)
\right\rangle
=
\left\langle
\mathbf Q^\top\mathbf Q\mathbf x_\ell(\tau),
\mathbf Q\mathbf x_\ell(\tau)
\right\rangle .
\]
By Cauchy--Schwarz,
\[
\|\mathbf Q\mathbf x_\ell(\tau)\|_2
\le
\|\mathbf Q^\top\mathbf Q\mathbf x_\ell(\tau)\|_2,
\]
with the zero case being immediate. Therefore,
\[
\left\langle
\mathbf Q\mathbf x_\ell(\tau),
\mathbf Q\mathbf Q^\top\mathbf Q\mathbf x_\ell(\tau)
\right\rangle
=
\|\mathbf Q^\top\mathbf Q\mathbf x_\ell(\tau)\|_2^2
\ge
\|\mathbf Q\mathbf x_\ell(\tau)\|_2^2.
\]

Using this bound and applying Cauchy--Schwarz to the residual term gives
\[
\frac12
\frac{d}{d\tau}
\|\mathbf Q\mathbf x_\ell(\tau)\|_2^2
\le
\|\mathbf Q\mathbf x_\ell(\tau)\|_2
\left\|
\mathbf Q
\big(\mathbf R_\theta(\tau,\mathbf X(\tau))\big)_\ell
\right\|_2
-
\lambda(\tau)
\|\mathbf Q\mathbf x_\ell(\tau)\|_2^2.
\]
Since \(\lVert\mathbf Q\mathbf x_\ell(\tau)\rVert_2\) is absolutely continuous, this implies
\[
\frac{d}{d\tau}
\|\mathbf Q\mathbf x_\ell(\tau)\|_2
\le
-\lambda(\tau)
\|\mathbf Q\mathbf x_\ell(\tau)\|_2
+
\left\|
\mathbf Q
\big(\mathbf R_\theta(\tau,\mathbf X(\tau))\big)_\ell
\right\|_2
\]
almost everywhere. At points where
\(\|\mathbf Q\mathbf x_\ell(\tau)\|_2>0\), this follows by dividing the previous inequality by
\(\|\mathbf Q\mathbf x_\ell(\tau)\|_2\). At differentiability points where
\(\|\mathbf Q\mathbf x_\ell(\tau)\|_2=0\), the derivative of this nonnegative norm is zero, so the same inequality holds.

Since \(\Gamma'(\tau)=\lambda(\tau)\) almost everywhere, the preceding inequality gives
\[
\frac{d}{d\tau}
\left(
e^{\Gamma(\tau)}
\|\mathbf Q\mathbf x_\ell(\tau)\|_2
\right)
\le
e^{\Gamma(\tau)}
\left\|
\mathbf Q
\big(\mathbf R_\theta(\tau,\mathbf X(\tau))\big)_\ell
\right\|_2 .
\]
Integrating from \(0\) to \(\tau\), and then multiplying by \(e^{-\Gamma(\tau)}\), yields
\begin{equation}
\|\mathbf Q\mathbf x_\ell(\tau)\|_2
\le
e^{-\Gamma(\tau)}
\|\mathbf Q\mathbf x_\ell(0)\|_2
+
\int_0^\tau
e^{-(\Gamma(\tau)-\Gamma(s))}
\left\|
\mathbf Q
\big(\mathbf R_\theta(s,\mathbf X(s))\big)_\ell
\right\|_2
\,ds.
\label{eq:hcfm_incoh_bound}
\end{equation}
Equivalently, since
\[
\Gamma(\tau)-\Gamma(s)
=
\int_s^\tau \lambda(u)\,du,
\]
\cref{eq:hcfm_incoh_bound} can be written as
\[
\|\mathbf Q\mathbf x_\ell(\tau)\|_2
\le
e^{-\int_0^\tau \lambda(u)\,du}
\|\mathbf Q\mathbf x_\ell(0)\|_2
+
\int_0^\tau
e^{-\int_s^\tau \lambda(u)\,du}
\left\|
\mathbf Q
\big(\mathbf R_\theta(s,\mathbf X(s))\big)_\ell
\right\|_2
\,ds.
\]

The same argument gives the block-level version over the whole forecast horizon. Define
\[
\mathbf X_{\mathrm{future}}(\tau)
:=
\big(\mathbf X(\tau)\big)_{T+1:L}.
\]
Because \(\mathbf Q\) acts independently on each column, the Frobenius-norm version is
\[
\|\mathbf Q\mathbf X_{\mathrm{future}}(\tau)\|_F
\le
e^{-\Gamma(\tau)}
\|\mathbf Q\mathbf X_{\mathrm{future}}(0)\|_F
+
\int_0^\tau
e^{-(\Gamma(\tau)-\Gamma(s))}
\left\|
\mathbf Q
\big(\mathbf R_\theta(s,\mathbf X(s))\big)_{T+1:L}
\right\|_F
\,ds.
\]
Equivalently,
\[
\|\mathbf Q\mathbf X_{\mathrm{future}}(\tau)\|_F
\le
e^{-\int_0^\tau \lambda(u)\,du}
\|\mathbf Q\mathbf X_{\mathrm{future}}(0)\|_F
+
\int_0^\tau
e^{-\int_s^\tau \lambda(u)\,du}
\left\|
\mathbf Q
\big(\mathbf R_\theta(s,\mathbf X(s))\big)_{T+1:L}
\right\|_F
\,ds.
\]

For completeness, on observed past slices \(\ell\le T\), the past-consistency term does not vanish in general. The corresponding projected evolution is
\[
\frac{d}{d\tau}
\big(\mathbf Q\mathbf x_\ell(\tau)\big)
=
\mathbf Q
\big(\mathbf R_\theta(\tau,\mathbf X(\tau))\big)_\ell
-
\lambda(\tau)
\mathbf Q\mathbf Q^\top\mathbf Q\mathbf x_\ell(\tau)
-
w_{\mathrm{past}}
\mathbf Q
\big(
\nabla_{\mathbf X}
\Phi_{\mathrm{past}}(\mathbf X(\tau))
\big)_\ell .
\]
Hence \cref{eq:hcfm_incoh_bound} should be read as a forecast-horizon bound, or more generally as a bound on any slice where the past-consistency gradient is zero.

Finally, consider the projected residual variant
\[
\mathbf v_\theta^{\mathrm{proj}}(\tau,\mathbf X(\tau))
=
\mathbf P\mathbf R_\theta(\tau,\mathbf X(\tau))
-
w_{\mathrm{past}}
\nabla_{\mathbf X}\Phi_{\mathrm{past}}(\mathbf X(\tau)).
\]
For every future slice \(\ell>T\), the past-consistency gradient vanishes, and therefore
\[
\mathbf Q
\frac{d\mathbf x_\ell(\tau)}{d\tau}
=
\mathbf Q\mathbf P
\big(\mathbf R_\theta(\tau,\mathbf X(\tau))\big)_\ell
=
(\mathbf I-\mathbf P)\mathbf P
\big(\mathbf R_\theta(\tau,\mathbf X(\tau))\big)_\ell
=
(\mathbf P-\mathbf P^2)
\big(\mathbf R_\theta(\tau,\mathbf X(\tau))\big)_\ell
=
\mathbf 0.
\]
Thus
\[
\frac{d}{d\tau}
\big(\mathbf Q\mathbf x_\ell(\tau)\big)
=
\mathbf 0.
\]
Since the future initialization uses
\[
\mathbf x_\ell(0)=\mathbf P\boldsymbol\epsilon_\ell,
\]
we have
\[
\mathbf Q\mathbf x_\ell(0)
=
\mathbf Q\mathbf P\boldsymbol\epsilon_\ell
=
\mathbf 0.
\]
Therefore,
\[
\mathbf Q\mathbf x_\ell(\tau)
=
\mathbf 0
\qquad
\forall \tau\in[0,1],
\]
for every future slice \(\ell>T\). Hence the projected residual variant guarantees exact forecast-horizon coherence by construction for any idempotent reconciliation operator \(\mathbf P\), including BU and OLS.

\section{Continuous Unrolled Methods}
\label{app:pnp_to_continuous}

This appendix formalizes the discrete-to-continuous intuition used in the main text; related viewpoints appear in prior work on unrolled optimization and plug-and-play reconstruction \citep{hammernik2018variationalnetwork,aggarwal2019modl}.

We start from the update
\begin{equation}
\mathbf{Z}^{k} = \mathbf{X}^{k} - \eta \,\nabla_{\mathbf{X}} \Phi(\mathbf{X}^{k}),
\qquad
\mathbf{X}^{k+1} = \mathbf{D}_{\theta}(\tau_k, \mathbf{Z}^{k}),
\label{eq:pnp_update_h}
\end{equation}
where $\eta>0$ is a step size, $\tau_k := k\eta$ is the associated time grid, and $\Phi: \mathbb{R}^{D \times L} \to \mathbb{R}$ is a differentiable consistency penalty (data consistency in inverse-problem terminology). The states $\mathbf{X}^k, \mathbf{Z}^k \in \mathbb{R}^{D \times L}$ are trajectory matrices, and $\mathbf{D}_\theta: [0,1] \times \mathbb{R}^{D \times L} \to \mathbb{R}^{D \times L}$ is a learned refinement map. Allowing $\mathbf{D}_\theta$ to depend on flow time $\tau_k$ matches common unrolled networks where parameters may vary by layer, and it also matches the time-dependent vector fields used in flow models.

One formal route from discrete unrolled updates to a continuous-time ODE is to assume a near-identity, step-size-scaled refinement map,
\begin{equation}
\mathbf{D}_\theta(\tau, \mathbf{Z}) = \mathbf{Z} + \eta\,\mathbf{R}_\theta(\tau,\mathbf{Z}) + o(\eta).
\label{eq:denoiser_residual_expansion_h}
\end{equation}
Here $\mathbf{R}_\theta: [0,1] \times \mathbb{R}^{D \times L} \to \mathbb{R}^{D \times L}$ is a vector field bounded on compact sets, and the remainder $o(\eta)$ is uniform on compact sets of $(\tau,\mathbf{Z})$ as $\eta\to 0$. Under this scaling assumption, the discrete update yields the continuous-time residual-plus-consistency dynamics.

Substituting \cref{eq:denoiser_residual_expansion_h} into \cref{eq:pnp_update_h} gives
\begin{align}
\mathbf{X}^{k+1}
&= \mathbf{Z}^k + \eta\,\mathbf{R}_\theta(\tau_k, \mathbf{Z}^k) + o(\eta) \nonumber\\
&= \mathbf{X}^k - \eta\nabla_{\mathbf{X}}\Phi(\mathbf{X}^k) + \eta\,\mathbf{R}_\theta\!\big(\tau_k, \mathbf{X}^k - \eta\nabla_{\mathbf{X}}\Phi(\mathbf{X}^k)\big) + o(\eta).
\label{eq:one_step_expanded}
\end{align}
If $\mathbf{R}_\theta(\tau,\cdot)$ is continuous, then
$\mathbf{R}_\theta(\tau_k, \mathbf{X}^k - \eta\nabla_{\mathbf{X}}\Phi(\mathbf{X}^k)) = \mathbf{R}_\theta(\tau_k, \mathbf{X}^k) + o(1)$ as $\eta\to 0$,
because the argument shifts by $\mathcal{O}(\eta)$ while $\nabla_{\mathbf{X}}\Phi(\mathbf{X}^k)$ remains finite on bounded sets. Plugging this into \cref{eq:one_step_expanded} yields the first-order increment form
\begin{equation}
\mathbf{X}^{k+1} = \mathbf{X}^k + \eta\Big(\mathbf{R}_\theta(\tau_k, \mathbf{X}^k) - \nabla_{\mathbf{X}}\Phi(\mathbf{X}^k)\Big) + o(\eta).
\label{eq:increment_form}
\end{equation}

\Cref{eq:increment_form} already has the structure of a time-discretized ODE. Rearranging,
\begin{equation}
\frac{\mathbf{X}^{k+1}-\mathbf{X}^k}{\eta}
=
\mathbf{R}_\theta(\tau_k, \mathbf{X}^k) - \nabla_{\mathbf{X}}\Phi(\mathbf{X}^k) + o(1).
\label{eq:forward_difference}
\end{equation}
If the iterates sample a smooth curve $\mathbf{X}(\tau)$ in the limit $\eta\to 0$ (for instance, take the piecewise-linear interpolation of the points $\{(\tau_k,\mathbf{X}^k)\}$ and assume it converges to a differentiable limit), then the left-hand side of \cref{eq:forward_difference} is exactly the forward difference quotient for the derivative. Taking $\eta\to 0$ therefore yields the continuous-time dynamics
\begin{equation}
\frac{d \mathbf{X}(\tau)}{d\tau} = \mathbf{R}_\theta(\tau, \mathbf{X}(\tau)) - \nabla_{\mathbf{X}}\Phi(\mathbf{X}(\tau)).
\label{eq:ode_limit_simple}
\end{equation}
This is the continuous-time plug-and-play form used in Section~\ref{sec:method}: the gradient term is the model-based consistency force and the learned term is a residual correction.

\section{Implementation Details}
\label{app:implementation_details}

This appendix describes the neural architectures used to parameterize the learnable residual field $R_\theta$ in our Hierarchical Conditional Flow Matching model.

\subsection{Notation and shapes}
Let $T$ denote the observed context length and $L$ the total trajectory length (context plus forecast). We use two parameterizations of the residual field $\mathbf{R}_\theta$.

For the 1D temporal-CNN variant, computations are performed independently per series. In code, batch and node dimensions are flattened into a single index $BD=B\cdot D$, so the network input and output have shapes
$$
\mathbf{X}(\boldsymbol{\tau}) \in \mathbb{R}^{BD\times L},
\qquad
\boldsymbol{\tau} \in \mathbb{R}^{BD},
\qquad
\mathbf{R}_\theta(\boldsymbol{\tau}, \mathbf{X}(\boldsymbol{\tau}))\in \mathbb{R}^{BD\times L}.
$$

For the 2D U-Net variant, the network acts jointly on the full node-time state. The corresponding tensors have shapes
$$
\mathbf{X}(\boldsymbol{\tau}) \in \mathbb{R}^{B\times D\times L},
\qquad
\boldsymbol{\tau} \in \mathbb{R}^{B},
\qquad
\mathbf{R}_\theta(\boldsymbol{\tau}, \mathbf{X}(\boldsymbol{\tau}))\in \mathbb{R}^{B\times D\times L},
$$
up to the additional channel dimension created after concatenating time features and the observed/forecast mask.

\subsection{Input Data Scaling}
\label{app:scaling}

To ensure numerical stability and scale invariance, we normalize the trajectory $\mathbf{X}$ using a scale factor $s_{b,d}$ calculated for each series $d \in \{1, \ldots, D\}$ in batch $b$. Following our definitions in Section \ref{sec:problem_setup}, let $x_{b,d,\ell} = [\mathbf{X}]_{b,d,\ell}$ denote the value of the trajectory for batch $b$, dimension $d$, at time step $\ell \in \{1, \ldots, L\}$, and let $[\mathbf{Y}_{\mathrm{past}}]_{b,d,\ell}$ be the observed value at time $\ell \in \{1, \ldots, T\}$ with $[\mathbf{M}_{\mathrm{obs}}]_{d,\ell}$ the binary observation mask. We define the local scale $\nu_{b,d}$ as the average absolute value over the observed past context:
\begin{equation}
\nu_{b,d} = \frac{\sum_{\ell=1}^T |[\widetilde{\mathbf{Y}}_{\mathrm{past}}]_{b,d,\ell}| \cdot [\mathbf{M}_{\mathrm{obs}}]_{d,\ell}}{\max(1, \sum_{\ell=1}^T [\mathbf{M}_{\mathrm{obs}}]_{d,\ell})}.
\end{equation}
If a series is entirely unobserved or consists of zeros within the context window, we apply a fallback scale $\bar{\nu}_d$ computed as the average scale for that dimension across the entire batch. The final scale $s_{b,d}$ is given by $\max(s_{\min}, \nu_{b,d})$ if the series has a non-zero observed sum and $\max(s_{\min}, \bar{\nu}_d)$ otherwise, where $s_{\min}= 10^{-10}$ prevents division by zero. Collecting the scales of instance $b$ in
$\bLambda_b:=\operatorname{diag}(s_{b,1},\dots,s_{b,D})$, the normalized trajectory used for
generation is $\bLambda_b^{-1}\mathbf{X}_b$, where $\mathbf{X}_b\in\mathbb{R}^{D\times L}$ is
the trajectory of instance $b$; element-wise,
\begin{equation}
\big[\bLambda_b^{-1}\mathbf{X}_b\big]_{d,\ell}=\frac{x_{b,d,\ell}}{s_{b,d}}
\quad\text{for all } \ell\in\{1,\ldots,L\}.
\end{equation}
The main text and Appendix~\ref{app:coherence_projectors} drop the instance index and write
$\bLambda$.

\subsection{Output Data Scaling}
Let $\mathbf{X}_b(1)$ denote the ODE endpoint of instance $b$, which is in normalized
coordinates. The forecast in original units is the future block of $\bLambda_b\mathbf{X}_b(1)$:
\begin{equation}
\big[\mathbf{Y}_{\mathrm{future}}\big]_{b,d,\eta}=s_{b,d}\,\big[\mathbf{X}_b(1)\big]_{d,T+\eta},
\qquad \eta\in\{1,\ldots,H\},
\end{equation}
where $s_{b,d}$ is the scale factor defined above. The soft-guided variant then applies
$\mathbf{P}$ in these original units (Appendix~\ref{app:coherence_projectors}).

\subsection{Coherence projectors used in the experiments}
\label{app:coherence_projectors}

\paragraph{Projectors.}
Let $N$ be the number of bottom-level series and $\mathbf S\in\{0,1\}^{D\times N}$ the
summation matrix, so that $\mathcal C=\operatorname{range}(\mathbf S)$. The OLS projector
$\mathbf P_{\mathrm{OLS}}=\mathbf S(\mathbf S^\top\mathbf S)^{-1}\mathbf S^\top$ is
orthogonal. The bottom-up projector $\mathbf P_{\mathrm{BU}}=\mathbf S\mathbf E$, where
$\mathbf E\in\{0,1\}^{N\times D}$ selects the bottom-level series
($\mathbf E\mathbf S=\mathbf I_N$), is oblique but idempotent,
$\mathbf P_{\mathrm{BU}}^2=\mathbf S\mathbf E\mathbf S\mathbf E=\mathbf S\mathbf E$, with
the same range $\mathcal C$. Our experiments use $\mathbf P=\mathbf P_{\mathrm{BU}}$.

\paragraph{Normalized coordinates.}
The flow is integrated on the normalized state $\boldsymbol{\Lambda}^{-1}\mathbf X$, where
$\boldsymbol{\Lambda}=\operatorname{diag}(s_1,\dots,s_D)$ holds the per-series scales of
Appendix~\ref{app:scaling}, computed per instance from the observed context only.
Coherence is defined in original units ($\mathbf Q\mathbf X=\mathbf 0$), so the coherent
set in normalized coordinates is $\boldsymbol{\Lambda}^{-1}\mathcal C$, and we use
\begin{equation}
\mathbf P_{\boldsymbol{\Lambda}}:=\boldsymbol{\Lambda}^{-1}\mathbf P\boldsymbol{\Lambda},
\qquad
\mathbf Q_{\boldsymbol{\Lambda}}:=\mathbf I-\mathbf P_{\boldsymbol{\Lambda}}
=\boldsymbol{\Lambda}^{-1}\mathbf Q\boldsymbol{\Lambda}.
\end{equation}
These satisfy
(i) $\mathbf P_{\boldsymbol{\Lambda}}^2=\boldsymbol{\Lambda}^{-1}\mathbf P^2\boldsymbol{\Lambda}
=\mathbf P_{\boldsymbol{\Lambda}}$;
(ii) $\operatorname{range}(\mathbf P_{\boldsymbol{\Lambda}})=\boldsymbol{\Lambda}^{-1}\mathcal C$; and
(iii) $\mathbf Q_{\boldsymbol{\Lambda}}(\boldsymbol{\Lambda}^{-1}\mathbf X)
=\boldsymbol{\Lambda}^{-1}\mathbf Q\mathbf X$, hence
$\mathbf Q_{\boldsymbol{\Lambda}}(\boldsymbol{\Lambda}^{-1}\mathbf X)=\mathbf 0
\iff\mathbf Q\mathbf X=\mathbf 0$.
Let $\mathcal B(i)$ denote the bottom-level descendants of node $i$
($\mathcal B(i)=\{i\}$ for a leaf). Applying the unconjugated $\mathbf P_{\mathrm{BU}}$
to $\boldsymbol{\Lambda}^{-1}\mathbf X$ would impose
$x_i/s_i=\sum_{j\in\mathcal B(i)}x_j/s_j$ on each column, which is not the aggregation
constraint unless all scales within a subtree coincide. The conjugated projector
instead gives
\begin{equation}
(\mathbf P_{\boldsymbol{\Lambda}}\mathbf z)_i=\frac{1}{s_i}\sum_{j\in\mathcal B(i)}s_j z_j,
\end{equation}
so it preserves the leaves and aggregates them with scale-ratio weights. In practice
$\mathbf P_{\boldsymbol{\Lambda}}\mathbf z
=\boldsymbol{\Lambda}^{-1}\mathbf P(\boldsymbol{\Lambda}\mathbf z)$, so no per-instance
$D\times D$ matrix is formed.

\paragraph{Use in HCFM.}
$\mathbf P_{\boldsymbol{\Lambda}}$ and $\mathbf Q_{\boldsymbol{\Lambda}}$ enter the coherence
penalty (\cref{eq:coh}), the projected residual (\cref{eq:proj}), the
initialization (\cref{eq:endpoints}), the tangency penalty (\cref{eq:reg}) and the
coherence error (\cref{eq:ce}). The penalty
$\tfrac12\|\mathbf Q_{\boldsymbol{\Lambda}}\mathbf x_\ell\|_2^2
=\tfrac12\|\boldsymbol{\Lambda}^{-1}\mathbf Q\boldsymbol{\Lambda}\mathbf x_\ell\|_2^2$
measures each node's incoherence relative to its own scale, so the guidance weights do
not depend on the magnitude of the data. The proofs in Appendices~\ref{app:tangent_vs_eci}
and~\ref{app:coherence_guidance} use only idempotence of $\mathbf P$ and hold verbatim for
$\mathbf P_{\boldsymbol{\Lambda}}$; in particular,
$\mathbf Q_{\boldsymbol{\Lambda}}\mathbf x_\ell(\tau)=\mathbf 0$ implies exact coherence
of $\boldsymbol{\Lambda}\mathbf x_\ell(\tau)$ in original units. When the data are
nonnegative and coherent and no fallback scale is active, the mean-absolute scales are
additive, $s_i=\sum_{j\in\mathcal B(i)}s_j$; each aggregate of
$\mathbf P_{\boldsymbol{\Lambda}}\boldsymbol{\epsilon}$ is then a convex combination of
leaf noises with variance $\sum_{j\in\mathcal B(i)}(s_j/s_i)^2\le 1$, matching the unit
scale of the normalized data. After integration, the future block is mapped back to
original units by $\boldsymbol{\Lambda}$, where the
soft-guided variant applies $\mathbf P$.

\subsection{Coherence-guidance weight schedule}
\label{app:lambda_schedule}

In the main text, $\lambda(\tau)\ge 0$ denotes the coherence-guidance weight used
in the soft-guided vector field. In our implementation, $\lambda(\tau)$ is
piecewise constant over $J=8$ uniform time bins on $\tau\in[0,1]$. For the
$j$-th bin, where $j\in\{1,\dots,J\}$, we set
\[
\lambda_j
=
\operatorname{softplus}(\rho_j)+\lambda_{\mathrm{base}},
\]
where $\rho_j\in\mathbb{R}$ is an unconstrained trainable scalar and
$\lambda_{\mathrm{base}}=0.1$ is fixed.

This parameterization guarantees a strictly positive guidance weight:
\[
\lambda_j \ge \lambda_{\mathrm{base}}>0.
\]
\revision{This parameterization keeps guidance strictly positive in the default soft-guided model. The no-guidance ablation in \Cref{app:importance_coherence_guidance} overrides the schedule by setting $\lambda(\tau)=0$ during sampling while reusing the trained checkpoints.} We initialize all schedule parameters as $\rho_j=0$, which
gives
$
\lambda_j
\approx 0.793
$
at initialization.

The purpose of learning the schedule is to adapt the strength of the coherence
pull when the training data contain small aggregation inconsistencies or noise.
The coherence-guidance part of the vector field is
\[
-\lambda(\tau)\nabla_{\mathbf X}\Phi_{\mathrm{coh}}(\mathbf X(\tau))
=
-\lambda(\tau)\mathbf {\QL}^\top \mathbf {\QL}\mathbf X(\tau) .
\]
Therefore, the direct learning signal for $\rho_j$ through this term is present
only when the coherence residual $\mathbf \QL\mathbf X(\tau)$ is nonzero. If the
training interpolants are exactly coherent, this term vanishes and the schedule
receives little or no gradient from the coherence-guidance component; in that
case, the positive initialization and the lower bound keep the guidance active.
When the data are only approximately coherent, the nonzero residual
$\mathbf \QL\mathbf X(\tau)$ provides a signal for adapting the bin weights.

The theoretical coherence-guidance bound in
Appendix~\ref{app:coherence_guidance} is unaffected by whether the schedule is
fixed manually or learned during training. The proof only requires that
$\lambda(\tau)$ is nonnegative during the ODE solve, which is guaranteed by the
softplus parameterization and the positive base term.

\subsection{Hyperparameter settings}
\label{app:hparam_summary}
To make the experimental configuration explicit, we summarize the key guidance and regularization hyperparameters here. We set the base $\alpha$ and $\beta$ to $0.1$, as this already provided good results in the soft-guided variant, set $w_{\mathrm{past}}=20$, and use $\lambda_{\mathrm{adv}}=0.1$. For sampling we use Heun's method with 20 ODE steps. These loss weights were selected heuristically to balance objective magnitudes and shared across all six benchmarks.
\begin{center}
\small
\begin{tabular}{ll}
\toprule
Quantity & Value \\
\midrule
$\alpha$ (coherence strength) & $0.1$ \\
$\beta$ (consistency strength) & $0.1$ \\
$w_{\mathrm{past}}$ & $20$ \\
$\lambda_{\mathrm{adv}}$ & $0.1$ \\
$\lambda(t)$ schedule & $J=8$ bins; $\lambda_j=\mathrm{softplus}(\rho_j)+\lambda_{\mathrm{base}}$, $\lambda_{\mathrm{base}}=0.1$ \\
ODE solver & Heun \\
Default ODE steps (sampling) & $20$ \\
\bottomrule
\end{tabular}
\end{center}

\subsection{Residual network architectures}
\label{app:residual_network_architectures}
In all experiments, $\mathbf{R}_\theta$ is conditioned on the current state and the flow time, $(\mathbf{X}(\tau), \tau)$. This isolates the role of the neural architecture to the parameterization of the residual field itself, while conditioning on the observed past and enforcement of hierarchical coherence enter through the explicit terms in the overall vector field. We study two parameterizations of $\mathbf{R}_\theta$.

\subsubsection*{1D temporal CNN (HCFM-MQCNN)}
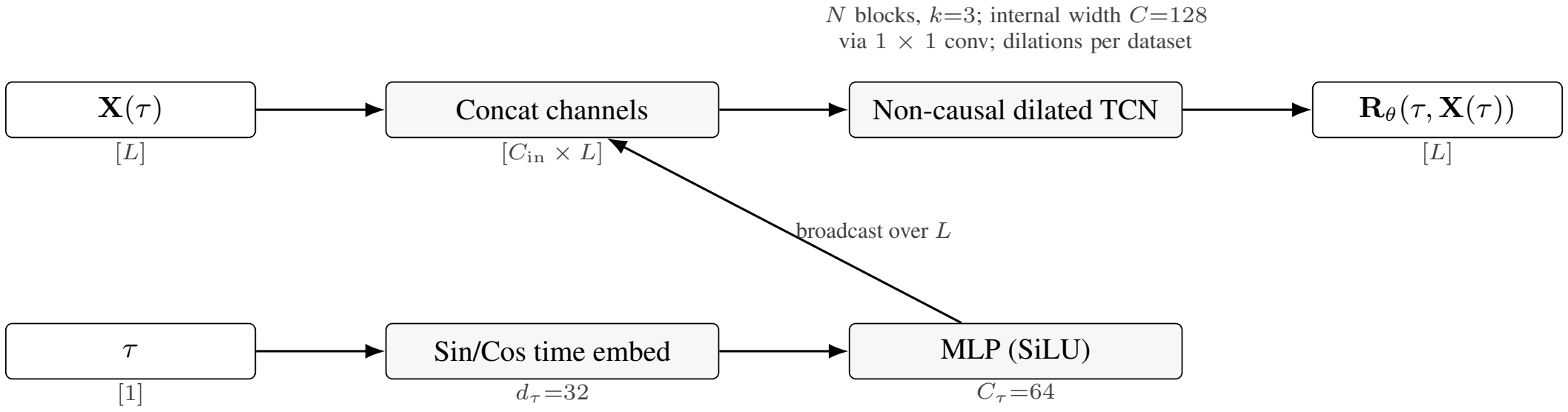
\begin{figure}[t]
  \centering
  \resizebox{\linewidth}{!}{

\begin{tikzpicture}[>=Latex,
  main/.style={draw, rounded corners=2pt, align=center, minimum height=6mm, minimum width=27mm, inner sep=2pt, font=\small},
  op/.style={draw, rounded corners=2pt, align=center, minimum height=6mm, minimum width=36mm, inner sep=2pt, fill=gray!6, font=\small},
  param/.style={font=\scriptsize, text=black!75, inner sep=0pt, align=center},
  arr/.style={->, line width=0.7pt},
  node distance=9mm and 14mm
]

\node[main] (y) {$\mathbf{X}(\tau)$};
\node[param, below=1pt of y] {$[L]$};

\node[op, right=of y] (cat) {Concat channels};
\node[param, below=1pt of cat] {$[C_{\mathrm{in}}\times L]$};

\node[op, right=of cat] (tcn) {Non-causal dilated TCN};
\node[param, above=3mm of tcn, text width=46mm] (tcnnote)
  {$N$ blocks, $k{=}3$; internal width $C{=}128$ via $1\times1$ conv; dilations per dataset};

\node[main, right=of tcn] (out) {$\mathbf{R}_\theta(\tau,\mathbf{X}(\tau))$};
\node[param, below=1pt of out] {$[L]$};

\node[main, below=20mm of y] (t) {$\tau$};
\node[param, below=1pt of t] {$[1]$};

\node[op, below=20mm of cat] (temb) {Sin/Cos time embed};
\node[param, below=1pt of temb] {$d_\tau{=}32$};

\node[op, below=20mm of tcn] (tmlp) {MLP (SiLU)};
\node[param, below=1pt of tmlp] {$C_\tau{=}64$};

\draw[arr] (y) -- (cat);
\draw[arr] (cat) -- (tcn);
\draw[arr] (tcn) -- (out);

\draw[arr] (t) -- (temb);
\draw[arr] (temb) -- (tmlp);
\draw[arr] (tmlp) -- node[midway, right, font=\scriptsize, text=black!75]{broadcast over $L$} (cat);

\path (y) -- (out) node[midway]{};

\end{tikzpicture}}
  \caption{1D residual network used in HCFM-MQCNN. The model takes the current series trajectory $\mathbf{X}(\tau) \in \mathbb{R}^{L}$ and the flow time $\tau \in [0,1]$, embeds $\tau$ with a sinusoidal feature map followed by an MLP, broadcasts the time features across the length-$L$ axis, concatenates them with $\mathbf{X}(\tau)$ as channels, and predicts a residual correction over $L$ with a non-causal dilated TCN.}
  \label{fig:residual_arch}
\end{figure}

Figure~\ref{fig:residual_arch} summarizes the 1D architecture. The network has two main components: a time embedding block and a non-causal dilated temporal convolutional network operating over the length-$L$ axis. This parameterization computes independently per series. As a result, any cross-series coupling arises from the explicit coherence and past consistency dynamics rather than from learned mixing inside the residual field.

\subsubsection*{Time embedding}
For each scalar flow time $\tau\in[0,1]$ we compute a sinusoidal time embedding of dimension $d_\tau=32$, followed by a two-layer MLP with SiLU activations that maps to a hidden size of $C_\tau=64$. The resulting vector in $\mathbb{R}^{C_\tau}$ is broadcast across the $L$ steps and treated as additional input channels.

\subsubsection*{Non-causal dilated TCN over length $L$}
Let $C_{\mathrm{in}}=1+C_\tau$ denote the total number of input channels, consisting of the state channel $\mathbf{X}(\tau)$ and the broadcast time channels. We map these channels to an internal width $C=128$ using a $1\times 1$ convolution. We then apply a stack of $N$ non-causal temporal blocks with residual connections. Each block contains two 1D convolutions with kernel size $k=3$, ReLU activations, dropout, and a residual skip. The convolutions use symmetric padding (``same'' padding) so that the length $L$ is preserved. A final $1\times 1$ convolution maps back to a single output channel, producing the residual correction $\mathbf{R}_\theta(\tau, \mathbf{X}(\tau))\in\mathbb{R}^{L}$.

\subsubsection*{2D U-Net over the $D\times L$ state (HCFM-UNet)}
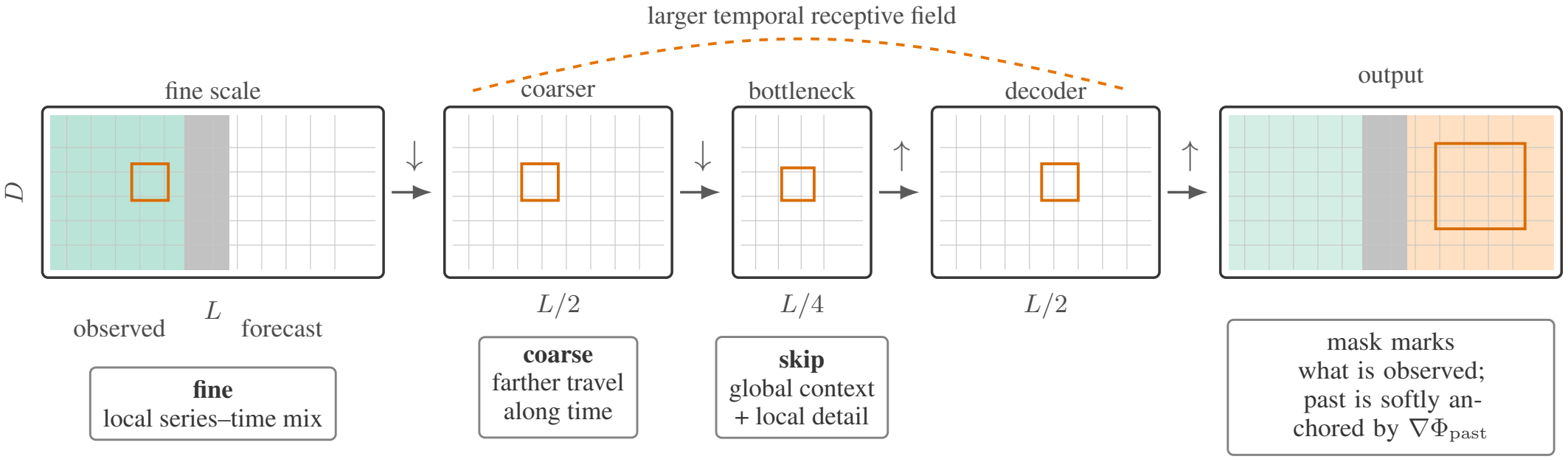
\begin{figure}[!ht]
  \centering

\providecolor{ink}{RGB}{35,35,35}
\providecolor{muted}{RGB}{90,90,90}
\providecolor{tealL}{RGB}{0,128,128}
\providecolor{gray2}{RGB}{180,180,180}

\usetikzlibrary{calc,arrows.meta}

{\small
\[
\begin{aligned}
    \mathbf{R}_{\theta}(\tau, \mathbf{X}(\tau), \mathbf{M}) &= \mathrm{U\!\text{-}\!Net}(\mathbf{X}(\tau), \mathbf{M}, \tau) \\
    \frac{d\mathbf{X}(\tau)}{d\tau} &= \mathbf{R}_{\theta}(\tau, \mathbf{X}(\tau), \mathbf{M}) - \lambda(\tau)\nabla_{\mathbf{X}}\Phi_{\mathrm{coh}}(\mathbf{X}(\tau)) - w_{\mathrm{past}}\nabla_{\mathbf{X}}\Phi_{\mathrm{past}}(\mathbf{X}(\tau))
\end{aligned}
\]
}

\vspace{0.25cm}

\resizebox{\linewidth}{!}{%
\begin{tikzpicture}[x=1cm,y=1cm, >=Latex, every node/.style={inner sep=0pt, outer sep=0pt}]
  \tikzset{
    statebox/.style={rounded corners=2pt, draw=ink!90, line width=0.9pt, fill=white},
    gridline/.style={draw=ink!25, line width=0.30pt},
    legend/.style={rounded corners=2pt, draw=ink!55, fill=white, line width=0.75pt, font=\footnotesize, text=ink!90, align=center, inner sep=4.5pt},
    note/.style={font=\footnotesize, text=ink!80, align=center},
  }

  \def\H{2.10}
  \def\Wbig{4.20}
  \def\Wmid{2.80}
  \def\Wbn{1.70}
  \def\gap{0.75}

  \coordinate (A) at (0,0);
  \coordinate (B) at (\Wbig+\gap,0);
  \coordinate (C) at (\Wbig+\gap+\Wmid+\gap,0);
  \coordinate (E) at (\Wbig+\gap+\Wmid+\gap+\Wbn+\gap,0);
  \coordinate (D) at (\Wbig+\gap+\Wmid+\gap+\Wbn+\gap+\Wmid+\gap,0);

  \draw[statebox] (A) rectangle ++(\Wbig,\H);
  \fill[tealL!45] ($(A)+(0.10,0.10)$) rectangle ++(1.65,\H-0.20);
  \fill[gray2!95] ($(A)+(1.75,0.10)$) rectangle ++(0.55,\H-0.20);
  \foreach \x in {0.30,0.60,...,3.90} {\draw[gridline] ($(A)+(\x,0.10)$) -- ($(A)+(\x,\H-0.10)$);}  
  \foreach \y in {0.40,0.70,...,1.80} {\draw[gridline] ($(A)+(0.10,\y)$) -- ($(A)+(\Wbig-0.10,\y)$);} 
  \draw[draw=orange!85!black, line width=1.0pt] ($(A)+(1.10,0.95)$) rectangle ++(0.45,0.45);
  \node[note] at ($(A)+(\Wbig/2,\H+0.20)$) {fine scale};
  \node[note] at ($(A)+(\Wbig/2,-0.40)$) {$L$};
  \node[note, rotate=90] at ($(A)+(-0.35,\H/2)$) {$D$};
  \node[note] at ($(A)+(0.95,-0.62)$) {observed};
  \node[note] at ($(A)+(2.95,-0.62)$) {forecast};

  \draw[statebox] (B) rectangle ++(\Wmid,\H);
  \foreach \x in {0.30,0.60,...,2.50} {\draw[gridline] ($(B)+(\x,0.10)$) -- ($(B)+(\x,\H-0.10)$);}  
  \foreach \y in {0.40,0.70,...,1.80} {\draw[gridline] ($(B)+(0.10,\y)$) -- ($(B)+(\Wmid-0.10,\y)$);} 
  \draw[draw=orange!85!black, line width=1.0pt] ($(B)+(0.95,0.95)$) rectangle ++(0.45,0.45);
  \node[note] at ($(B)+(\Wmid/2,\H+0.20)$) {coarser};
  \node[note] at ($(B)+(\Wmid/2,-0.35)$) {$L/2$};

  \draw[statebox] (C) rectangle ++(\Wbn,\H);
  \foreach \x in {0.28,0.56,...,1.35} {\draw[gridline] ($(C)+(\x,0.10)$) -- ($(C)+(\x,\H-0.10)$);}  
  \foreach \y in {0.40,0.70,...,1.80} {\draw[gridline] ($(C)+(0.10,\y)$) -- ($(C)+(\Wbn-0.10,\y)$);} 
  \draw[draw=orange!85!black, line width=1.0pt] ($(C)+(0.60,0.95)$) rectangle ++(0.40,0.40);
  \node[note] at ($(C)+(\Wbn/2,\H+0.20)$) {bottleneck};
  \node[note] at ($(C)+(\Wbn/2,-0.35)$) {$L/4$};

  \draw[statebox] (E) rectangle ++(\Wmid,\H);
  \foreach \x in {0.30,0.60,...,2.50} {\draw[gridline] ($(E)+(\x,0.10)$) -- ($(E)+(\x,\H-0.10)$);}  
  \foreach \y in {0.40,0.70,...,1.80} {\draw[gridline] ($(E)+(0.10,\y)$) -- ($(E)+(\Wmid-0.10,\y)$);} 
  \draw[draw=orange!85!black, line width=1.0pt] ($(E)+(1.35,0.95)$) rectangle ++(0.45,0.45);
  \node[note] at ($(E)+(\Wmid/2,\H+0.20)$) {decoder};
  \node[note] at ($(E)+(\Wmid/2,-0.35)$) {$L/2$};

  \draw[statebox] (D) rectangle ++(\Wbig,\H);
  \fill[tealL!28]  ($(D)+(0.10,0.10)$) rectangle ++(1.65,\H-0.20);
  \fill[gray2!95]  ($(D)+(1.75,0.10)$) rectangle ++(0.55,\H-0.20);
  \fill[orange!24] ($(D)+(2.30,0.10)$) rectangle ++(\Wbig-2.40,\H-0.20);
  \foreach \x in {0.30,0.60,...,3.90} {\draw[gridline] ($(D)+(\x,0.10)$) -- ($(D)+(\x,\H-0.10)$);}  
  \foreach \y in {0.40,0.70,...,1.80} {\draw[gridline] ($(D)+(0.10,\y)$) -- ($(D)+(\Wbig-0.10,\y)$);} 
  \draw[draw=orange!85!black, line width=1.0pt] ($(D)+(2.65,0.60)$) rectangle ++(1.10,1.05);
  \node[note] at ($(D)+(\Wbig/2,\H+0.35)$) {output};

  \draw[-{Latex[length=2.4mm]}, line width=0.9pt, draw=muted] ($(A)+(\Wbig+0.10,\H/2)$) -- ($(B)+(-0.15,\H/2)$);
  \draw[-{Latex[length=2.4mm]}, line width=0.9pt, draw=muted] ($(B)+(\Wmid+0.10,\H/2)$) -- ($(C)+(-0.15,\H/2)$);
  \draw[-{Latex[length=2.4mm]}, line width=0.9pt, draw=muted] ($(C)+(\Wbn+0.10,\H/2)$) -- ($(E)+(-0.15,\H/2)$);
  \draw[-{Latex[length=2.4mm]}, line width=0.9pt, draw=muted] ($(E)+(\Wmid+0.10,\H/2)$) -- ($(D)+(-0.15,\H/2)$);

  \node[font=\large, text=muted] at ($(A)+(\Wbig+0.38,\H/2+0.45)$) {$\downarrow$};
  \node[font=\large, text=muted] at ($(B)+(\Wmid+0.38,\H/2+0.45)$) {$\downarrow$};
  \node[font=\large, text=muted] at ($(C)+(\Wbn+0.38,\H/2+0.45)$) {$\uparrow$};
  \node[font=\large, text=muted] at ($(E)+(\Wmid+0.38,\H/2+0.45)$) {$\uparrow$};

  \draw[dashed, line width=1.0pt, draw=orange!90!black]
    ($(B)+(0.35,\H+0.20)$)
    .. controls ($(C)+(0.20,\H+1.05)$) and ($(C)+(\Wbn-0.20,\H+1.05)$) ..
    ($(E)+(\Wmid-0.35,\H+0.20)$)
    node[midway, above=2pt, font=\footnotesize, text=ink!80, fill=white, inner sep=1.5pt]
    {larger temporal receptive field};

  \node[legend] at ($(A)+(\Wbig/2,-1.55)$) {\textbf{fine}\\local series--time mix};
  \node[legend] at ($(B)+(\Wmid/2,-1.35)$) {\textbf{coarse}\\farther travel\\along time};
  \node[legend] at ($(C)+(\Wbn/2,-1.35)$) {\textbf{skip}\\global context\\+ local detail};
  \node[legend, text width=3.7cm] at ($(D)+(\Wbig/2,-1.35)$) {mask marks what is observed;\\past is softly anchored by $\nabla\Phi_{\mathrm{past}}$};

\end{tikzpicture}%
}
  \caption{2D U-Net parameterization of the residual field $R_\theta$ used in HCFM-UNet. The U-Net operates on the node--time grid $(D\times L)$ with multiscale temporal downsampling (along $L$ only), so deeper layers have a larger temporal receptive field; skip connections merge coarse global context with fine local structure. The observed/forecast mask indicates which part of the trajectory is given, while past anchoring and coherence enforcement are handled by the explicit gradient terms in the overall vector field.}
  \label{fig:unet_2d_arch_appendix}
\end{figure}

Figure~\ref{fig:unet_2d_arch_appendix} summarizes the 2D U-Net parameterization used in HCFM-UNet. The second parameterization acts directly on the full node--time state and therefore allows the learned residual field itself to mix information across series and time. We stack the current state $\mathbf{X}(\tau)$, a binary observed/forecast mask, and broadcast time features as input channels and process the resulting tensor with a 2D U-Net on the $(D, L)$ grid. A single 2D convolution can be viewed as a shared local interaction rule: nearby entries interact according to relative offset, and stacking such layers expands the interaction radius. The encoder--decoder structure makes these interactions multiscale. In our implementation, downsampling is applied only along the time axis, so coarse layers gain a larger temporal receptive field without collapsing the node axis. Skip connections then combine coarse global context with fine local detail in the decoder. The output is mapped back to $\mathbb{R}^{D\times L}$ to produce the residual correction $\mathbf{R}_\theta(\tau, \mathbf{X}(\tau))$.

For HCFM-MQCNN, we use the dataset-specific MQCNN configurations from
CLOVER~\citep{olivares2024clover}, but remove the cross-series module. The model
therefore keeps the same per-series temporal convolutional and decoder
configuration as CLOVER, while cross-series interactions are handled by the
explicit hierarchy operators and coherence regularizers in HCFM.

For HCFM-UNet, we use a modified DDPM++-style \citep{song_score-based_2021} U-Net that downsamples only along
the time dimension and keeps the hierarchy-node dimension at fixed resolution.
The channel multiplier schedule is $[1,2,4]$ for all datasets. We use $8$ base
channels with dropout $0.2$ for Labour and Tourism-S, and $16$ base channels with
dropout $0.1$ for \texttt{Traffic}, \texttt{Tourism-L}, \texttt{Wiki}, and \texttt{Favorita}. These settings were
chosen using the validation set in each respective dataset.

\paragraph{Sensitivity to series ordering.}
Convolutions along the series axis are not invariant to arbitrary node permutations. We therefore evaluate the four orderings in Table~\ref{tab:node_order_sensitivity} (the original and three random permutations), retraining HCFM-UNet separately for the original ordering and each of three random permutations.
The permutations are applied consistently to the data and hierarchy operators and accounted for during evaluation.

Using each dataset’s HCFM-UNet mean $\pm$ one standard deviation from Table~\ref{tab:all_scrps_updated} as a descriptive reference band, 19 of the 20 reported ordering means in Table~\ref{tab:node_order_sensitivity} fall within the corresponding band.
All permutations satisfy this comparison on \texttt{Traffic},
\texttt{Tourism-S}, \texttt{Tourism-L}, and \texttt{Wiki}, while \texttt{Labour} Order~3 (\num{0.0107}) falls outside of the band, indicating some sensitivity to series ordering. In most tested orderings, performance is kept
within the scale of the across-window variation reported in the main
experiments.

\begin{table}[!ht]
\centering
\caption{Sensitivity of HCFM-UNet to series ordering. Overall sCRPS means from separately
retrained models. The final column gives the HCFM-UNet mean $\pm$
standard deviation across three rolling windows from
Table~\ref{tab:all_scrps_updated}.
$\dagger$ marks a shuffled mean outside the corresponding reference
mean $\pm$ one SD band.}
\label{tab:node_order_sensitivity}
\vspace{2pt}

\footnotesize
\setlength{\tabcolsep}{3pt}
\renewcommand{\arraystretch}{1.1}
\begin{tabular*}{\textwidth}{@{\extracolsep{\fill}}lccccc@{}}
\toprule
Dataset & Order 1 & Order 2 & Order 3 & Order 4
& \shortstack[c]{Table~\ref{tab:all_scrps_updated} reference} \\
\midrule
Labour & \num{0.0094} & \num{0.0093} & \num{0.0107}$^{\dagger}$ & \num{0.0093} & \pmnum{0.009255}{0.000289} \\
Tourism-S & \num{0.086748} & \num{0.088955} & \num{0.085573} & \num{0.081761} & \pmnum{0.080762}{0.011676} \\
Tourism-L & \num{0.1364} & \num{0.1392} & \num{0.1315} & \num{0.1328} & \pmnum{0.136625}{0.006918} \\
Traffic & \num{0.0209} & \num{0.0236} & \num{0.0221} & \num{0.0280} & \pmnum{0.024452}{0.012240} \\
Wiki & \num{0.1939} & \num{0.1920} & \num{0.1897} & \num{0.1890} & \pmnum{0.1838}{0.0981} \\
\bottomrule
\end{tabular*}
\end{table}

\subsection{Computational Resources}

All experiments were run on a machine with a second-generation AMD EPYC 7R32 processor, 64 vCPUs, 256 GiB of RAM, and one NVIDIA A10G GPU with 22 GiB of GPU memory. The environment was standardized using Python 3.12, with PyTorch serving as the foundation for all core architectural and dynamical system implementations.

To ensure complete experimental reproducibility, we list all Python libraries used and their versions in Table \ref{tab:software_dependencies}.

\begin{table}[!ht]
\centering
\caption{Software dependencies within the experimental pipeline.}
\label{tab:software_dependencies}
\small
\begin{tabular}{ll}
\toprule
\textbf{Package} & \textbf{Version} \\
\midrule
\texttt{torch} \citep{paszke2019pytorch} & \texttt{2.10.0+cu128} \\
\texttt{pytorch-lightning} \citep{falcon2019pytorchlightning} & \texttt{2.6.1} \\
\texttt{hydra-core} \citep{yadan2019hydra} & \texttt{1.3.2} \\
\texttt{omegaconf} \citep{yadan2021omegaconf} & \texttt{2.3.0} \\
\texttt{numpy} \citep{harris2020numpy} & \texttt{2.0.2} \\
\texttt{pandas} \citep{mckinney2010pandas} & \texttt{2.2.2} \\
\texttt{scipy} \citep{virtanen2020scipy} & \texttt{1.15.3} \\
\texttt{tqdm} \citep{costaluis2024tqdm} & \texttt{4.67.3} \\
\texttt{pyyaml} \citep{pyyaml} & \texttt{6.0.3} \\
\texttt{psutil} \citep{rodola2024psutil} & \texttt{5.9.5} \\
\texttt{tensorboard} \citep{abadi2016tensorflow} & \texttt{2.19.0} \\
\texttt{hierarchicalforecast} \citep{olivares2024hierarchicalforecast} & \texttt{1.4.0} \\
\texttt{datasetsforecast} \citep{nixtla2023datasetsforecast} & \texttt{1.0.1.dev0} \\
\bottomrule
\end{tabular}
\end{table}

\subsection{Baseline configuration and training}
\label{app:baseline_configuration_and_training}
\revision{All methods use CLOVER's data processing and features, the same three evaluation windows, and checkpoint selection on validation sCRPS. HierE2E, ProbHardE2E and PROFHiT are run from the authors' released code with their published hyperparameters. CLOVER is re-implemented with the hyperparameters reported in its paper. Hier-Transformer-CNF~\citep{wang2022hiertransformercnf} and FRT~\citep{FRT} share the same core forecasting and reconciliation architecture: an autoregressive Transformer, a conditional RealNVP model, and bottom-up aggregation. Both papers report identical CRPS means and standard deviations for Traffic, Tourism, and Tourism-L. The results in Tables~\ref{tab:all_scrps_updated} and~\ref{tab:all_relmse} use our reimplementation following the implementation details in FRT~\citep{FRT} (Appendix~B), reported under the label Hier-Transformer-CNF/FRT. Author-provided code was unavailable for our experiments. Under the common evaluation protocol described above, we selected its learning rate and the numbers of encoder, decoder, and RealNVP layers using validation sCRPS. PERMBU-MinT requires no hyperparameter tuning. HCFM shares its loss weights, guidance-schedule parameterisation and sampler across all datasets. Its only per-dataset choices are the U-Net preset (one of two, selected on validation sCRPS) and the MQCNN dilations, which we take from CLOVER (\Cref{app:residual_network_architectures}).}
\section{Dataset Details}
\label[appendix]{app:dataset_details}

\subsection{Datasets}

The \texttt{Labour} dataset \citep{Labour} tracks monthly Australian employment from February 1978 to December 2019, reporting employee counts by employment status, gender, and geography.
It forms a 4-level hierarchy with $D = 57$ total series, consisting of 25 aggregate series and 32 bottom-level series.
The forecast horizon is set to $H = 12$ months.

The \texttt{Traffic} dataset \citep{Traffic} records daily freeway occupancy rates aggregated from hourly measurements across 200 car lanes in the San Francisco Bay Area from January to December 2008.
The lanes are structured into four sets of 50, two sets of 100, and one root total of 200 lanes, yielding 4 levels and $D = 207$ total series with 200 bottom-level series.
The forecast horizon is $H = 1$ day. Exogenous features include geographic node dummies, weekend indicators, and proximity to Saturday.

The \texttt{Tourism-S} dataset \citep{Tourism-S} contains quarterly visits to Australia spanning 1998 to 2006.
The structure comprises 4 aggregation levels totaling $D = 89$ series, with 56 bottom-level regions partitioned by urbanization and 33 aggregate series across country, purpose of travel, state, and region.
The forecast horizon is $H = 4$ quarters.
Exogenous inputs include state dummies, quarterly indicators, and seasonal naive anchors at lags 4 and 8.

The \texttt{Tourism-L} dataset \citep{wicker2019mint} tracks monthly visits to Australia from January 1998 to December 2016 across 76 regions grouped by zone, state, and national totals, crossed with four travel purposes.
This hierarchy contains $4/5$ levels and $D = 555$ total series, with 304 bottom-level leaf entities.
The forecast horizon is $H = 12$ months. Exogenous features include purpose of travel, state dummies, month indicators, and a seasonal naive anchor forecast.

The \texttt{Wiki} dataset \citep{Wiki} contains daily page views from January 2016 to December 2016 across categories of country, access method, and agent type.
The hierarchy spans 5 levels with $D = 199$ total series, partitioned into 150 bottom-level series and 49 aggregate series.
The forecast horizon is $H = 7$ days. Exogenous features include day-of-week indicators, static categories for country, access, and agent, and a seasonal naive anchor at lag 7.

The \texttt{Favorita} dataset \citep{Favorita} records daily grocery sales from January 2013 to August 2017 across 54 stores, aggregated across store, city, state, and national tiers into 4 levels.
We evaluate $4{,}036$ independent item hierarchies, each with $D = 93$ series and 54 bottom-level series, giving $375{,}348$ time series in total.
The forecast horizon is $H = 34$ days. Exogenous features include item perishability flags, state indicators, promotional events, and day-of-the-week dummies.

Across all datasets, we adopt the same data processing and feature engineering protocols as in \citet{olivares2024clover}.

\subsection{\texorpdfstring{\revision{Evaluation protocol}}{Evaluation protocol}}
\label{app:evaluation_protocol}
\revision{Let $T_{\mathrm{end}}$ be the index of the last observation. The three windows have forecast origins $\ell_0 \in \{T_{\mathrm{end}}-3H,\, T_{\mathrm{end}}-2H,\, T_{\mathrm{end}}-H\}$, one origin each, so the test blocks are the final three consecutive, non-overlapping blocks of length $H$. Each window is split in time into training (all data before validation), validation (the $H$ steps before $\ell_0$, used only for checkpoint and hyperparameter selection) and test (the $H$ steps after $\ell_0$, used only for scoring). Each next window shifts the origin by $H$, so the previous test block joins the history, and every method is retrained in each window on data available at its origin.}

\subsection{\texorpdfstring{\revision{Score computation}}{Score computation}}
\label{app:score_computation}
\revision{For the three-window evaluation, scores are computed per window and summarised by the mean and sample standard deviation across the three windows. Level-wise sCRPS and relSE follow \Cref{eq:scrps,eq:relse}. Overall scores apply the same equations with sums over all $D$ series. Since the targets are non-negative and every level partitions the bottom-level series, all levels share the denominator of \Cref{eq:scrps}, so overall sCRPS equals the unweighted mean of the level scores, $\tfrac{1}{|G|}\sum_{g\in G}\mathrm{sCRPS}_g$. Overall relSE has no such identity and weights each level by its naive squared error. Level-wise and overall entries always come from the same runs and windows.}

\section{Ablation Studies}
\label{app:ablation_studies}

The following ablations isolate the main design choices in HCFM while keeping the
remaining training, architecture, and model-selection settings fixed. We study
the effect of soft versus hard coherence enforcement, the ODE solver and step
count used at inference time, and the auxiliary losses used to shape the learned
trajectory distribution. We omit \texttt{Favorita} from the ablation studies because of its substantially larger number of series and the resulting computational cost.

\subsection{Soft versus Hard Coherence Enforcement}
\label{app:coherence_ablation}

This ablation compares the soft-guided field in \cref{eq:ablation_hcfm_vecfield} to a projected residual variant in \cref{eq:ablation_hcfm_proj}.
We follow the notation in ~\Cref{sec:method}: $\PL$ and $\QL$ are the
normalized-coordinate projectors of Appendix~\ref{app:coherence_projectors}, and
$\mathbf{X}(\tau)\in\mathbb{R}^{D\times L}$ denotes the trajectory state at flow time $\tau$.

Our soft-guided vector field is
\begin{equation}
\mathbf{v}_\theta(\tau, \mathbf{X}(\tau))
=
\mathbf{R}_\theta(\tau, \mathbf{X}(\tau))
-
\lambda(\tau)\,\nabla_{\mathbf{X}}\Phi_{\mathrm{coh}}(\mathbf{X}(\tau))
-
w_{\mathrm{past}}\,\nabla_{\mathbf{X}}\Phi_{\mathrm{past}}(\mathbf{X}(\tau)),
\label{eq:ablation_hcfm_vecfield}
\end{equation}
with the tangency penalty
\begin{equation}
\mathcal L_{\mathrm{tan}}=\mathbb E\,\big\|\mathbf Q_{\boldsymbol{\Lambda}}
\mathbf R_\theta(\tau,\mathbf X(\tau))\big\|_F^2 .
\label{eq:ablation_tan}
\end{equation}

We compare this to a hard-projection variant where the learned residual is projected before integration and we drop the coherence guidance term and the tangency penalty,
\begin{equation}
\mathbf v^{\mathrm{proj}}_\theta(\tau,\mathbf X(\tau))
=\mathbf P_{\boldsymbol{\Lambda}}\mathbf R_\theta(\tau,\mathbf X(\tau))
-w_{\mathrm{past}}\nabla_{\mathbf X}\Phi_{\mathrm{past}}(\mathbf X(\tau)).
\label{eq:ablation_hcfm_proj}
\end{equation}
Since $\mathbf Q_{\boldsymbol{\Lambda}}\mathbf P_{\boldsymbol{\Lambda}}=\mathbf 0$, the
projected residual is tangent to the coherent set by construction, so coherence is exact
up to numerical ODE solver tolerance.

All other components (encoder, remaining loss terms, and hyperparameters) are unchanged. The soft-guided field enforces coherence continuously via guidance and a tangency penalty, while the projected-residual variant achieves coherence through the vector-field parameterization itself (up to numerical solver tolerance). We report the same hierarchical metrics as in the main experiments to test whether soft tangency improves forecast quality compared to hard projection.

\begin{table*}[t]
\centering
\caption{Soft-guided versus projected-residual coherence mechanisms on overall sCRPS. Each cell reports mean sCRPS $\pm$ standard deviation across 3 windows. Lower is better.}
\label{tab:ablation_overall_scrps}
\begin{adjustbox}{max width=\textwidth}
\scriptsize
\begin{tabular}{llcc}
\toprule
Method & Dataset & Soft-guided & Projected residual\\
\midrule
\multirow{5}{*}{HCFM-MQCNN}
& Traffic   & \pmnum{0.093582}{0.014232} & \textbf{\pmnum{0.083101}{0.022803}} \\
& Tourism-S & \textbf{\pmnum{0.075194}{0.018304}} & \pmnum{0.076544}{0.017315} \\
& Tourism-L & \textbf{\pmnum{0.146600}{0.016484}} & \pmnum{0.148215}{0.015358} \\
& Labour    & \pmnum{0.009561}{0.001348} & \textbf{\pmnum{0.009463}{0.001635}} \\
& Wiki   & \textbf{\pmnum{0.190658}{0.099735}} & \pmnum{0.192150}{0.089074} \\
\midrule
\multirow{5}{*}{HCFM-UNet}
& Traffic   & \pmnum{0.024452}{0.012240} & \textbf{\pmnum{0.020880}{0.004918}} \\
& Tourism-S & \textbf{\pmnum{0.080762}{0.011676}} & \pmnum{0.089113}{0.015955} \\
& Tourism-L & \pmnum{0.136625}{0.006918} & \textbf{\pmnum{0.133862}{0.012693}} \\
& Labour    & \textbf{\pmnum{0.009255}{0.000289}} & \pmnum{0.011199}{0.000894} \\
& Wiki      & \textbf{\pmnum{0.183756}{0.098082}} & \pmnum{0.185052}{0.104574} \\ 
\bottomrule
\end{tabular}
\end{adjustbox}
\end{table*}

The comparison shows a genuine tradeoff: hard projection guarantees exact forecast-horizon coherence by construction, while the soft-guided field can be slightly better on some datasets. Neither mechanism uniformly dominates, which supports treating them as alternative operating points rather than as strict substitutes.

We also report future-horizon coherence violation. The soft-guided model remains close to coherent but is not exactly on the coherent subspace, whereas the projected-residual variant is exact up to numerical solver tolerance.

We measure mean future-horizon coherence violation using
\begin{equation}
\mathrm{CE}(\mathbf X(1))
=\frac{\|\mathbf Q_{\boldsymbol{\Lambda}}\mathbf X_{\mathrm{future}}(1)\|_F}{\sqrt{HD}}
=\frac{\|\boldsymbol{\Lambda}^{-1}\mathbf Q\,\boldsymbol{\Lambda}\mathbf X_{\mathrm{future}}(1)\|_F}{\sqrt{HD}},
\label{eq:ce}
\end{equation}
where $\mathbf X(1)$ is the raw ODE endpoint in normalized coordinates, before unscaling
and final reconciliation. CE is the original-unit incoherence of each node relative to
its own scale, which makes it comparable across datasets. $H$ and $D$ denote the forecast horizon length and the number of series. We evaluate the mean across the three cross-validation windows with the U-Net variant.

\begin{table}[t]
\centering
\caption{Future-horizon coherence violation CE (\cref{eq:ce}; HCFM-UNet), computed on the raw ODE endpoint before reconciliation. Final reconciled forecasts are exactly coherent by construction.}
\label{tab:coh_err_future_mean}
\scriptsize
\begin{tabular}{lcc}
\toprule
Dataset & Soft-guided (mean) & Projected residual\\
\midrule
Labour & $2.981\times 10^{-3}$ & $\approx 0$\\
Traffic & $1.291\times 10^{-3}$ & $\approx 0$\\
Tourism-S & $1.240\times 10^{-2}$ & $\approx 0$\\
Tourism-L & $1.109\times 10^{-2}$ & $\approx 0$\\
Wiki & $5.259\times 10^{-3}$ & $\approx 0$\\
\bottomrule
\end{tabular}
\end{table}

\subsection{Role of the Adversarial Term}
\label{app:adversarial}

For related uses of $L_1$ regression and adversarial training in flow models, see \citet{song2025l1sampleflowefficient} and \citet{lin2026adversarialflowmodels}. Our discriminator $d_\psi:\mathbb{R}^{D\times L}\to\mathbb{R}$ is a lightweight ResNet using stacked one-dimensional convolutions and LeakyReLU activations.

\begin{figure*}[t]
\centering
\begin{subfigure}[t]{0.485\linewidth}
\centering
\includegraphics[width=\linewidth]{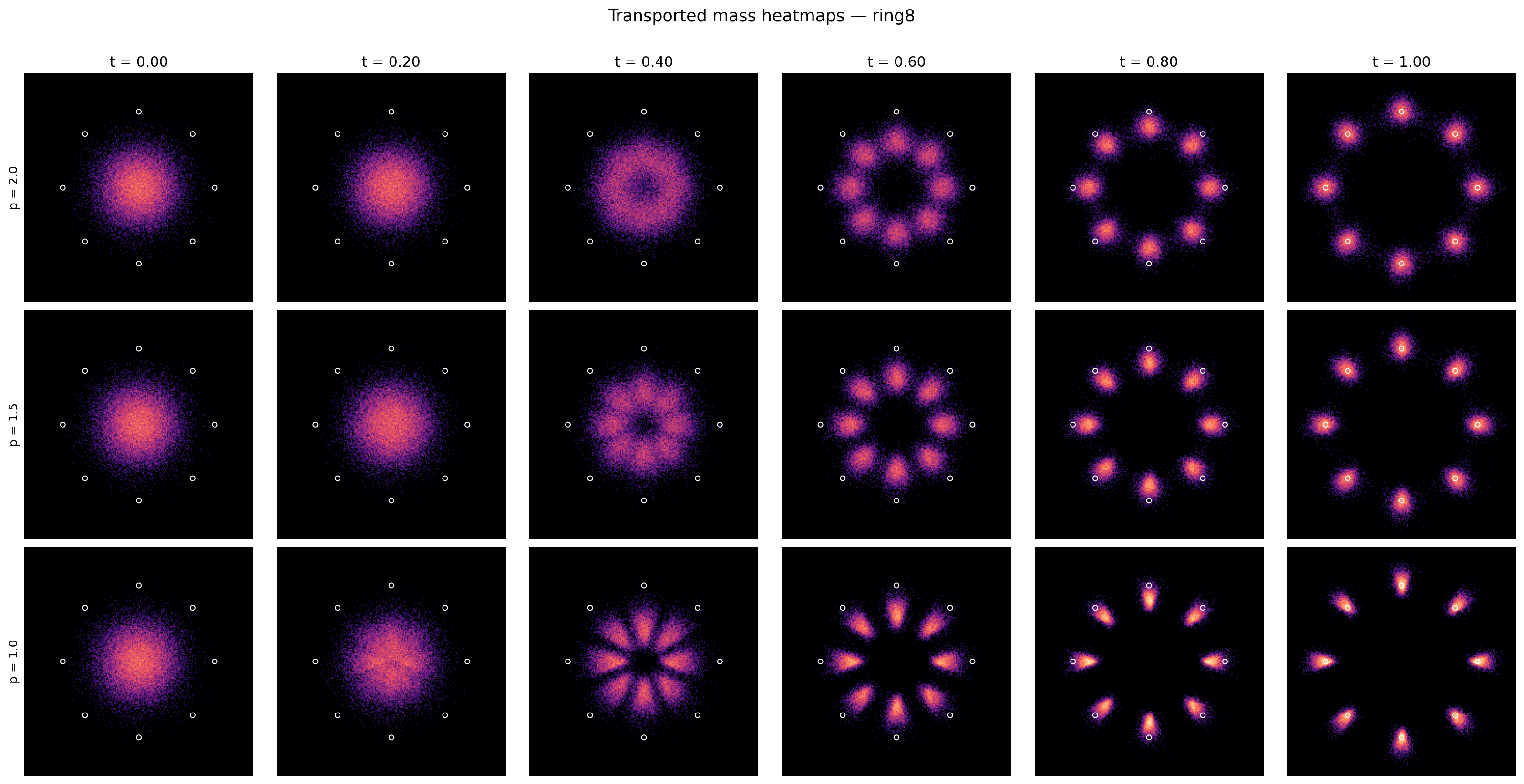}
\caption{Probability density flow without adversarial loss.}
\label{fig:ring8_density_noadv}
\end{subfigure}
\hfill
\begin{subfigure}[t]{0.485\linewidth}
\centering
\includegraphics[width=\linewidth]{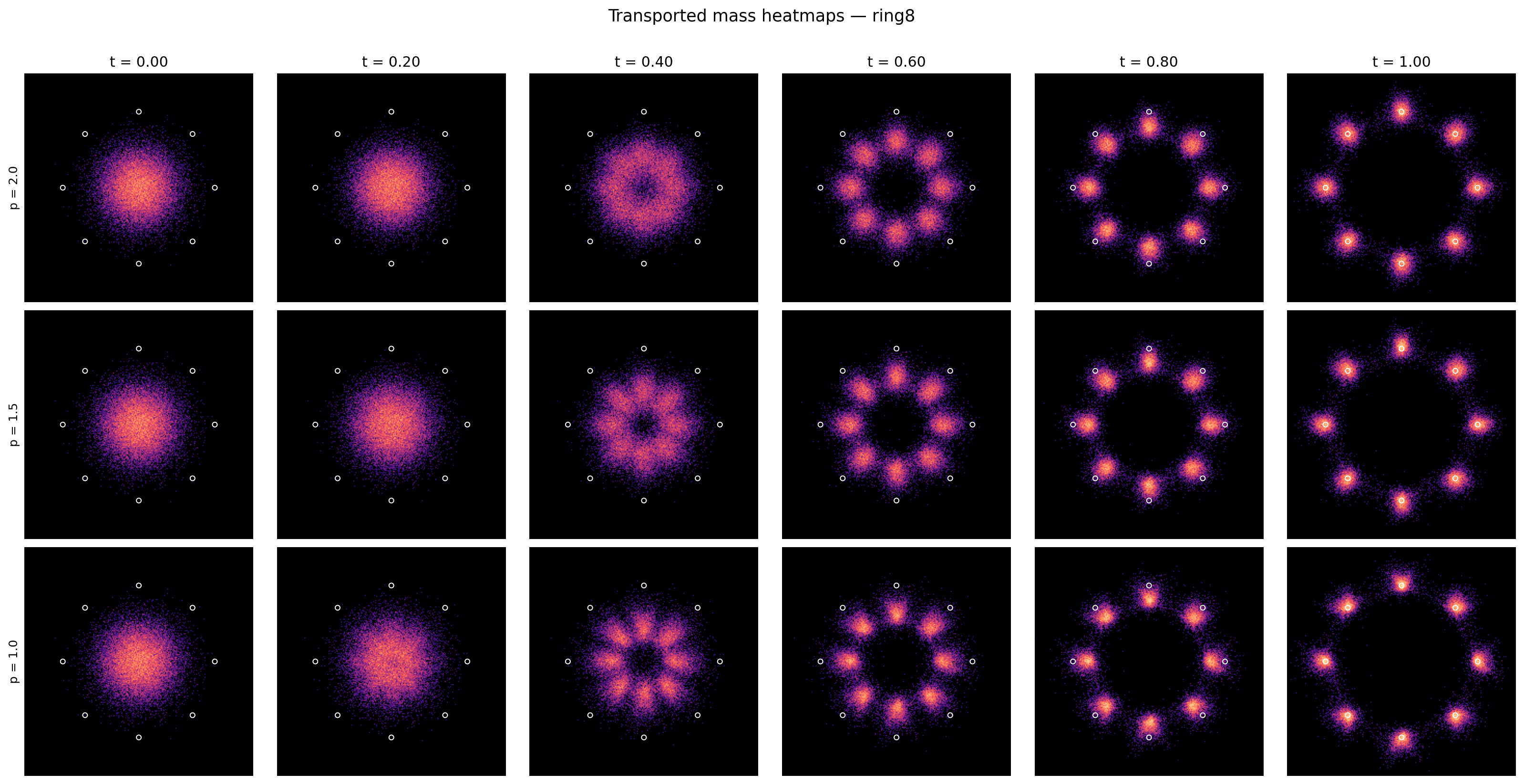}
\caption{Probability density flow with adversarial loss.}
\label{fig:ring8_density_adv}
\end{subfigure}

\vspace{0.5em}

\begin{subfigure}[t]{0.485\linewidth}
\centering
\includegraphics[width=\linewidth]{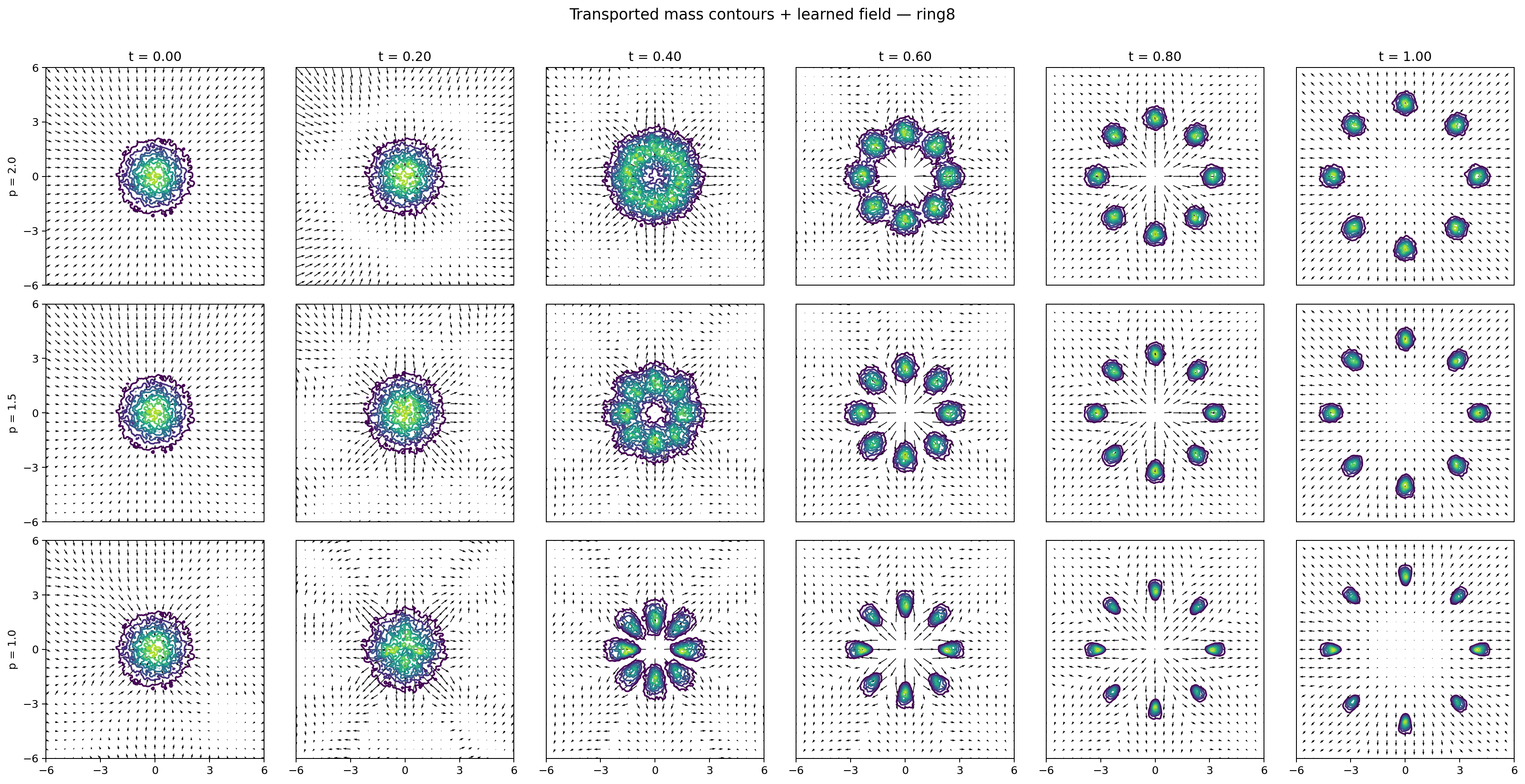}
\caption{Vector field without adversarial loss.}
\label{fig:ring8_quiver_noadv}
\end{subfigure}
\hfill
\begin{subfigure}[t]{0.485\linewidth}
\centering
\includegraphics[width=\linewidth]{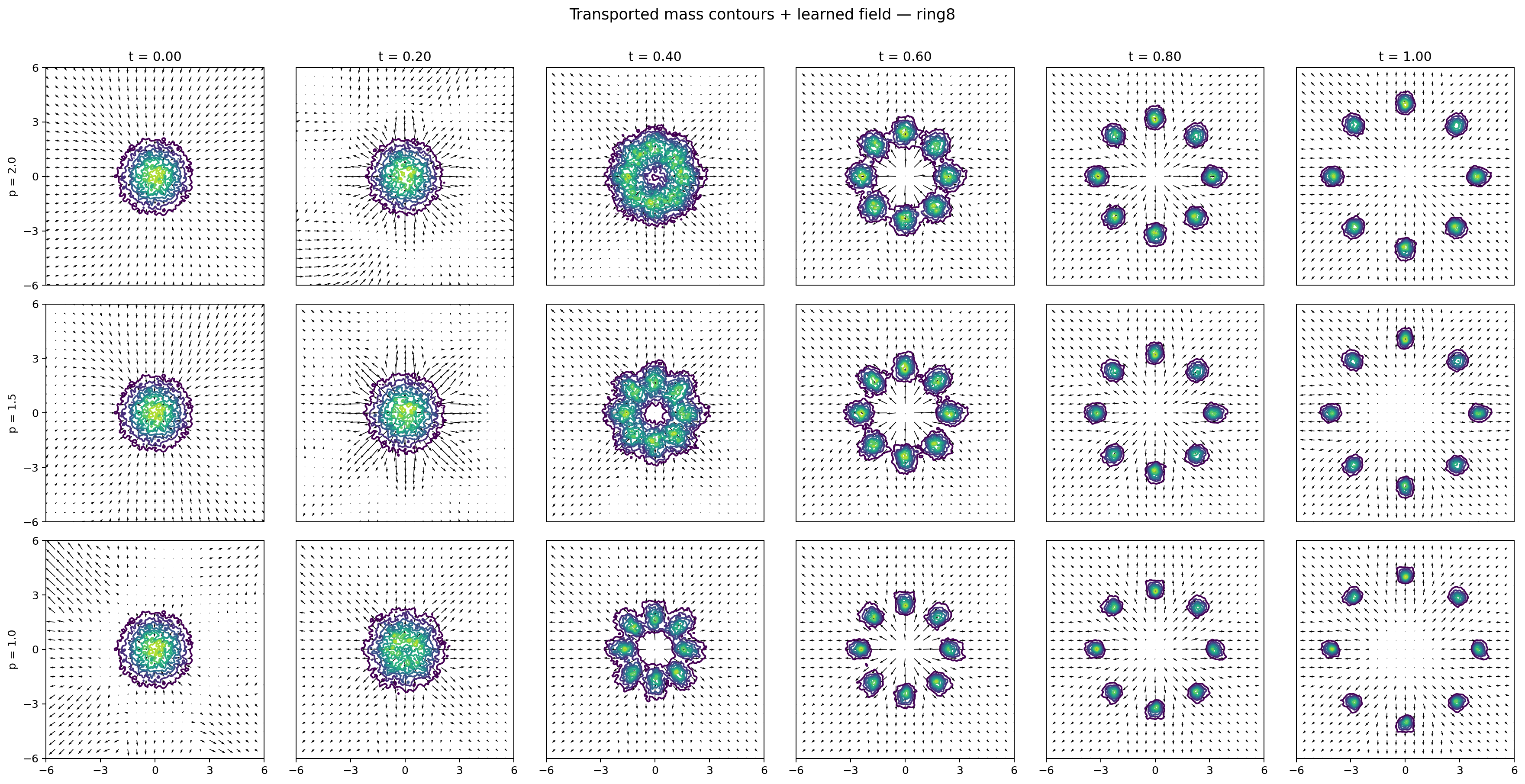}
\caption{Vector field with adversarial loss.}
\label{fig:ring8_quiver_adv}
\end{subfigure}

\caption{Ring-8 toy setting: comparison of the learned endpoint density and vector field with vs. without adversarial training.}
\label{fig:ring8_adv_comparison}
\end{figure*}

Figure~\ref{fig:ring8_adv_comparison} isolates the role of the adversarial term in a Ring-8 toy problem. We compare the learned endpoint density and vector field with and without adversarial training. The purpose of this figure is diagnostic rather than quantitative: it shows how $\mathcal{L}_{\mathrm{adv}}$ reshapes the induced endpoint distribution while leaving the base flow-matching construction unchanged. In the forecasting model, the adversarial term serves as a lightweight distributional signal on rectified endpoint estimates. It complements the base objective rather than replacing it.

To complement the Ring-8 diagnostic, we evaluate the impact of the adversarial term on the sharpness and calibration of HCFM-UNet's predictive distribution. We evaluate forecast sharpness using the Scaled Interval Width (SIW) and marginal interval calibration using the Centered Calibration Error (CCE)~\citep{adler2026beyond}. For a given hierarchy level $\ell$, let $I_\ell$ denote the set of series, $H$ the forecast horizon, and $\widehat{Q}_{i,t}(q)$ the predicted $q$-quantile for series $i$ at horizon step $t$. We evaluate central prediction intervals across nominal coverages $\mathcal{S} = \{0.2, 0.4, 0.6, 0.8\}$. For each coverage level $s \in \mathcal{S}$, the corresponding lower-tail probability is $a_s = \frac{1 - s}{2}$. The mean forecast interval width at level $\ell$ is
\begin{equation}
    \overline{W}_{\ell,s} = \frac{1}{|I_\ell| H} \sum_{i \in I_\ell} \sum_{t=1}^H \left(\widehat{Q}_{i,t}(1 - a_s) - \widehat{Q}_{i,t}(a_s)\right).
\end{equation}
To make this width comparable across datasets and hierarchy levels, we normalize it using the matching empirical interval width of the observations. Let $\mathcal{Y}_\ell^{\text{ref}} = \{y_{i,\tau} : i \in I_\ell, \, \tau \in T_{\text{full}}\}$ denote the observations pooled across all series at level $\ell$ and all available timesteps. The empirical reference width is
\begin{equation}
    W_{\ell,s}^{\text{ref}} = Q_{1-a_s}\left(\mathcal{Y}_\ell^{\text{ref}}\right) - Q_{a_s}\left(\mathcal{Y}_\ell^{\text{ref}}\right),
\end{equation}
where $Q_q(\cdot)$ denotes the empirical $q$-quantile. We then define
\begin{equation}
    \mathrm{SIW}_\ell = \frac{1}{|\mathcal{S}_\ell^{\text{valid}}|} \sum_{s \in \mathcal{S}_\ell^{\text{valid}}} \frac{\overline{W}_{\ell,s}}{W_{\ell,s}^{\text{ref}}}
\end{equation}
with $\mathcal{S}_\ell^{\text{valid}} = \{s \in \mathcal{S} : W_{\ell,s}^{\text{ref}} > 10^{-7}\}$. Non-finite values are omitted from the corresponding averages.

Let $\mathcal{V}_{\ell,s}$ denote the set of valid forecast cells where predictions and observations are finite. The observed coverage $\widehat{C}_{\ell,s}$ is the fraction of valid observations falling within the nominal $s$-coverage prediction interval:
\begin{equation}
    \widehat{C}_{\ell,s} = \frac{1}{|\mathcal{V}_{\ell,s}|} \sum_{(i,t) \in \mathcal{V}_{\ell,s}} \mathbf{1}\left\{ \widehat{Q}_{i,t}(a_s) \leq y_{i,t} \leq \widehat{Q}_{i,t}(1-a_s) \right\}
\end{equation}
where $\mathbf{1}\{\cdot\}$ is the indicator function. CCE measures the mean deviation between nominal and observed coverage:
\begin{equation}
    CCE_\ell = \frac{1}{|\mathcal{S}_\ell^{\text{valid}}|} \sum_{s \in \mathcal{S}_\ell^{\text{valid}}} \left| s - \widehat{C}_{\ell,s} \right|.
\end{equation}

SIW $<1$ indicates that predicted intervals are narrower than the matching empirical range of the data, while SIW $>1$ indicates wider intervals. Among similarly calibrated forecasts, lower SIW indicates greater sharpness. CCE measures the absolute gap between nominal and empirical coverage, with zero indicating a match and larger values indicating greater miscalibration. We evaluate CCE jointly with SIW to assess calibration and sharpness. Table~\ref{tab:calibration_sharpness} shows that enabling the adversarial term lowers mean sCRPS on all five datasets. CCE decreases and SIW increases on \texttt{Traffic}, \texttt{Tourism-S}, \texttt{Tourism-L}, and \texttt{Wiki}. On \texttt{Labour}, CCE increases and SIW decreases. The lower CCE together with wider intervals on these four datasets is consistent with mitigating the $L_1$-induced contraction discussed in Appendix~\ref{app:l1-loss-ana}. CRPS aggregates quantile losses, while CCE evaluates coverage at selected nominal levels. Therefore, a localized correction can be more visible in CCE than in aggregate sCRPS. These results support the role of $\mathcal{L}_{\mathrm{adv}}$ as a dataset-dependent auxiliary regularizer for predictive dispersion.

\begin{table}[!ht]
\centering
\caption{Ablation of the adversarial term in HCFM-UNet. Every configuration uses the same U-Net backbone, the same data splits and the same hyperparameters, and differs only
in the weight $\lambda_{\mathrm{adv}}$ placed on the adversarial loss. $\lambda_{\mathrm{adv}} = 0.0$ disables the term entirely. Each cell reports the mean selected-test score $\pm$ standard deviation across 3 rolling chained cross-validated windows. sCRPS is the scaled continuous ranked probability score and CCE is the centered calibration error, the unsigned gap between nominal and observed coverage; lower is better for both, and for each dataset the better of the two settings is determined from the mean and shown in bold. SIW is the scaled interval width and is reported as a descriptive sharpness diagnostic only: a narrower interval is preferable only at matched calibration, so SIW is not bolded. The reported standard deviations are descriptive and are not used as a tie-breaker.}
\label{tab:calibration_sharpness}
\vspace{2pt}
\small
\setlength{\tabcolsep}{5pt}
\begin{tabular}{llccc}
\toprule
Dataset & $\lambda_{\mathrm{adv}}$ & sCRPS & CCE & SIW \\
\midrule
Labour    & 0.0 & 0.0099\,$\pm$\,0.0013 & \textbf{0.0609\,$\pm$\,0.0370} & 0.0412\,$\pm$\,0.0032 \\
          & 0.1 & \textbf{0.0093\,$\pm$\,0.0003} & 0.0664\,$\pm$\,0.0514 & 0.0396\,$\pm$\,0.0028 \\
\midrule
Tourism-S & 0.0 & 0.0873\,$\pm$\,0.0106 & 0.1648\,$\pm$\,0.0376 & 0.2336\,$\pm$\,0.0230 \\
          & 0.1 & \textbf{0.0808\,$\pm$\,0.0117} & \textbf{0.0731\,$\pm$\,0.0598} & 0.3423\,$\pm$\,0.0778 \\
\midrule
Tourism-L & 0.0 & 0.1548\,$\pm$\,0.0206 & 0.0842\,$\pm$\,0.0151 & 0.3886\,$\pm$\,0.0660 \\
          & 0.1 & \textbf{0.1366\,$\pm$\,0.0069} & \textbf{0.0248\,$\pm$\,0.0187} & 0.4525\,$\pm$\,0.0278 \\
\midrule
Traffic   & 0.0 & 0.0303\,$\pm$\,0.0297 & 0.1872\,$\pm$\,0.0242 & 0.3853\,$\pm$\,0.1282 \\
          & 0.1 & \textbf{0.0245\,$\pm$\,0.0122} & \textbf{0.1390\,$\pm$\,0.0409} & 0.4863\,$\pm$\,0.1392 \\
\midrule
Wiki      & 0.0 & 0.1863\,$\pm$\,0.0718 & 0.0663\,$\pm$\,0.0748 & 0.3340\,$\pm$\,0.0748 \\
          & 0.1 & \textbf{0.1838\,$\pm$\,0.0981} & \textbf{0.0273\,$\pm$\,0.0124} & 0.4646\,$\pm$\,0.0651 \\
\bottomrule
\end{tabular}
\end{table}

\subsection{The Role of the ODE Solver}
\label{app:ode_solver}

As introduced in \Cref{sec:method}, our conditional flow matching framework learns a continuous-time vector field $\mathbf{v}_\theta(\tau, \mathbf{X}(\tau))$ that maps a simple base distribution to the complex target data distribution. During inference, generating forecasts requires numerically simulating the corresponding ODE,
$$
\frac{d \mathbf{X}(\tau)}{d\tau} = \mathbf{v}_\theta(\tau, \mathbf{X}(\tau))
$$
along this learned vector field. Consequently, the choice of the numerical ODE solver is a critical hyperparameter. It directly dictates the trade-off between integration precision and computational efficiency. Integration precision governs the fidelity of the generated samples and the resulting predictive performance, whereas computational efficiency is vital for scalable inference. To comprehensively evaluate this accuracy-latency trade-off and justify our default solver choice, we ablate four distinct numerical methods of varying complexity and order:

\begin{itemize}
    \item \textbf{Euler:}~\citep{ODE_textbook} A first-order method requiring a single neural function evaluation (NFE) per step. While highly efficient, its linear approximation is susceptible to larger truncation errors in highly curved vector fields.
    \item \textbf{Heun:}~\citep{Heun_method} A second-order method that requires two NFEs per step, offering a pragmatic middle ground by accounting for the local curvature of the vector field.
    \item \textbf{RK4:}~\citep{ODE_textbook} The classical fourth-order Runge-Kutta method. By evaluating the vector field four times per step, it drastically minimizes integration error and ensures high-fidelity trajectories, albeit at a significantly higher computational cost.
    \item \textbf{RK45:}~\citep{RK45} A fifth-order adaptive step-size method that dynamically adjusts its integration steps to maintain the local error within a specified tolerance. This ensures optimal theoretical precision, though it introduces variable and often higher inference latency.
\end{itemize}

\Cref{tab:ablation_ode_steps_overall} summarizes the impact of different numerical ODE solvers and prediction-time step counts on forecasting accuracy (overall sCRPS).

\begin{table*}[!ht]
\centering
\caption{Ablation of the ODE solver and prediction-time step count
for HCFM-MQCNN. Each cell reports overall sCRPS $\pm$ standard
deviation across 3 rolling chained cross-validated windows.
The ablation uses separate runs from
Table~\ref{tab:all_scrps_updated}, whose default sampling
configuration is Heun with 20 steps. For adaptive RK45, the
step-count setting controls the maximum step size.}
\label{tab:ablation_ode_steps_overall}
\begin{adjustbox}{max width=\textwidth}
\scriptsize
\begin{tabular}{llcccc}
\toprule
Dataset & Solver & 1 & 20 & 50 & 100 \\
\midrule
\multirow{4}{*}{Traffic}
 & Euler & \pmnum{0.0907}{0.0181} & \pmnum{0.1047}{0.0099} & \pmnum{0.1030}{0.0075} & \pmnum{0.1024}{0.0097} \\
 & Heun  & \pmnum{0.1186}{0.0220} & \pmnum{0.093582}{0.014232} & \pmnum{0.1024}{0.0093} & \pmnum{0.1021}{0.0092} \\
 & RK4   & \pmnum{0.1019}{0.0257} & \pmnum{0.1026}{0.0097} & \pmnum{0.1015}{0.0094} & \pmnum{0.1035}{0.0086} \\
 & RK45  & \pmnum{0.1429}{0.0607} & \pmnum{0.0874}{0.0288} & \pmnum{0.1033}{0.0086} & \pmnum{0.1027}{0.0097} \\
\midrule
\multirow{4}{*}{Tourism-S}
 & Euler & \pmnum{0.0892}{0.0273} & \pmnum{0.0756}{0.0178} & \pmnum{0.0742}{0.0163} & \pmnum{0.0743}{0.0163} \\
 & Heun  & \pmnum{0.0924}{0.0105} & \pmnum{0.0749}{0.0188} & \pmnum{0.0748}{0.0190} & \pmnum{0.0739}{0.0152} \\
 & RK4   & \pmnum{0.0768}{0.0184} & \pmnum{0.0754}{0.0194} & \pmnum{0.0743}{0.0172} & \pmnum{0.0749}{0.0190} \\
 & RK45  & \pmnum{0.1001}{0.0205} & \pmnum{0.0744}{0.0185} & \pmnum{0.0744}{0.0184} & \pmnum{0.0746}{0.0159} \\
\midrule
\multirow{4}{*}{Tourism-L}
 & Euler & \pmnum{0.1913}{0.0218} & \pmnum{0.1468}{0.0167} & \pmnum{0.1443}{0.0147} & \pmnum{0.1449}{0.0177} \\
 & Heun  & \pmnum{0.1555}{0.0181} & \pmnum{0.1464}{0.0156} & \pmnum{0.1443}{0.0174} & \pmnum{0.1455}{0.0155} \\
 & RK4   & \pmnum{0.1422}{0.0142} & \pmnum{0.1445}{0.0136} & \pmnum{0.1457}{0.0152} & \pmnum{0.1458}{0.0163} \\
 & RK45  & \pmnum{0.1572}{0.0126} & \pmnum{0.1462}{0.0163} & \pmnum{0.1476}{0.0152} & \pmnum{0.1460}{0.0156} \\
\midrule
\multirow{4}{*}{Labour}
 & Euler & \pmnum{0.0095}{0.0028} & \pmnum{0.0089}{0.0025} & \pmnum{0.0091}{0.0028} & \pmnum{0.0084}{0.0014} \\
 & Heun  & \pmnum{0.0693}{0.0059} & \pmnum{0.0099}{0.0029} & \pmnum{0.0085}{0.0014} & \pmnum{0.0085}{0.0014} \\
 & RK4   & \pmnum{0.0258}{0.0003} & \pmnum{0.0085}{0.0013} & \pmnum{0.0085}{0.0014} & \pmnum{0.0085}{0.0014} \\
 & RK45  & \pmnum{0.0229}{0.0029} & \pmnum{0.0084}{0.0013} & \pmnum{0.0084}{0.0016} & \pmnum{0.0084}{0.0016} \\
\midrule
\multirow{4}{*}{Wiki}
 & Euler & \pmnum{0.241018}{0.098128} & \pmnum{0.193263}{0.096735} & \pmnum{0.191136}{0.092260} & \pmnum{0.189758}{0.089594} \\
 & Heun  & \pmnum{0.210662}{0.069729} & \pmnum{0.192294}{0.092904} & \pmnum{0.190227}{0.088659} & \pmnum{0.191734}{0.092678} \\
 & RK4   & \pmnum{0.202451}{0.088523} & \pmnum{0.191054}{0.092835} & \pmnum{0.190721}{0.092453} & \pmnum{0.191891}{0.090959} \\
 & RK45  & \pmnum{0.238929}{0.103760} & \pmnum{0.192170}{0.093115} & \pmnum{0.190431}{0.091669} & \pmnum{0.191177}{0.092350} \\
\bottomrule
\end{tabular}
\end{adjustbox}
\end{table*}

Table~\ref{tab:ablation_ode_steps_overall} shows that very coarse integration is often insufficient, whereas moving from 1 to roughly 20 prediction-time steps captures most of the attainable gain. Beyond that point, improvements are typically small and sometimes negligible, with several datasets already near saturation by 20--50 steps. This makes Heun with 20 steps a reasonable default accuracy--latency compromise for the main experiments. Table~\ref{tab:ode_step_cost} shows the expected runtime ordering driven largely by neural function evaluations: Euler is fastest, Heun is roughly twice as expensive, RK4 slower again, and RK45 the slowest and most variable because of adaptive stepping.

\begin{table}[!ht]
\centering
\caption{Comparison of ODE solver inference times for HCFM-MQCNN
using 20 steps to compute the solution (mean $\pm$ standard deviation,
in milliseconds). Runtime is driven mainly by the number of
neural function evaluations, so higher-order or adaptive solvers
incur larger cost.}
\label{tab:ode_step_cost}
\begin{adjustbox}{max width=0.95\linewidth}
\scriptsize
{\sisetup{round-mode=figures, round-precision=2, scientific-notation=false}
\begin{tabular}{lrrrr}
\toprule
Dataset & Euler & Heun & RK4 & RK45 \\
\midrule
Traffic   & $\num{204.88} \pm \num{39.21}$ & $\num{502.92} \pm \num{3.26}$ & $\num{1005.89} \pm \num{4.62}$ & $\num{1514.65} \pm \num{4.39}$ \\
Tourism-S & $\num{56.35} \pm \num{0.36}$  & $\num{110.52} \pm \num{4.85}$ & $\num{227.49} \pm \num{5.92}$  & $\num{343.49} \pm \num{6.27}$ \\
Tourism-L & $\num{775.68} \pm \num{8.33}$ & $\num{1583.87} \pm \num{8.00}$ & $\num{3089.75} \pm \num{97.34}$ & $\num{3746.12} \pm \num{407.76}$ \\
Labour    & $\num{65.11} \pm \num{0.82}$  & $\num{172.69} \pm \num{6.05}$ & $\num{352.10} \pm \num{4.29}$  & $\num{532.59} \pm \num{4.86}$ \\
Wiki      & $\num{119.73} \pm \num{25.08}$ & $\num{374.81} \pm \num{16.87}$ & $\num{636.46} \pm \num{32.97}$  & $\num{1065.31} \pm \num{57.01}$ \\
\bottomrule
\end{tabular}}
\end{adjustbox}
\end{table}

\begin{table}[!ht]
\centering
\small
\caption{\texttt{Wiki} ablation comparing $L_1$ and $L_2$ flow-matching regression losses for HCFM-MQCNN and HCFM-UNet under otherwise matched settings within each backbone. This ablation uses separate runs from the main sCRPS and relSE evaluations in Tables~\ref{tab:all_scrps_updated} and~\ref{tab:all_relmse}. Each cell reports mean overall sCRPS or relSE $\pm$ standard deviation across 3 rolling chained cross-validated windows. Lower is better.}
\label{tab:wiki-l1-l2}
\begin{tabular}{llcc}
\toprule
Backbone & Flow loss & Overall sCRPS & Overall relSE \\
\midrule
HCFM-MQCNN & $L_1$ & 0.1951 $\pm$ 0.0934 & 0.6384 $\pm$ 0.4073 \\
HCFM-MQCNN &  $L_2$ & 0.3481 $\pm$ 0.0228 & 2.6235 $\pm$ 0.9385 \\
HCFM-UNet & $L_1$ & 0.1830 $\pm$ 0.0946 & 0.5452 $\pm$ 0.4039 \\
HCFM-UNet &  $L_2$ & 0.3099 $\pm$ 0.0229 & 4.1197 $\pm$ 2.7929 \\
\bottomrule
\end{tabular}
\end{table}

\subsection{\textcolor{blue}{The Role of Past Consistency and Coherence Guidance}}
\label{app:past_future_cogeneration}
\label{app:importance_coherence_guidance}

\textcolor{blue}{We study the roles of past dynamics and coherence guidance with two matched inference-time ablations, and compare HCFM with a directly conditioned CFM baseline. Past freezing is evaluated with the projected-residual sampler, while guidance removal is evaluated with the soft-guided sampler.}

\paragraph{\textcolor{blue}{Past consistency and past--future co-generation.}}

To isolate \textcolor{blue}{the role of past dynamics, we introduce the} ``past-frozen'' setup, in which the network receives the observed past as a fixed condition at every ODE step. The predicted past-block velocity is discarded, meaning only the future block is integrated and \textcolor{blue}{the past-consistency gradient vanishes because the observed}
block is clamped. The importance of this ablation lies in comparing different inductive biases under finite data and model capacity. While a standard future-only conditional flow theoretically has the expressivity to represent the true predictive law, \textcolor{blue}{these experiments compare how the different formulations
use historical information under the evaluated data, capacity, and
sampling settings.} Designing proper inductive biases \textcolor{blue}{to improve the use of historical information} remains an active area of research in forecasting. To address this, HCFM co-evolves the past and future in a shared trajectory space, rather than relying strictly on an amortized conditional generator. Drawing inspiration from model-based inverse problems and data-consistent diffusion bridges, this formulation changes the underlying function-approximation problem. It separates known structural operators (the observed past and the hierarchy) from the learned residual dynamics. By utilizing a paired full-trajectory objective to learn past-future dependence and applying an explicit consistency term to keep the past anchored to actual observations, HCFM provides an independently controllable mechanism for observation fidelity. Results are shown in \Cref{tab:conditioning_vs_cogeneration}. \textcolor{blue}{The projected-residual model with past--future co-evolution has lower mean sCRPS than Past-Frozen on all five datasets.} Across-window sCRPS variability decreases on \texttt{Labour}, \texttt{Tourism-S}, and \texttt{Traffic} and increases on \texttt{Tourism-L}. In \Cref{tab:multivariate_ablation}, we provide a comparison of HCFM-UNet (Projected), HCFM-UNet (Leaves Only) and HCFM-UNet (Past-Frozen) using multivariate scores (see definitions in \Cref{app:additional_results}).

\paragraph{\textcolor{blue}{Coherence guidance.}}
\textcolor{blue}{We ablate the second structural term by disabling soft guidance, i.e., setting
$\lambda(\tau)=0$ in the soft-guided field in
\cref{eq:ablation_hcfm_vecfield} with previously trained checkpoints. The remaining model and sampler settings
are unchanged, including past--future co-evolution, past consistency,
tangency regularization, coherent future initialization, and final
reconciliation.}

\paragraph{\textcolor{blue}{ CFM with direct conditioning.}}
\textcolor{blue}{CFM learns a velocity conditioned directly on the
observed past. Its forecasting dynamics are}
\begingroup
\color{blue}
\begin{equation}
\frac{d\mathbf{X}_{T+1:L}(\tau)}{d\tau}
=\mathbf{v}^{\mathrm{CFM}}_\theta
\bigl(\tau,\mathbf{X}_{T+1:L}(\tau),
\widetilde{\mathbf{Y}}_{\mathrm{past}}\bigr).
\label{eq:ablation_plain_cfm}
\end{equation}
\endgroup
\textcolor{blue}{Here $\tau\in[0,1]$ is flow time and
$\widetilde{\mathbf{Y}}_{\mathrm{past}}$ is the fixed conditioning input;
only the future block is transported. CFM shares the U-Net backbone and training settings of HCFM-UNet but removes HCFM's structural terms: it transports only the future block, receives $\widetilde{\mathbf{Y}}_{\mathrm{past}}$ as a fixed conditioning input, and has no past-consistency force, coherence guidance or tangency penalty. As in the soft-guided model, $\mathbf{P}$ reconciles the sampled forecast, \textcolor{blue}{so the comparison evaluates the combined structural formulation under the same final reconciliation.}}

\textcolor{blue}{Table~\ref{tab:structural_ablation_scrps} summarizes overall sCRPS. In Table~\ref{tab:structural_ablation_multivariate}, the soft-guided configuration achieves the lowest mean ES on two of five datasets and VS on three of five. Compared with soft guidance disabled, it yields lower mean ES on four of five datasets and lower mean VS on all five.}

\begin{table*}[!ht]
\centering
\color{blue}
\caption{\textcolor{blue}{Overall sCRPS for the structural ablations and CFM.}}
\label{tab:structural_ablation_scrps}
\label{tab:conditioning_vs_cogeneration}
\label{tab:lambda_coherence_deactivated}
\vspace{2pt}
\footnotesize
\setlength{\tabcolsep}{3pt}
\renewcommand{\arraystretch}{1.1}
\begingroup
\sisetup{round-pad = true}
\begin{tabular*}{\textwidth}{@{\extracolsep{\fill}}lccccc@{}}
\toprule
Dataset & Soft Guided & No Soft Guidance & CFM & Projected & Past-Frozen \\
\midrule
Labour & \textbf{\shortstack[c]{\num{0.009255}\\[-1pt]$\pm$\,\num{0.000289}}} & \shortstack[c]{\num{0.010066}\\[-1pt]$\pm$\,\num{0.000602}} & \shortstack[c]{\num{0.010561}\\[-1pt]$\pm$\,\num{0.002164}} & \shortstack[c]{\num{0.011198}\\[-1pt]$\pm$\,\num{0.000897}} & \shortstack[c]{\num{0.013241}\\[-1pt]$\pm$\,\num{0.003609}} \\
\addlinespace[2pt]
Tourism-S & \textbf{\shortstack[c]{\num{0.080762}\\[-1pt]$\pm$\,\num{0.011676}}} & \shortstack[c]{\num{0.095762}\\[-1pt]$\pm$\,\num{0.026106}} & \shortstack[c]{\num{0.102268}\\[-1pt]$\pm$\,\num{0.004339}} & \shortstack[c]{\num{0.089113}\\[-1pt]$\pm$\,\num{0.015955}} & \shortstack[c]{\num{0.120923}\\[-1pt]$\pm$\,\num{0.050549}} \\
\addlinespace[2pt]
Tourism-L & \shortstack[c]{\num{0.136625}\\[-1pt]$\pm$\,\num{0.006918}} & \shortstack[c]{\num{0.137899}\\[-1pt]$\pm$\,\num{0.015547}} & \shortstack[c]{\num{0.151623}\\[-1pt]$\pm$\,\num{0.017785}} & \textbf{\shortstack[c]{\num{0.133865}\\[-1pt]$\pm$\,\num{0.012710}}} & \shortstack[c]{\num{0.136158}\\[-1pt]$\pm$\,\num{0.010780}} \\
\addlinespace[2pt]
Traffic & \shortstack[c]{\num{0.024452}\\[-1pt]$\pm$\,\num{0.012240}} & \shortstack[c]{\num{0.027983}\\[-1pt]$\pm$\,\num{0.023911}} & \shortstack[c]{\num{0.027750}\\[-1pt]$\pm$\,\num{0.002951}} & \textbf{\shortstack[c]{\num{0.020856}\\[-1pt]$\pm$\,\num{0.004913}}} & \shortstack[c]{\num{0.024708}\\[-1pt]$\pm$\,\num{0.019487}} \\
\addlinespace[2pt]
Wiki & \textbf{\shortstack[c]{\num{0.183756}\\[-1pt]$\pm$\,\num{0.098082}}} & \shortstack[c]{\num{0.191939}\\[-1pt]$\pm$\,\num{0.101049}} & \shortstack[c]{\num{0.289071}\\[-1pt]$\pm$\,\num{0.019622}} & \shortstack[c]{\num{0.185052}\\[-1pt]$\pm$\,\num{0.104574}} & \shortstack[c]{\num{0.188641}\\[-1pt]$\pm$\,\num{0.104542}} \\
\bottomrule
\end{tabular*}
\endgroup
\end{table*}

\begin{table*}[!ht]
\centering
\caption{\textcolor{blue}{Multivariate summaries for HCFM-UNet and Plain CFM: energy score (ES) and
spatial variogram score (VS). Entries report mean $\pm$ SD across three test windows. Multiply both quantities by the factor beside each dataset to recover the original score units. Bold indicates the lowest mean before rounding.}}
\label{tab:structural_ablation_multivariate}
\label{tab:multivariate_ablation}
\label{tab:lambda0_energy}
\label{tab:lambda0_variogram}
\vspace{2pt}
\footnotesize
\setlength{\tabcolsep}{3pt}
\renewcommand{\arraystretch}{1.1}
\begin{tabular*}{\textwidth}{@{\extracolsep{\fill}}lcccccc@{}}
\toprule
Dataset & \shortstack[c]{\textcolor{blue}{Soft}\\\textcolor{blue}{guided}} & \shortstack[c]{\textcolor{blue}{Soft guidance}\\\textcolor{blue}{disabled}} & \shortstack[c]{\textcolor{blue}{Projected}} & \shortstack[c]{\textcolor{blue}{Past-}\\\textcolor{blue}{frozen}} & \shortstack[c]{\textcolor{blue}{Leaves}\\\textcolor{blue}{only}} & \shortstack[c]{\textcolor{blue}{CFM}} \\
\midrule
\multicolumn{7}{l}{\emph{Energy score (ES)}} \\[2pt]
Labour \textcolor{blue}{$(\times 10^2)$} & \textcolor{blue}{\textbf{1.10} $\pm$ 0.13} & \textcolor{blue}{1.20 $\pm$ 0.03} & \textcolor{blue}{1.39 $\pm$ 0.23} & \textcolor{blue}{1.71 $\pm$ 0.48} & \textcolor{blue}{1.49 $\pm$ 0.23} & \textcolor{blue}{1.35 $\pm$ 0.44} \\
\addlinespace[2pt]
Tourism-S \textcolor{blue}{$(\times 10^3)$} & \textcolor{blue}{\textbf{4.66} $\pm$ 1.11} & \textcolor{blue}{6.33 $\pm$ 2.62} & \textcolor{blue}{5.70 $\pm$ 1.70} & \textcolor{blue}{8.76 $\pm$ 4.99} & \textcolor{blue}{5.26 $\pm$ 0.94} & \textcolor{blue}{6.58 $\pm$ 0.59} \\
\addlinespace[2pt]
Tourism-L \textcolor{blue}{$(\times 10^3)$} & \textcolor{blue}{2.74 $\pm$ 0.08} & \textcolor{blue}{2.87 $\pm$ 0.55} & \textcolor{blue}{\textbf{2.73} $\pm$ 0.34} & \textcolor{blue}{2.88 $\pm$ 0.33} & \textcolor{blue}{3.10 $\pm$ 0.26} & \textcolor{blue}{3.54 $\pm$ 0.56} \\
\addlinespace[2pt]
Traffic \textcolor{blue}{$(\times 10^1)$} & \textcolor{blue}{2.94 $\pm$ 1.21} & \textcolor{blue}{4.65 $\pm$ 5.01} & \textcolor{blue}{\textbf{2.62} $\pm$ 1.25} & \textcolor{blue}{4.14 $\pm$ 4.12} & \textcolor{blue}{4.32 $\pm$ 1.64} & \textcolor{blue}{4.01 $\pm$ 0.81} \\
\addlinespace[2pt]
Wiki \textcolor{blue}{$(\times 10^4)$} & \textcolor{blue}{2.71 $\pm$ 2.24} & \textcolor{blue}{2.62 $\pm$ 2.34} & \textcolor{blue}{2.65 $\pm$ 2.32} & \textcolor{blue}{2.87 $\pm$ 2.40} & \textcolor{blue}{\textbf{2.42} $\pm$ 2.00} & \textcolor{blue}{3.50 $\pm$ 0.30} \\
\midrule
\multicolumn{7}{l}{\emph{Spatial variogram score (VS)}} \\[2pt]
Labour \textcolor{blue}{$(\times 10^3)$} & \textcolor{blue}{\textbf{4.20} $\pm$ 0.41} & \textcolor{blue}{4.64 $\pm$ 0.35} & \textcolor{blue}{5.16 $\pm$ 0.94} & \textcolor{blue}{6.11 $\pm$ 1.95} & \textcolor{blue}{5.10 $\pm$ 0.32} & \textcolor{blue}{4.48 $\pm$ 1.12} \\
\addlinespace[2pt]
Tourism-S \textcolor{blue}{$(\times 10^5)$} & \textcolor{blue}{\textbf{6.36} $\pm$ 0.99} & \textcolor{blue}{7.88 $\pm$ 1.75} & \textcolor{blue}{7.41 $\pm$ 1.25} & \textcolor{blue}{9.38 $\pm$ 3.02} & \textcolor{blue}{7.53 $\pm$ 1.75} & \textcolor{blue}{8.87 $\pm$ 0.89} \\
\addlinespace[2pt]
Tourism-L \textcolor{blue}{$(\times 10^7)$} & \textcolor{blue}{\textbf{2.53} $\pm$ 0.19} & \textcolor{blue}{2.64 $\pm$ 0.31} & \textcolor{blue}{2.55 $\pm$ 0.34} & \textcolor{blue}{2.60 $\pm$ 0.26} & \textcolor{blue}{2.85 $\pm$ 0.40} & \textcolor{blue}{2.97 $\pm$ 0.43} \\
\addlinespace[2pt]
Traffic \textcolor{blue}{$(\times 10^3)$} & \textcolor{blue}{2.97 $\pm$ 3.11} & \textcolor{blue}{3.08 $\pm$ 3.23} & \textcolor{blue}{\textbf{2.32} $\pm$ 1.58} & \textcolor{blue}{2.41 $\pm$ 2.15} & \textcolor{blue}{3.02 $\pm$ 2.37} & \textcolor{blue}{2.94 $\pm$ 0.80} \\
\addlinespace[2pt]
Wiki \textcolor{blue}{$(\times 10^7)$} & \textcolor{blue}{3.45 $\pm$ 3.20} & \textcolor{blue}{3.59 $\pm$ 3.21} & \textcolor{blue}{\textbf{3.44} $\pm$ 3.32} & \textcolor{blue}{3.62 $\pm$ 3.38} & \textcolor{blue}{3.50 $\pm$ 3.00} & \textcolor{blue}{6.55 $\pm$ 0.17} \\
\bottomrule
\end{tabular*}
\end{table*}

\section{Effect of the Norm in the Regression Loss}
\label{app:l1-loss-ana}

This appendix studies how the regression exponent $p$ changes the local population-optimal CFM field and its induced transport. We first characterize the coordinatewise $L_p$ Bayes estimator and its ordered $p\rightarrow 0^+$ limit for a concentrating posterior mixture, then analyze posterior-tilt sensitivity and local moment dynamics. The calculations isolate the unrestricted regression objective; the structural operators and auxiliary regularizers enter the full HCFM objective separately. For convenience, we use $\mathbf{x}(\tau)=\operatorname{vec}(\mathbf{X}(\tau))\in\mathbb{R}^d$, where $d=DL$.

\providecommand{\E}{\mathbb{E}}
\providecommand{\Var}{\mathop{\mathrm{Var}}\nolimits}
\providecommand{\Cov}{\mathop{\mathrm{Cov}}\nolimits}
\providecommand{\R}{\mathbb{R}}

\subsection{Replacing \texorpdfstring{$L_2$}{L2} changes the local Bayes projection}

Conditional flow matching starts from a family of conditional probability paths indexed by the endpoint $\mathbf{x}(1)\sim q$. Marginalizing the conditional transport yields a vector field for the prescribed marginal path. For this analysis, let $\mathbf{x}(0)\sim p_0$ and $\mathbf{x}(1)\sim q$ be independent, and define
\begin{equation}
\mathbf{x}(\tau) = (1-\tau)\mathbf{x}(0) + \tau \mathbf{x}(1), \qquad \tau \in [0,1).
\label{eq:app-straight-path}
\end{equation}
For each fixed $\mathbf{x}(1)$, the conditional probability distribution $p_\tau(\cdot \mid \mathbf{x}(1))$ is transported by
\begin{equation}
\mathbf{u}(\tau, \mathbf{x} \mid \mathbf{x}(1)) = \frac{\mathbf{x}(1)-\mathbf{x}}{1-\tau},
\label{eq:app-conditional-field}
\end{equation}
and therefore satisfies
\begin{equation}
\partial_\tau p_\tau(\mathbf{x} \mid \mathbf{x}(1)) + \nabla_{\mathbf{x}} \cdot \big( p_\tau(\mathbf{x} \mid \mathbf{x}(1)) \mathbf{u}(\tau, \mathbf{x} \mid \mathbf{x}(1)) \big) = 0.
\label{eq:app-conditional-continuity}
\end{equation}
Integrating \cref{eq:app-conditional-continuity} over $\mathbf{x}(1)$ gives the marginal path
\begin{equation}
p_\tau(\mathbf{x})=\int p_\tau(\mathbf{x} \mid \mathbf{x}(1))\,q(\mathbf{x}(1))\,d\mathbf{x}(1)
\label{eq:app-marginal-path}
\end{equation}
and the corresponding marginal continuity equation
\begin{equation}
\partial_\tau p_\tau(\mathbf{x})+\nabla_{\mathbf{x}} \cdot \big(p_\tau(\mathbf{x})\mathbf{u}(\tau, \mathbf{x})\big)=0
\label{eq:app-marginal-continuity}
\end{equation}
with marginal field
\begin{equation}
\mathbf{u}(\tau, \mathbf{x})
=
\frac{\int p_\tau(\mathbf{x} \mid \mathbf{x}(1))\mathbf{u}(\tau, \mathbf{x} \mid \mathbf{x}(1))\,q(\mathbf{x}(1))\,d\mathbf{x}(1)}{\int p_\tau(\mathbf{x} \mid \mathbf{x}(1))\,q(\mathbf{x}(1))\,d\mathbf{x}(1)}
=
\E\!\left[\mathbf{u}(\tau, \mathbf{x}(\tau) \mid \mathbf{x}(1))\mid \mathbf{x}(\tau)=\mathbf{x}\right].
\label{eq:app-marginal-field}
\end{equation}
This conditional-mean construction yields a vector field satisfying the marginal continuity equation. The regression objective recovers this field from samples of the random target
\begin{equation}
\mathbf{u}(\tau, \mathbf{x}(\tau) \mid \mathbf{x}(1))=\frac{\mathbf{x}(1)-\mathbf{x}(\tau)}{1-\tau}.
\label{eq:app-random-target}
\end{equation}

Under the standard squared loss,
\begin{equation}
\mathcal L_2(\mathbf{v})=\int_0^1 \E \|\mathbf{v}(\tau, \mathbf{x}(\tau))-\mathbf{u}(\tau, \mathbf{x}(\tau) \mid \mathbf{x}(1))\|_2^2\,d\tau,
\label{eq:app-l2-loss}
\end{equation}
the pointwise Bayes minimizer is the conditional mean
\begin{equation}
\mathbf{v}^\star(\tau, \mathbf{x})=\E\!\left[\mathbf{u}(\tau, \mathbf{x}(\tau) \mid \mathbf{x}(1))\mid \mathbf{x}(\tau)=\mathbf{x}\right],
\label{eq:app-l2-bayes}
\end{equation}
which agrees exactly with \cref{eq:app-marginal-field}. This is why $L_2$ plays a distinguished role in standard CFM. It is the choice that recovers the conditional expectation appearing in the marginal continuity equation.

We now replace \cref{eq:app-l2-loss} by the coordinatewise $L_p$ objective
\begin{equation}
\mathcal L_p(\mathbf{v})
=
\int_0^1
\E\!\left[
\frac{1}{d}\sum_{j=1}^d |\big(\mathbf{v}(\tau, \mathbf{x}(\tau))\big)_j-\big(\mathbf{u}(\tau, \mathbf{x}(\tau) \mid \mathbf{x}(1))\big)_j|^p
\right]d\tau,
\qquad 0<p\le 2.
\label{eq:app-lp-loss}
\end{equation}
The bridge \cref{eq:app-straight-path}, conditional field \cref{eq:app-conditional-field}, and target \cref{eq:app-random-target} are held fixed. The exponent $p$ determines how the posterior endpoint distribution is summarized into a deterministic regression estimate. For $0<p<1$, the objective uses coordinatewise power losses associated with a quasi-norm.

To keep the notation light, fix one coordinate index $j$. Write $s$ for the corresponding $j$-th scalar coordinate of the endpoint $\mathbf{x}(1)$, and let $x_j$ denote the $j$-th coordinate of the fixed current state $\mathbf{x}$. Also fix $(\mathbf{x},\tau)$, and let $\rho_{\mathbf{x},\tau}$ denote the posterior density of $s$ given $\mathbf{x}(\tau)=\mathbf{x}$. Define the scalar $L_p$ Bayes estimator
\begin{equation}
\eta_p(\mathbf{x},\tau)
\in
\arg\min_{m\in\R}\int |m-s|^p \rho_{\mathbf{x},\tau}(s)\,ds.
\label{eq:app-eta-p}
\end{equation}
Then the corresponding coordinate of every population minimizer of \cref{eq:app-lp-loss} is
\begin{equation}
\big(\mathbf{v}_{p}^\star(\tau, \mathbf{x})\big)_j=\frac{\eta_p(\mathbf{x},\tau)-x_j}{1-\tau}.
\label{eq:app-vp-bayes}
\end{equation}
Indeed, conditioning on $\mathbf{x}(\tau)=\mathbf{x}$ gives the scalar pointwise risk
\begin{equation}
a \mapsto
\E\!\left[
\left|a-\frac{s-x_j}{1-\tau}\right|^p
\,\middle|\,
\mathbf{x}(\tau)=\mathbf{x}
\right]
=
(1-\tau)^{-p}\int |(1-\tau)a+x_j-s|^p \rho_{\mathbf{x},\tau}(s)\,ds,
\label{eq:app-pointwise-risk}
\end{equation}
and the minimizer is obtained by the change of variables $m=(1-\tau)a+x_j$. ~\cref{eq:app-vp-bayes} describes the population-optimal field for the coordinate-wise power loss. The cases $p=2$ and $p=1$ yield the posterior mean and a posterior median, respectively. The small-exponent limit below characterizes the same regression family as $p\rightarrow 0^+$.

To see how reducing $p$ changes the regression target, consider a scalar posterior with a few narrow peaks:
\begin{equation}
\rho_{\mathbf{x},\tau}^{(\sigma)}(s)
=\sum_{\ell=1}^M w_\ell\,\mathcal N(s;m_\ell,s_\sigma^2),
\qquad w_\ell>0,\qquad \sum_{\ell=1}^M w_\ell=1.
\label{eq:app-narrow-mixture}
\end{equation}
Each peak represents a plausible endpoint value $m_\ell$ with probability weight $w_\ell$. We hold the distinct centers and their weights fixed while the common width $s_\sigma\rightarrow 0^+$ as $\sigma\rightarrow 0^+$. The expected regression loss is
\begin{equation}
R_{p,\sigma}(m)
=\sum_{\ell=1}^M w_\ell\E|m-s_{\ell,\sigma}|^p,
\qquad s_{\ell,\sigma}\sim\mathcal N(m_\ell,s_\sigma^2).
\label{eq:app-risk-narrow}
\end{equation}
First concentrate each peak at its center, keeping $p>0$ fixed. Then let $p\rightarrow 0^+$. Every fixed nonzero error approaches a cost of one, while an exact match has zero cost:
\begin{equation}
\lim_{p\rightarrow 0^+}\left[
\lim_{\sigma\rightarrow 0^+}\E|m-s_{\ell,\sigma}|^p
\right]
=\mathbf 1_{\{m\neq m_\ell\}}.
\label{eq:app-pointwise-l0}
\end{equation}
Thus the limiting loss counts the posterior probability mass left unmatched:
\begin{equation}
R_0(m)
:=\lim_{p\rightarrow 0^+}\left[
\lim_{\sigma\rightarrow 0^+}R_{p,\sigma}(m)
\right]
=1-\sum_{\ell:m_\ell=m}w_\ell.
\label{eq:app-risk-limit}
\end{equation}
Choosing a center $m_j$ gives cost $1-w_j$, and choosing a point between centers gives cost one. The limiting loss is therefore smallest at a center carrying the largest posterior mass. In this concentrated-posterior picture, the small-exponent limit favors a dominant endpoint value. Through \cref{eq:app-vp-bayes}, that endpoint choice determines the local CFM velocity. This illustrates the loss-dependent estimation viewpoint also used in denoising \citep{lehtinen2018noise2noise}.
\begin{figure}
    \centering
    \includegraphics[width=\linewidth]{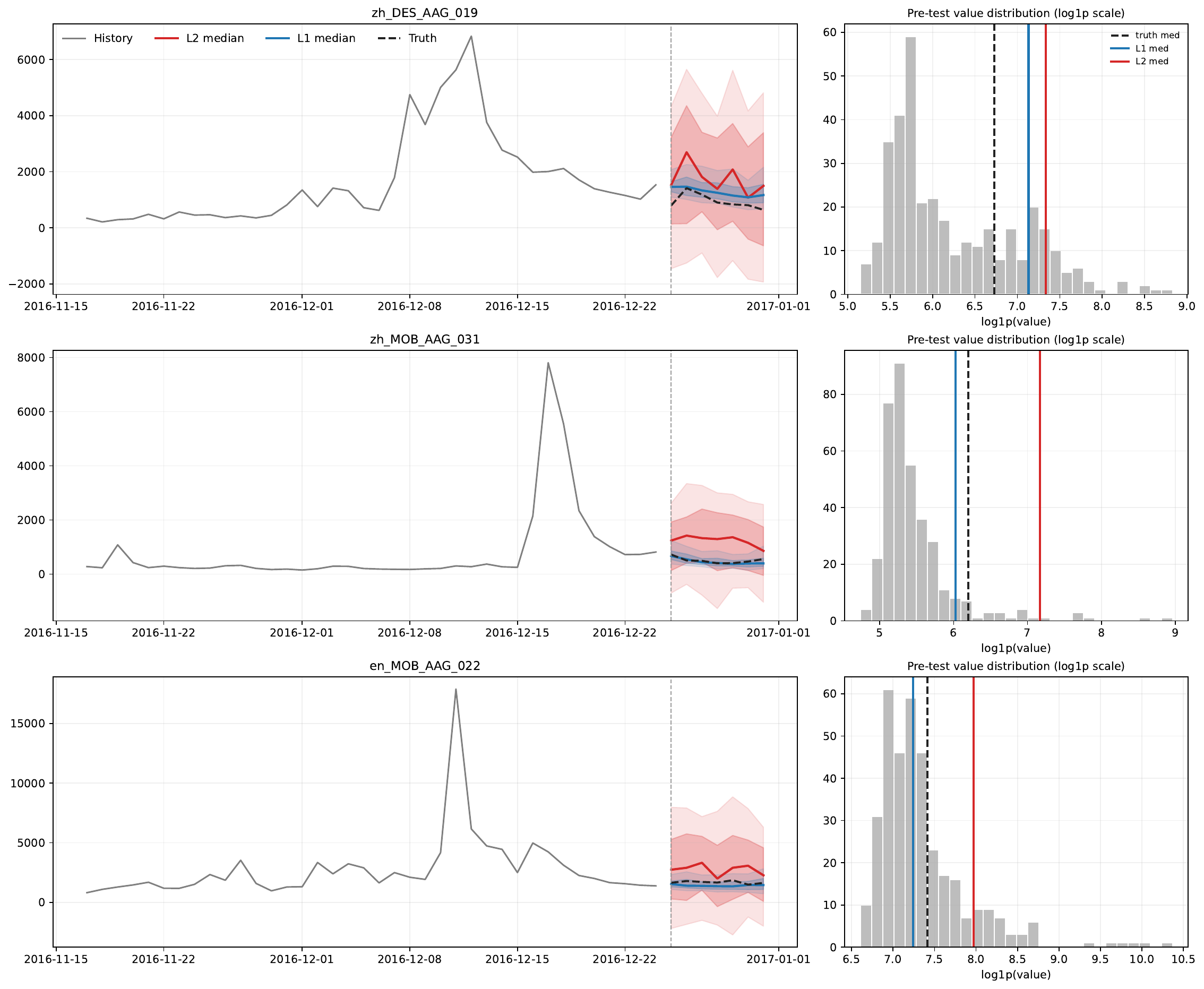}
    \caption{Comparison of $L_1$- and $L_2$-trained HCFM forecasts on bursty Wiki series. Left: recent history (gray), forecast origin (dashed gray), ground truth (dashed black), and median forecasts (blue/red) with 50\%/80\% intervals. Right: $\log(1+x)$ histogram of past values with lines for the true and forecast medians. The examples illustrate changes in forecast location and dispersion under the two regression losses.}
    \label{fig:wiki-l1-l2-examples}
\end{figure}
\subsection{Posterior tilt and moment dynamics}

We now study how the regression exponent changes posterior-tilt sensitivity and local moment dynamics in a full-dimensional Gaussian-source diagnostic model. The source $\mathbf{x}(0)\sim\mathcal N(\mathbf 0,\mathbf I_d)$ is independent of $\mathbf{x}(1)\sim q$, and the sensitivity calculations fix $\tau\in(0,1)$. Assume that the scalar baseline posterior has $\int(1+s^2)e^{a|s|}\rho_0(s)\,ds<\infty$ for some $a>0$, and that the posterior densities are continuous and positive at their unique medians for sufficiently small displacements. These assumptions justify the differentiations below. The moment identities apply on intervals where the selected population field generates a sufficiently regular transport with finite second moments, integrable $x_k(\mathbf v_p^\star)_k$, and boundary decay sufficient for integration by parts. The local Taylor calculation assumes a twice continuously differentiable field near the expansion point. The continuity equation then yields exact moment identities, while the element approximation below specifies when a diagonal Jacobian controls the leading variance change.

Fix a flow time $\tau$, fix a point $\bar{\mathbf{x}} \in \R^d$, and fix one coordinate $k$. Our goal is to understand
\[
\partial_{x_k}\big(\mathbf{v}_{p}^\star(\tau, \bar{\mathbf{x}})\big)_k.
\]
To compute this derivative, we perturb only the $k$-th coordinate of the current state. For a scalar $y$, define
\begin{equation}
\mathbf{x}(y)_i=\bar{\mathbf{x}}_i \quad \text{for } i\neq k,
\qquad
\mathbf{x}(y)_k=\bar{\mathbf{x}}_k+y.
\label{eq:app-displaced-point}
\end{equation}
Thus $\mathbf{x}(0)=\bar{\mathbf{x}}$. The variable $y$ is introduced only because we want a derivative. The value $y=0$ is simply the base point where the Jacobian is evaluated.

Let $s$ denote the $k$-th coordinate of $\mathbf{x}(1)$, and let $\rho_y$ denote the posterior density of $s$ given $\mathbf{x}(\tau)=\mathbf{x}(y)$. The key point is that $\rho_y$ is not an arbitrary family of posteriors. It is obtained from the posterior at the base point by a very specific reweighting dictated by Bayes' rule. Starting from the straight-path model
\[
\mathbf{x}(\tau)=(1-\tau)\mathbf{x}(0)+\tau \mathbf{x}(1),
\qquad
\mathbf{x}(0) \sim p_0,
\qquad
\mathbf{x}(1) \sim q,
\]
with $\mathbf{x}(0) \sim \mathcal N(0,\mathbf{I})$, the conditional law of $\mathbf{x}(\tau)$ given $\mathbf{x}(1)$ is
\[
p_\tau(\mathbf{x} \mid \mathbf{x}(1))\propto \exp\!\left(-\frac{\|\mathbf{x}-\tau\mathbf{x}(1)\|^2}{2(1-\tau)^2}\right).
\]
Hence Bayes' rule gives
\begin{equation}
q_\tau(\mathbf{x}(1) \mid \mathbf{x})
\propto
q(\mathbf{x}(1))\exp\!\left(-\frac{\|\mathbf{x}-\tau\mathbf{x}(1)\|^2}{2(1-\tau)^2}\right).
\label{eq:app-bayes-general}
\end{equation}

We now evaluate this posterior at the perturbed point $\mathbf{x}(y)$. Writing $s=(\mathbf{x}(1))_k$, we have
\[
\|\mathbf{x}(y)-\tau\mathbf{x}(1)\|^2
=
\|\bar{\mathbf{x}}-\tau\mathbf{x}(1)\|^2 + 2y(\bar{\mathbf{x}}_k-\tau s)+y^2.
\]
Substituting this into \cref{eq:app-bayes-general} yields
\[
q_\tau(\mathbf{x}(1) \mid \mathbf{x}(y))
\propto
q(\mathbf{x}(1))\exp\!\left(-\frac{\|\bar{\mathbf{x}}-\tau\mathbf{x}(1)\|^2}{2(1-\tau)^2}\right)
\exp\!\left(-\frac{2y(\bar{\mathbf{x}}_k-\tau s)+y^2}{2(1-\tau)^2}\right).
\]
Split the last exponential into the part that depends on $\mathbf{x}(1)$ and the part that does not:
\[
\exp\!\left(-\frac{2y(\bar{\mathbf{x}}_k-\tau s)+y^2}{2(1-\tau)^2}\right)
=
\exp\!\left(-\frac{2y\bar{\mathbf{x}}_k+y^2}{2(1-\tau)^2}\right)
\exp\!\left(\frac{\tau}{(1-\tau)^2}ys\right).
\]
The first factor does not depend on $\mathbf{x}(1)$ and is absorbed into the normalization constant. Therefore
\begin{equation}
q_\tau(\mathbf{x}(1) \mid \mathbf{x}(y))
\propto
e^{\gamma_\tau y s}\, q_\tau(\mathbf{x}(1) \mid \bar{\mathbf{x}}),
\qquad
\gamma_\tau:=\frac{\tau}{(1-\tau)^2}.
\label{eq:app-posterior-tilt-full}
\end{equation}
This is the full posterior-tilt identity. It says that moving the current state by an amount $y$ in coordinate $k$ multiplies the posterior weight of an endpoint $\mathbf{x}(1)$ by a factor that depends only on its $k$-th coordinate $s=(\mathbf{x}(1))_k$.

We want a formula not for the full posterior of $\mathbf{x}(1)$, but only for the posterior of the single coordinate $s=(\mathbf{x}(1))_k$. This step is not completely obvious, so we write it explicitly. Write
\[
\mathbf{x}(1)=(\tilde{\mathbf{x}}(1),s),
\]
where $\tilde{\mathbf{x}}(1) \in \R^{d-1}$ collects the remaining coordinates. Define the posterior density of $s$ by
\begin{equation}
\rho_y(s):=\int q_\tau(\tilde{\mathbf{x}}(1),s \mid \mathbf{x}(y))\,d\tilde{\mathbf{x}}(1).
\label{eq:app-rho-definition}
\end{equation}
Likewise define
\[
\rho_0(s):=\int q_\tau(\tilde{\mathbf{x}}(1),s \mid \bar{\mathbf{x}})\,d\tilde{\mathbf{x}}(1).
\]
Since the tilt factor in \cref{eq:app-posterior-tilt-full} depends only on $s$, integrating out $\tilde{\mathbf{x}}(1)$ preserves the same exponential reweighting:
\begin{align}
\rho_y(s)
&=
\int q_\tau(\tilde{\mathbf{x}}(1),s \mid \mathbf{x}(y))\,d\tilde{\mathbf{x}}(1)
\nonumber\\
&=
\frac{e^{\gamma_\tau y s}\int q_\tau(\tilde{\mathbf{x}}(1),s \mid \bar{\mathbf{x}})\,d\tilde{\mathbf{x}}(1)}
{\int e^{\gamma_\tau y u}\left[\int q_\tau(\tilde{\mathbf{u}}(1),u \mid \bar{\mathbf{x}})\,d\tilde{\mathbf{u}}(1)\right]du}
\nonumber\\
&=
\frac{e^{\gamma_\tau y s}\rho_0(s)}
{\int e^{\gamma_\tau y u}\rho_0(u)\,du}.
\label{eq:app-exponential-tilt}
\end{align}
\Cref{eq:app-exponential-tilt} is the precise posterior-tilt formula. It shows that changing the current state in coordinate $k$ does not arbitrarily change the posterior of the endpoint coordinate $s$. It only tilts the baseline posterior $\rho_0$ by the exponential factor $e^{\gamma_\tau y s}$ and then renormalizes.

The $L_p$ loss compresses this tilted posterior into a single scalar estimator. Define
\begin{equation}
\eta_p(y)
\in
\arg\min_{m\in\R}\int |m-s|^p \rho_y(s)\,ds.
\label{eq:app-eta-tilted}
\end{equation}
The corresponding coordinate of the exact population field is then
\begin{equation}
\big(\mathbf{v}_{p}^\star(\tau, \mathbf{x}(y))\big)_k
=
\frac{\eta_p(y)-(\bar{\mathbf{x}}_k+y)}{1-\tau}.
\label{eq:app-vp-coordinate}
\end{equation}
This identity contains the entire deformation mechanism. The term $-(\bar{\mathbf{x}}_k+y)/(1-\tau)$ is the restoring contribution inherited from the straight conditional field. The term $\eta_p(y)/(1-\tau)$ is the correction supplied by the posterior estimator. Whether the field contracts or expands in coordinate $k$ is determined by how strongly $\eta_p(y)$ reacts to the posterior tilt.

Differentiating \cref{eq:app-vp-coordinate} at $y=0$ gives
\begin{equation}
J_p(\bar{\mathbf{x}},\tau)
:=
\partial_{x_k}\big(\mathbf{v}_{p}^\star(\tau, \bar{\mathbf{x}})\big)_k
=
\frac{\eta_p'(0)-1}{1-\tau}.
\label{eq:app-jacobian}
\end{equation}
Thus the sign of the local Jacobian is governed by the tilt sensitivity $\eta_p'(0)$. If $\eta_p'(0)<1$, then $J_p(\bar{\mathbf{x}},\tau)<0$, so the field contracts in coordinate $k$. If $\eta_p'(0)$ is smaller, then the Jacobian is more negative and the contraction is stronger.

We now connect this local Jacobian to exact moment dynamics. Let $\tilde p_\tau$ denote the probability distribution transported by the exact population field $\mathbf{v}_{p}^\star(\tau, \cdot)$, so that
\begin{equation}
\partial_\tau \tilde p_\tau(\mathbf{x})+\nabla_{\mathbf{x}}\cdot\big(\tilde p_\tau(\mathbf{x}) \mathbf{v}_{p}^\star(\tau, \mathbf{x})\big)=0.
\label{eq:app-transport-continuity}
\end{equation}
For any smooth test function $\varphi:\R^d\to\R$, integration by parts gives
\begin{equation}
\frac{d}{d\tau}\int \varphi(\mathbf{x})\tilde p_\tau(\mathbf{x})\,d\mathbf{x}
=
\int \nabla_{\mathbf{x}} \varphi(\mathbf{x})\cdot \mathbf{v}_{p}^\star(\tau, \mathbf{x})\,\tilde p_\tau(\mathbf{x})\,d\mathbf{x}.
\label{eq:app-test-function-identity}
\end{equation}
Choosing $\varphi(\mathbf{x})=x_k$ yields
\begin{equation}
\frac{d}{d\tau}\E_{\tilde p_\tau}[x_k]
=
\E_{\tilde p_\tau}\big[\big(\mathbf{v}_{p}^\star(\tau, \mathbf{x})\big)_k\big].
\label{eq:app-first-moment}
\end{equation}
Choosing $\varphi(\mathbf{x})=x_k^2$ yields
\begin{equation}
\frac{d}{d\tau}\E_{\tilde p_\tau}[x_k^2]
=
2\,\E_{\tilde p_\tau}\big[x_k \big(\mathbf{v}_{p}^\star(\tau, \mathbf{x})\big)_k\big].
\label{eq:app-second-moment}
\end{equation}
Therefore the coordinate-wise variance
\begin{equation}
V_k(\tau):=\Var_{\tilde p_\tau}(x_k)
=
\E_{\tilde p_\tau}[x_k^2]-\E_{\tilde p_\tau}[x_k]^2
\label{eq:app-coordinate-variance}
\end{equation}
satisfies the exact identity
\begin{equation}
\dot V_k(\tau)
=
2\,\Cov_{\tilde p_\tau}\!\Big(x_k,\big(\mathbf{v}_{p}^\star(\tau, \mathbf{x})\big)_k\Big).
\label{eq:app-variance-covariance}
\end{equation}
\Cref{eq:app-variance-covariance} is the deterministic transport analogue of the standard second-moment equation for an SDE, without the diffusion term.

We then expand the $k$-th coordinate of the field around the base point $\bar{\mathbf{x}}$:
\begin{equation}
\big(\mathbf{v}_{p}^\star(\tau, \mathbf{x})\big)_k
=
\big(\mathbf{v}_{p}^\star(\tau, \bar{\mathbf{x}})\big)_k
+
J_p(\bar{\mathbf{x}},\tau)\,(x_k-\bar{\mathbf{x}}_k)
+
\sum_{\ell\neq k}\partial_{x_\ell}\big(\mathbf{v}_{p}^\star(\tau, \bar{\mathbf{x}})\big)_k\,(x_\ell-\bar{\mathbf{x}}_\ell)
+
r_\tau(\mathbf{x}),
\label{eq:app-field-taylor}
\end{equation}
where the remainder $r_\tau(\mathbf{x})$ is higher order in $\mathbf{x}-\bar{\mathbf{x}}$. Substituting \cref{eq:app-field-taylor} into \cref{eq:app-variance-covariance} gives the exact identity
\begin{align}
\dot V_k(\tau)
&=
2\,J_p(\bar{\mathbf{x}},\tau)V_k(\tau)
+
2\sum_{\ell\neq k}\partial_{x_\ell}\big(\mathbf{v}_{p}^\star(\tau, \bar{\mathbf{x}})\big)_k\,\Cov_{\tilde p_\tau}(x_k,x_\ell)
+
2\,\Cov_{\tilde p_\tau}\!\big(x_k,r_\tau(\mathbf{x})\big).
\label{eq:app-variance-jacobian}
\end{align}
The diagonal Jacobian contributes alongside cross-coordinate covariances and the Taylor remainder. For a family of elements localized near $\bar{\mathbf{x}}$, assume $\lambda_k>0$ and
\[
\sum_{\ell\neq k}
\left|\partial_{x_\ell}\big(\mathbf v_p^\star(\tau,\bar{\mathbf{x}})\big)_k\,
\Cov_{\tilde p_\tau}(x_k,x_\ell)\right|
+
\left|\Cov_{\tilde p_\tau}\big(x_k,r_\tau(\mathbf{x})\big)\right|
=o(\lambda_k)
\]
as the element width tends to zero. Under this condition,
\begin{equation}
\dot\lambda_k(\tau)
=2J_p(\bar{\mathbf{x}},\tau)V_k(\tau)+o(\lambda_k).
\label{eq:app-variance-leading}
\end{equation}
A fixed negative $J_p(\bar{\mathbf{x}},\tau)$ therefore yields decreasing coordinatewise variance for sufficiently localized elements satisfying this condition. Comparing two fields on the same element gives a comparison of their leading local variance rates.

It remains to compute $\eta_2'(0)$ and $\eta_1'(0)$. From the posterior-tilt formula
\[
\rho_y(s)=\frac{e^{\gamma_\tau ys}\rho_0(s)}{\int e^{\gamma_\tau yu}\rho_0(u)\,du},
\]
one gets by direct differentiation
\begin{equation}
\partial_y \rho_y(s)=\gamma_\tau\big(s-\mu_y\big)\rho_y(s),
\qquad
\mu_y:=\int u\,\rho_y(u)\,du.
\label{eq:app-drho-dy}
\end{equation}

For $p=2$, $\eta_2(y)$ is simply the mean of the posterior distribution $\rho_y$. Therefore
\[
\eta_2(y)=\int s\,\rho_y(s)\,ds,
\]
and differentiating gives
\[
\eta_2'(0)
=
\int s\,\partial_y \rho_y(s)\big|_{y=0}\,ds
=
\gamma_\tau \int s(s-\mu_0)\rho_0(s)\,ds
=
\gamma_\tau \Var_{\rho_0}(s).
\]
Hence
\begin{equation}
\eta_2'(0)=\gamma_\tau \Var_{\rho_0}(s).
\label{eq:app-deta2}
\end{equation}

For $p=1$, $\eta_1(y)$ is the median of the posterior distribution $\rho_y$. Thus it is defined by
\[
\int_{-\infty}^{\eta_1(y)} \rho_y(s)\,ds=\frac{1}{2}.
\]
Differentiating this identity with respect to $y$ gives
\[
\eta_1'(y)
=
-\frac{\int_{-\infty}^{\eta_1(y)} \partial_y \rho_y(s)\,ds}{\rho_y(\eta_1(y))}.
\]
Evaluating at $y=0$ and substituting \cref{eq:app-drho-dy} yields
\begin{equation}
\eta_1'(0)
=
-\frac{\gamma_\tau}{\rho_0(\eta_1(0))}
\int_{-\infty}^{\eta_1(0)} (s-\mu_0)\rho_0(s)\,ds,
\qquad
\mu_0:=\int s\,\rho_0(s)\,ds.
\label{eq:app-deta1-general}
\end{equation}
If the coordinate is centered so that $\eta_1(0)=0$ and the baseline posterior is symmetric, then $\mu_0=0$ and the formula simplifies to
\begin{equation}
\eta_1'(0)
=
\gamma_\tau \frac{\int |s|\rho_0(s)\,ds}{2\rho_0(0)}.
\label{eq:app-deta1-symmetric}
\end{equation}

The posterior tilt is determined by Bayes' rule and the Gaussian-source path. The regression exponent determines the estimator's response: \cref{eq:app-deta2} depends on posterior variance, while \cref{eq:app-deta1-symmetric} depends on the first absolute moment and the density at the median. For an even posterior centered at zero, these formulas give the exact criterion
\[
\eta_1'(0)<\eta_2'(0)
\quad\Longleftrightarrow\quad
\int |s|\rho_0(s)\,ds
<2\rho_0(0)\Var_{\rho_0}(s).
\]
When this condition holds, \cref{eq:app-jacobian} gives a smaller diagonal Jacobian under $L_1$ and, for elements satisfying the condition preceding \cref{eq:app-variance-leading}, a smaller leading local variance rate. The following Gaussian-mixture example exhibits this regime explicitly.

\subsection{Gaussian-to-eight-Gaussian example}

These statements become completely explicit in the Gaussian-to-eight-Gaussian example. Let
\begin{equation}
q(\mathbf{x}(1))=\frac{1}{8}\sum_{\ell=0}^7 \mathcal N(\mathbf{x}(1);\mu_\ell,\sigma^2 \mathbf{I}_2),
\qquad
\mu_\ell=R\big(\cos(2\pi \ell/8),\sin(2\pi \ell/8)\big).
\label{eq:app-ring8-target}
\end{equation}
Here, $R > 0$ denotes the radius of the target ring, which distributes the centers of the eight Gaussian modes evenly around the origin. Choose the base point on the positive horizontal axis,
\[
\bar{\mathbf{x}}=(r,0),
\]
and take $k=2$, so the selected coordinate is the vertical coordinate. In this case the baseline posterior $\rho_0$ is an even Gaussian mixture of the form
\begin{equation}
\rho_0(s)
=
w_0\,\phi_{S_\tau}(s)
+
\frac{w_1}{2}\big[\phi_{S_\tau}(s-m_1(\tau))+\phi_{S_\tau}(s+m_1(\tau))\big]
+
\frac{w_2}{2}\big[\phi_{S_\tau}(s-m_2(\tau))+\phi_{S_\tau}(s+m_2(\tau))\big],
\label{eq:app-ring8-posterior}
\end{equation}
where $\phi_S(s)=(2\pi S)^{-1/2}\exp(-s^2/(2S))$ denotes the centered Gaussian density with variance $S$, and
\begin{equation}
\nu_\tau^2=(1-\tau)^2+\tau^2\sigma^2,
\qquad
S_\tau=\frac{\sigma^2(1-\tau)^2}{\nu_\tau^2},
\qquad
m_1(\tau)=\frac{(1-\tau)^2(R/\sqrt{2})}{\nu_\tau^2},
\qquad
m_2(\tau)=\frac{(1-\tau)^2R}{\nu_\tau^2}.
\label{eq:app-ring8-params}
\end{equation}
The grouped posterior weights satisfy $w_0+w_1+w_2=1$, where $w_0$ corresponds to the two modes with zero vertical coordinate, $w_1$ to the four diagonal modes, and $w_2$ to the two vertical modes. Their unnormalized forms are
\begin{align}
\bar w_0 &=
\exp\!\left(-\frac{(r-\tau R)^2}{2\nu_\tau^2}\right)
+
\exp\!\left(-\frac{(r+\tau R)^2}{2\nu_\tau^2}\right),
\nonumber\\
\bar w_1 &=
2\exp\!\left(-\frac{(r-\tau R/\sqrt{2})^2+\tau^2R^2/2}{2\nu_\tau^2}\right)
+
2\exp\!\left(-\frac{(r+\tau R/\sqrt{2})^2+\tau^2R^2/2}{2\nu_\tau^2}\right),
\nonumber\\
\bar w_2 &=
2\exp\!\left(-\frac{r^2+\tau^2R^2}{2\nu_\tau^2}\right),
\label{eq:app-ring8-weights-unnormalized}
\end{align}
and
\[
w_i=\frac{\bar w_i}{\bar w_0+\bar w_1+\bar w_2}, \qquad i\in\{0,1,2\}.
\]
Since \cref{eq:app-ring8-posterior} is even, the median at the base point is zero and \cref{eq:app-deta1-symmetric} applies.

For $p=2$, \cref{eq:app-deta2} gives
\begin{equation}
\eta_2'(0)
=
\gamma_\tau\Big(S_\tau+w_1m_1(\tau)^2+w_2m_2(\tau)^2\Big).
\label{eq:app-ring8-l2}
\end{equation}
For $p=1$, \cref{eq:app-deta1-symmetric} gives
\begin{equation}
\eta_1'(0)
=
\gamma_\tau\frac{\int |s|\rho_0(s)\,ds}{2\rho_0(0)}.
\label{eq:app-ring8-l1}
\end{equation}
Consider the narrow-component limit $\sigma\rightarrow 0^+$ with $\tau\in(0,1)$, $r>0$, and $R>0$ fixed. Then $\gamma_\tau$ is fixed, $S_\tau\sim\sigma^2$, $m_1(\tau)\to R/\sqrt{2}$, and $m_2(\tau)\to R$. The posterior weights converge to positive limits $w_i^0=\lim_{\sigma\rightarrow 0^+}w_i$, so
\[
\rho_0(0)\sim\frac{w_0^0}{\sqrt{2\pi S_\tau}},
\qquad
\int |s|\rho_0(s)\,ds
\longrightarrow
w_1^0R/\sqrt{2}+w_2^0R.
\]
Consequently,
\begin{equation}
\eta_1'(0)
\sim
\frac{\gamma_\tau\sqrt{2\pi}}{2w_0^0}
\big(w_1^0R/\sqrt{2}+w_2^0R\big)\sqrt{S_\tau}
=\mathcal O(S_\tau^{1/2}),
\label{eq:app-ring8-l1-asymp}
\end{equation}
whereas \cref{eq:app-ring8-l2} gives
\[
\eta_2'(0)\longrightarrow
\gamma_\tau R^2\big(w_1^0/2+w_2^0\big)>0.
\]
Thus $\eta_1'(0)/\eta_2'(0)\to0$, and for sufficiently small $\sigma$,
\[
\partial_{x_2}\big(\mathbf v_1^\star(\tau,\bar{\mathbf{x}})\big)_2
<
\partial_{x_2}\big(\mathbf v_2^\star(\tau,\bar{\mathbf{x}})\big)_2,
\qquad
\partial_{x_2}\big(\mathbf v_1^\star(\tau,\bar{\mathbf{x}})\big)_2
\longrightarrow-\frac{1}{1-\tau}.
\]
Reflection symmetry gives $\big(\mathbf v_p^\star(\tau,(x_1,0))\big)_2=0$ for $p\in\{1,2\}$, so the cross derivative $\partial_{x_1}(\mathbf v_p^\star)_2$ vanishes on this axis. For localized elements satisfying the remainder condition preceding \cref{eq:app-variance-leading}, the derivative ordering yields a smaller leading vertical variance rate under $L_1$. The $L_1$ rate is negative for sufficiently small $\sigma$. This establishes a local transverse contraction mechanism in the fixed-time, narrow-component regime.

We characterize how the regression exponent $p$ changes posterior averaging and local transport. In straight-path CFM, $L_2$ regression averages endpoint-conditioned velocities by their posterior weights \citep{lipman2022flowmatching,tong2023cfm}. Under independent coupling, this averaging can curve marginal trajectories and complicate learning and integration \citep{tong2023cfm}. After the scalar posterior peaks concentrate, the limit $p\rightarrow0^+$ favors endpoints carrying the largest posterior mass. For $p\in\{1,2\}$, the posterior-tilt analysis relates estimator sensitivity to local variance dynamics. In the specified narrow-component regime of the Gaussian-to-eight-Gaussian example, $L_1$ yields a more negative transverse derivative and stronger leading-order local contraction. Figure~\ref{fig:wiki-l1-l2-examples} illustrates changes in forecast location and dispersion, while Table~\ref{tab:wiki-l1-l2} reports lower overall sCRPS and relSE with $L_1$ for both HCFM-MQCNN and HCFM-UNet on bursty \texttt{Wiki} series.

\section{Visualizing Forecast Distributions}
\label{app:visualizing_forecasts}

\begin{figure}[!ht]
    \centering
    \begin{subfigure}[b]{0.48\textwidth}
        \includegraphics[width=\textwidth]{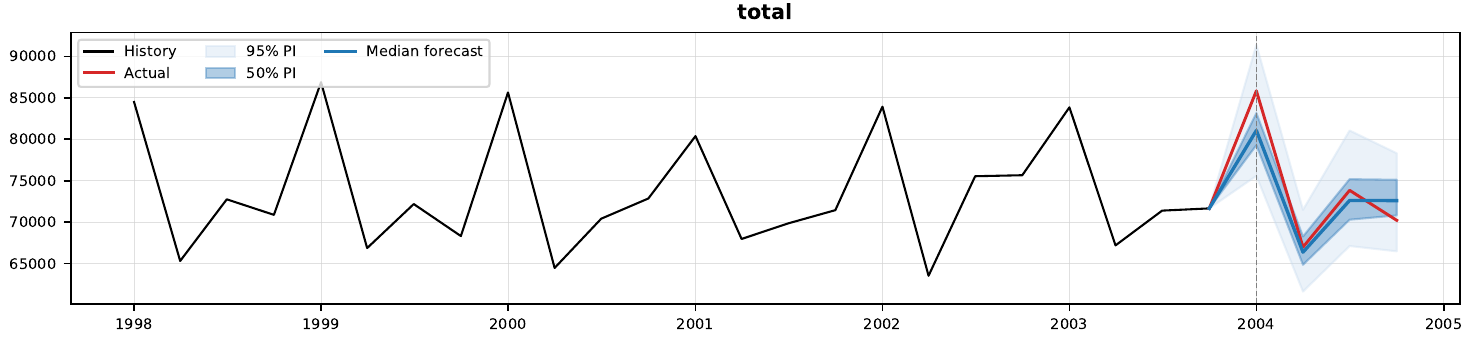}
        \caption{Country}
    \end{subfigure}
    \hfill
    \begin{subfigure}[b]{0.48\textwidth}
        \includegraphics[width=\textwidth]{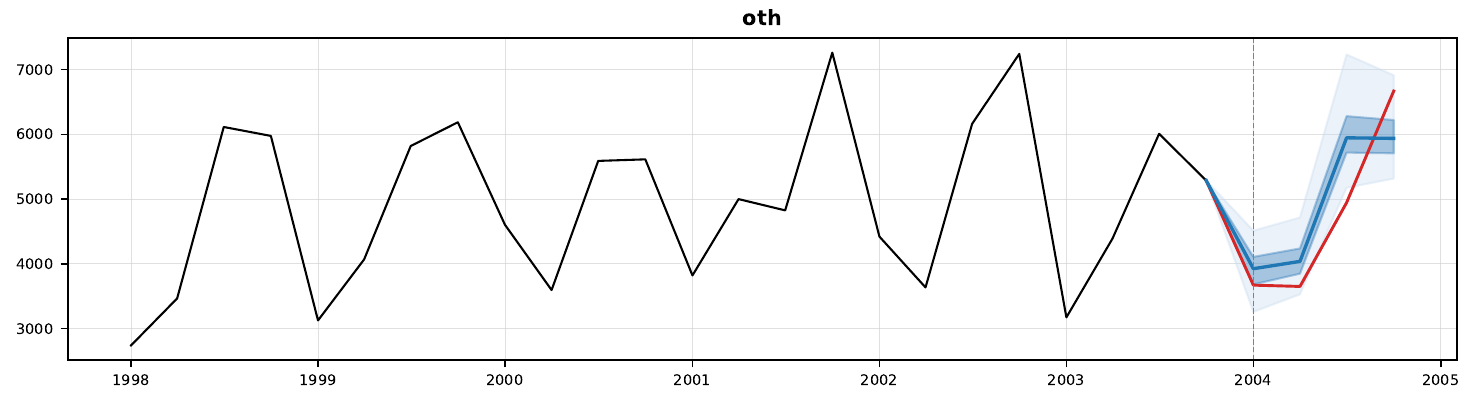}
        \caption{Country/Purpose}
    \end{subfigure}
    \vskip\baselineskip
    \begin{subfigure}[b]{0.48\textwidth}
        \includegraphics[width=\textwidth]{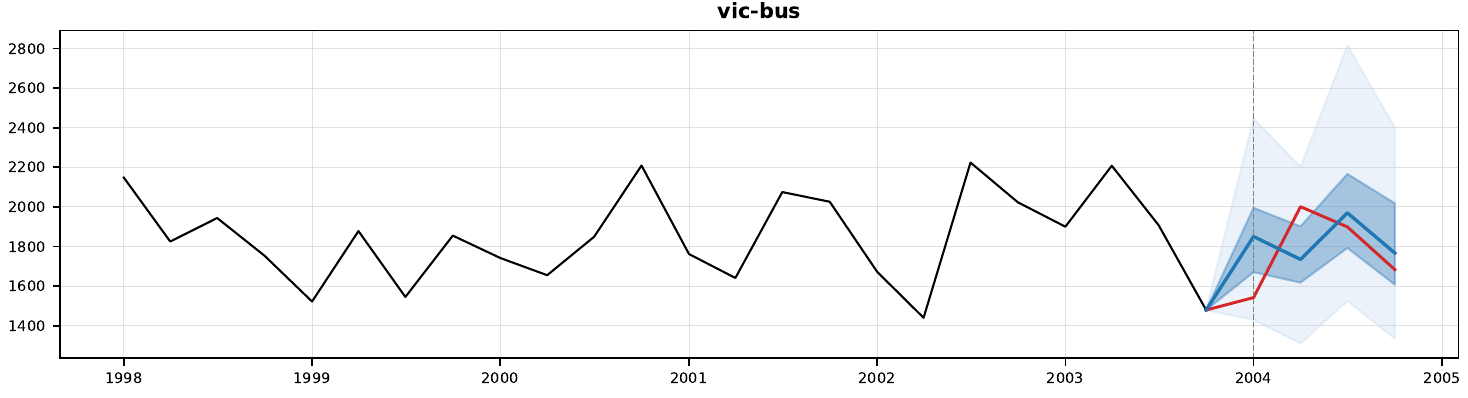}
        \caption{Country/Purpose/State}
    \end{subfigure}
    \hfill
    \begin{subfigure}[b]{0.48\textwidth}
        \includegraphics[width=\textwidth]{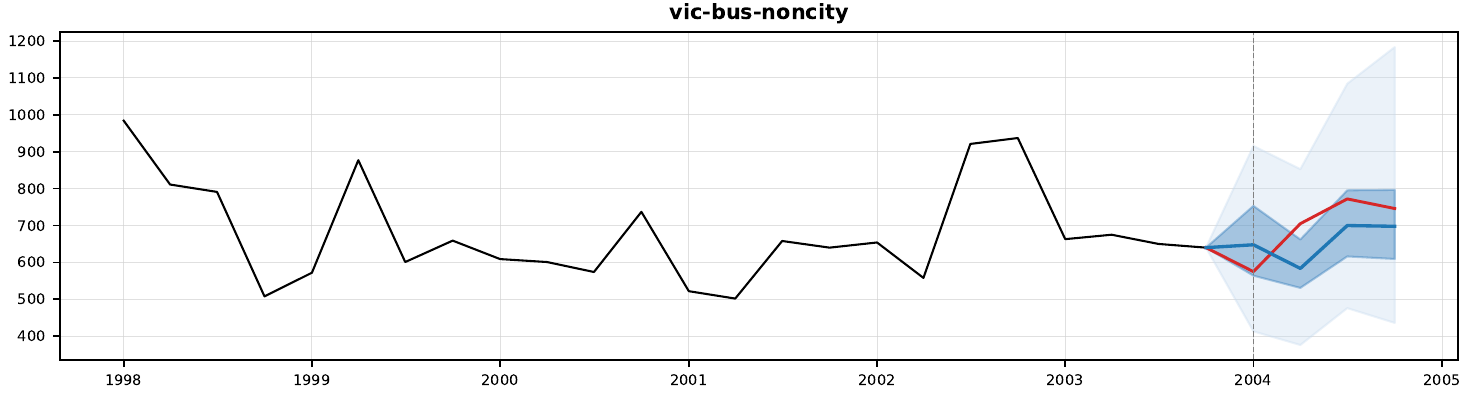}
        \caption{Country/Purpose/State/CityNonCity}
    \end{subfigure}
    \caption{Exemplar forecast distributions for the \texttt{Tourism-S} dataset across its four hierarchical levels. Black denotes the observed context, red the realized future, the blue line the median forecast, and the blue ribbons the central 50\% and 95\% prediction intervals. The vertical dashed line marks the forecast origin.}
    \label{fig:tourism_s_forecasts}
\end{figure}

\begin{figure}[!ht]
    \centering
    \begin{subfigure}[b]{0.48\textwidth}
        \includegraphics[width=\textwidth]{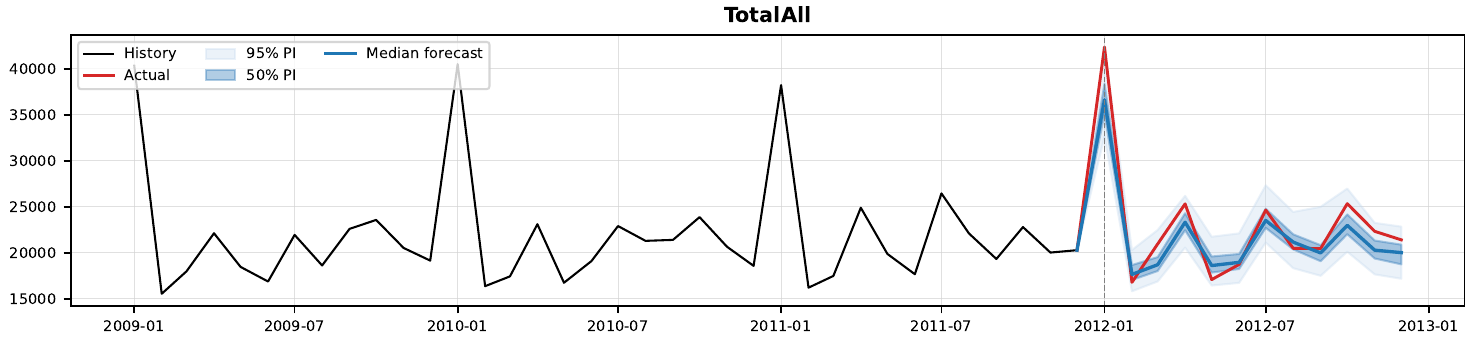}
        \caption{Country}
    \end{subfigure}
    \hfill
    \begin{subfigure}[b]{0.48\textwidth}
        \includegraphics[width=\textwidth]{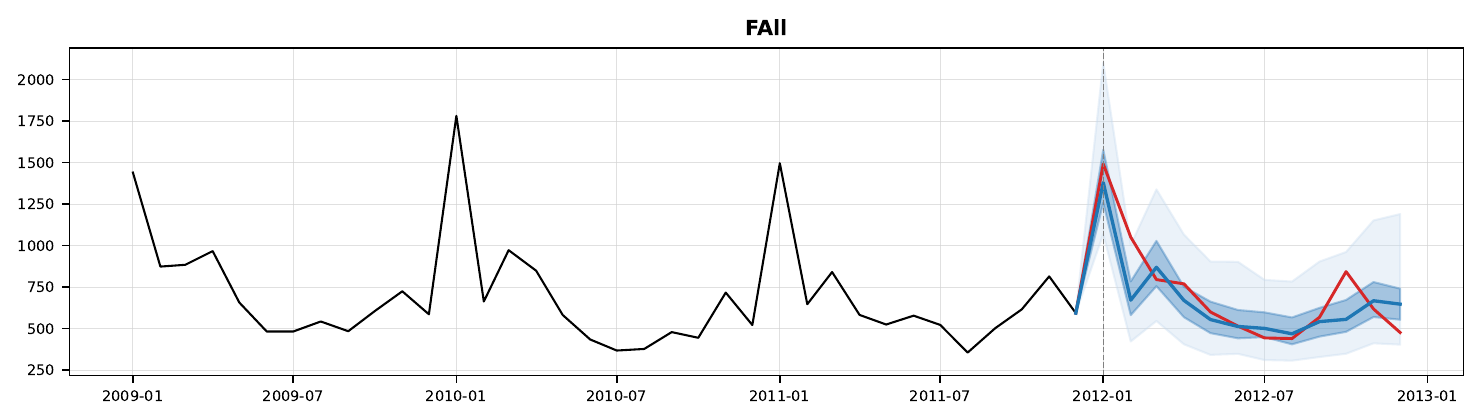}
        \caption{Country/State}
    \end{subfigure}

    \vskip\baselineskip 
    \begin{subfigure}[b]{0.48\textwidth}
        \includegraphics[width=\textwidth]{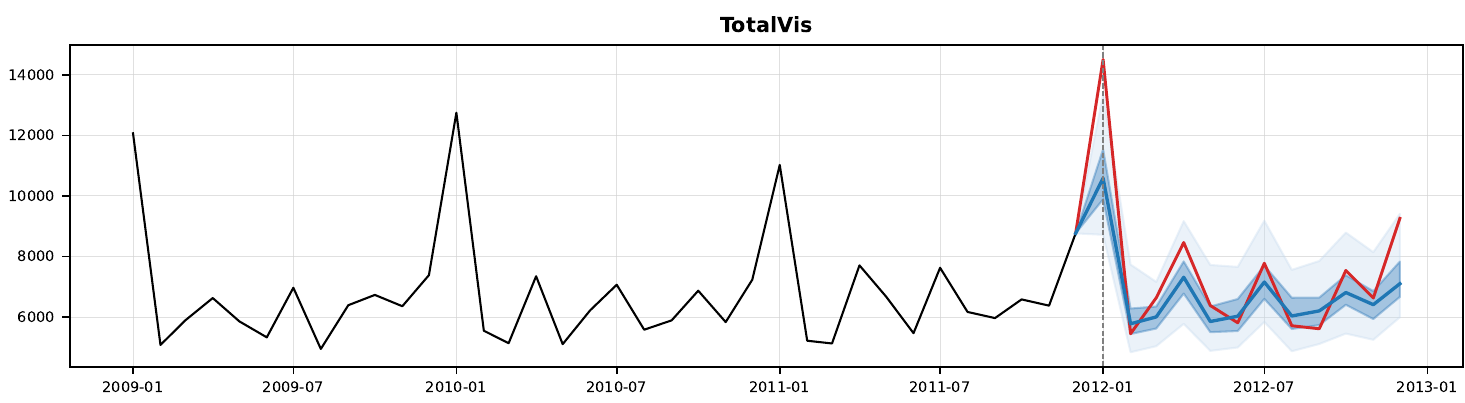}
        \caption{Country/Purpose}
    \end{subfigure}
    \hfill
    \begin{subfigure}[b]{0.48\textwidth}
        \includegraphics[width=\textwidth]{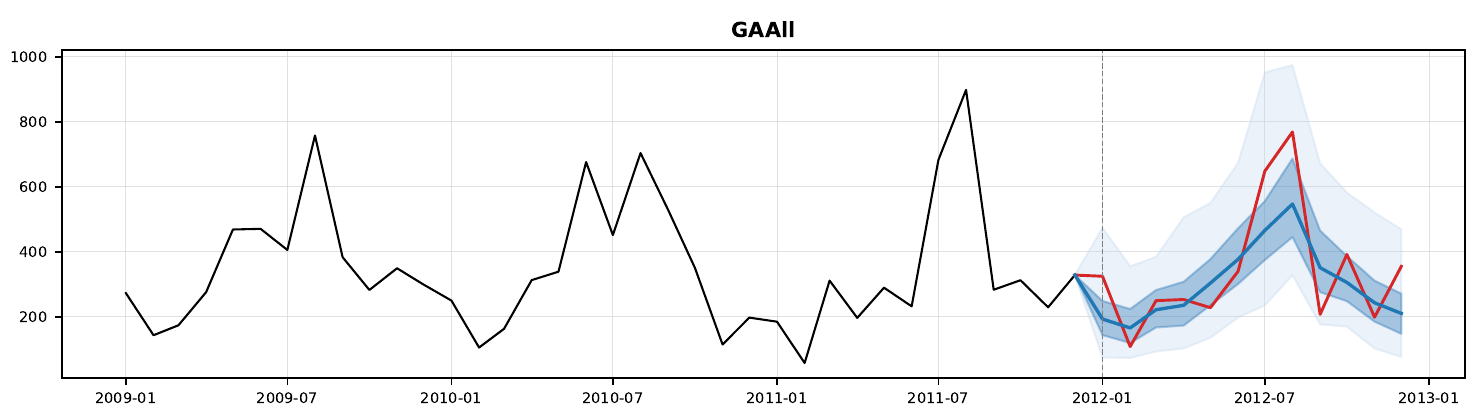}
        \caption{Country/State/Zone}
    \end{subfigure}

    \vskip\baselineskip 
    \begin{subfigure}[b]{0.48\textwidth}
        \includegraphics[width=\textwidth]{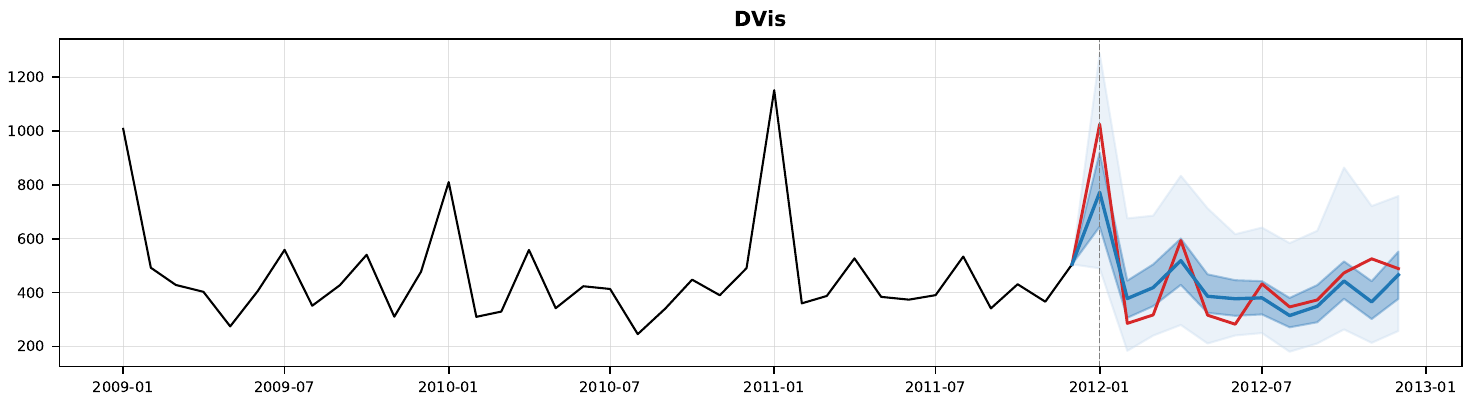}
        \caption{Country/State/Purpose}
    \end{subfigure}
    \hfill
    \begin{subfigure}[b]{0.48\textwidth}
        \includegraphics[width=\textwidth]{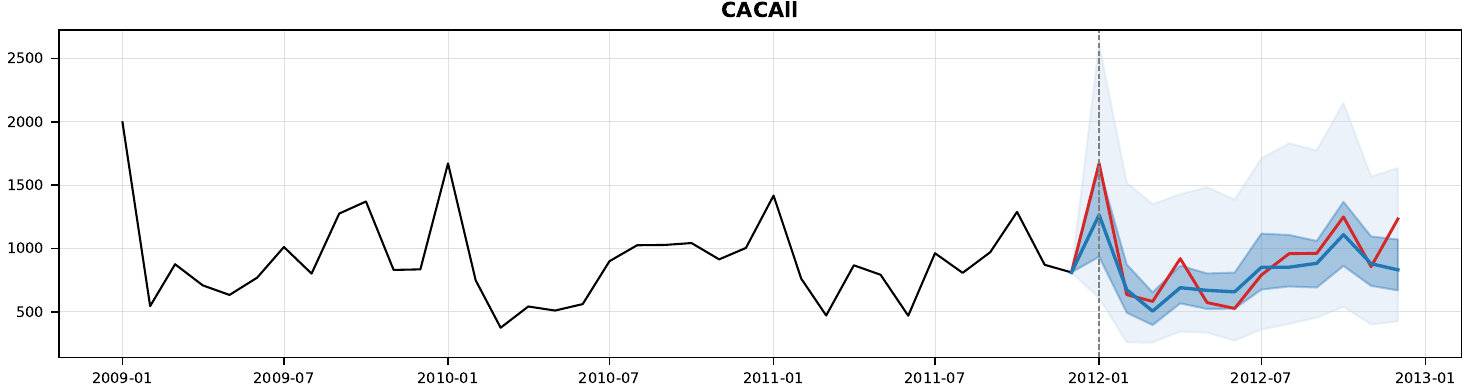}
        \caption{Country/State/Zone/Region}
    \end{subfigure}

    \vskip\baselineskip 
    \begin{subfigure}[b]{0.48\textwidth}
        \includegraphics[width=\textwidth]{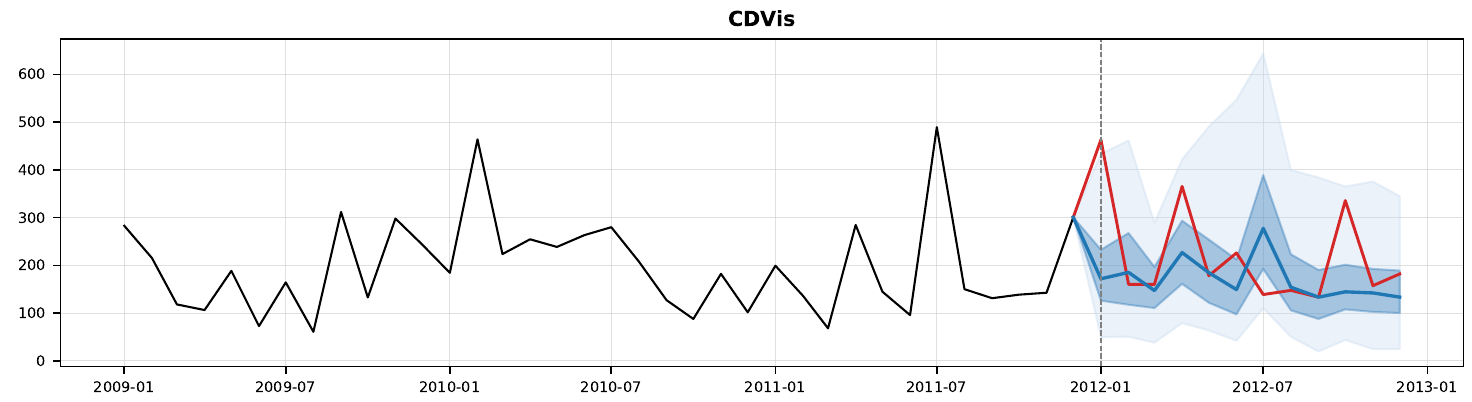}
        \caption{Country/State/Zone/Purpose}
    \end{subfigure}
    \hfill
    \begin{subfigure}[b]{0.48\textwidth}
        \includegraphics[width=\textwidth]{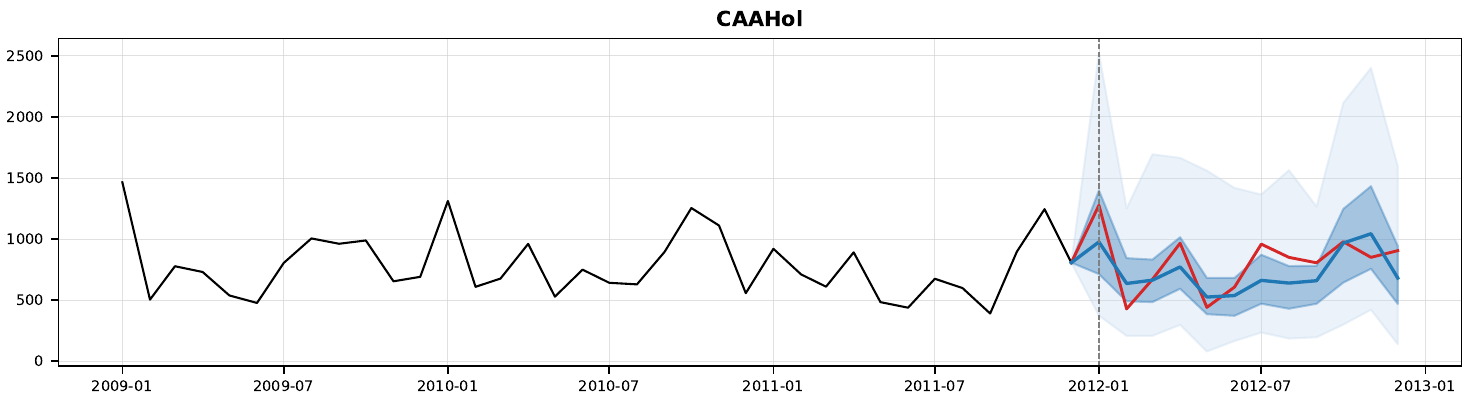}
        \caption{Country/State/Zone/Region/Purpose}
    \end{subfigure}

    \caption{Hierarchical forecast distributions for the \texttt{Tourism-L} dataset. Black denotes the observed context, red the realized future, the blue line the median forecast, and the blue ribbons the central 50\% and 95\% prediction intervals. The vertical dashed line marks the forecast origin.}
    \label{fig:tourism_l_forecasts}
\end{figure}

\begin{figure}[!ht]
    \centering
    \begin{subfigure}[b]{0.32\textwidth}
        \includegraphics[width=\textwidth]{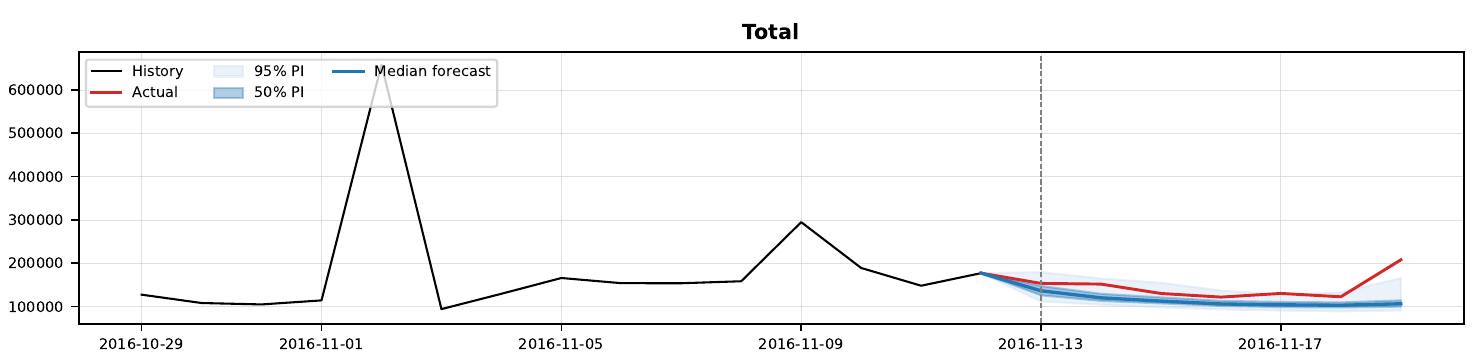}
        \caption{Views}
    \end{subfigure}
    \hfill
    \begin{subfigure}[b]{0.32\textwidth}
        \includegraphics[width=\textwidth]{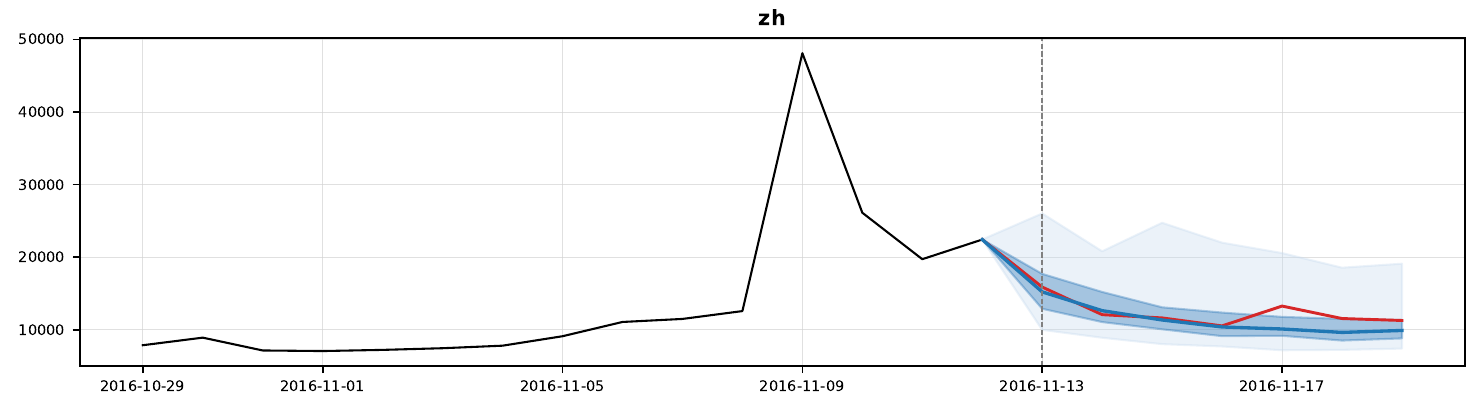}
        \caption{Views/Country}
    \end{subfigure}
    \hfill
    \begin{subfigure}[b]{0.32\textwidth}
        \includegraphics[width=\textwidth]{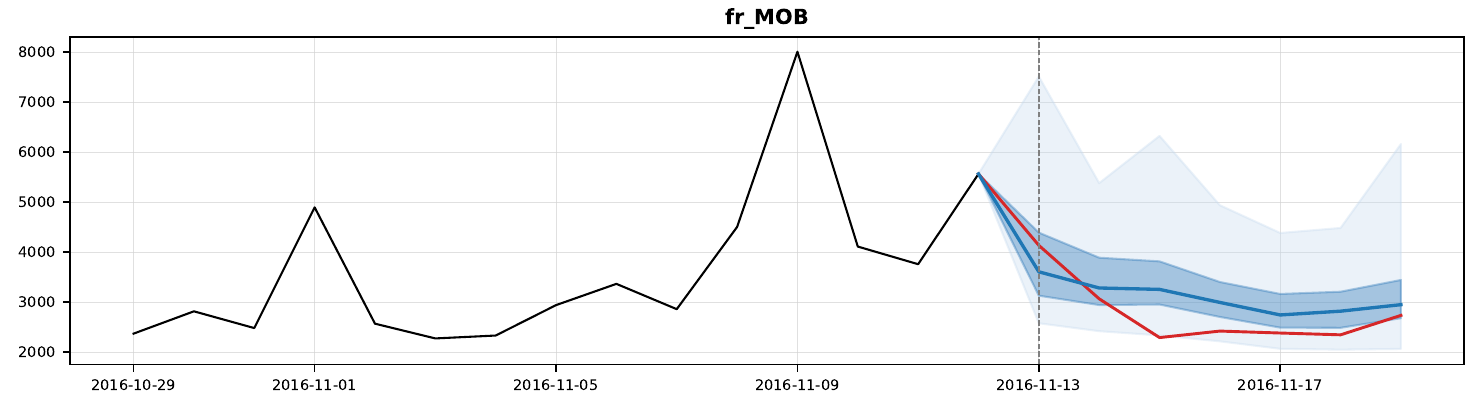}
        \caption{Views/Country/Access}
    \end{subfigure}
    
    \vskip\baselineskip
    
    \begin{subfigure}[b]{0.48\textwidth}
        \includegraphics[width=\textwidth]{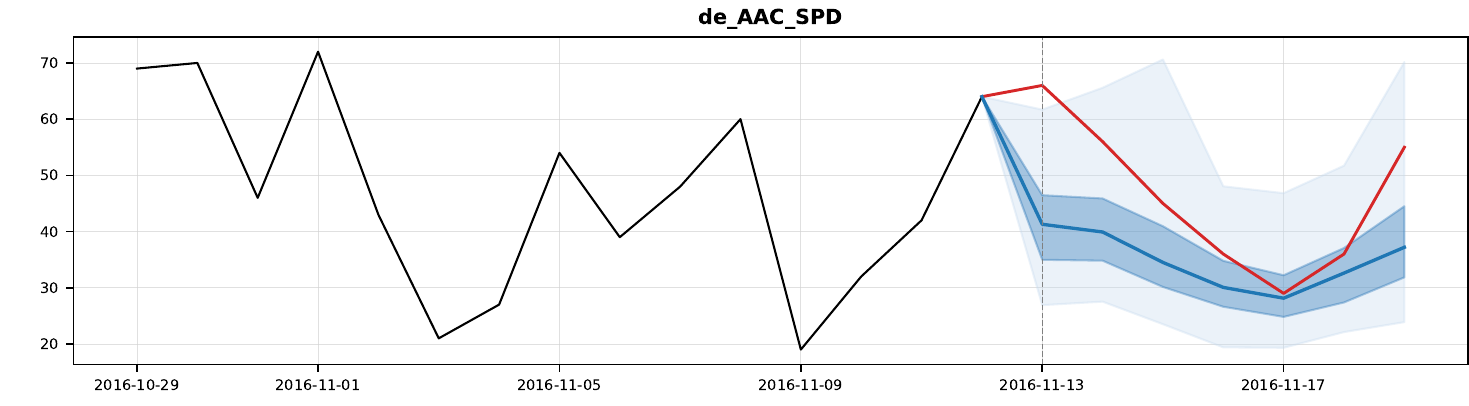}
        \caption{Views/Country/Access/Agent}
    \end{subfigure}
    \hfill
    \begin{subfigure}[b]{0.48\textwidth}
        \includegraphics[width=\textwidth]{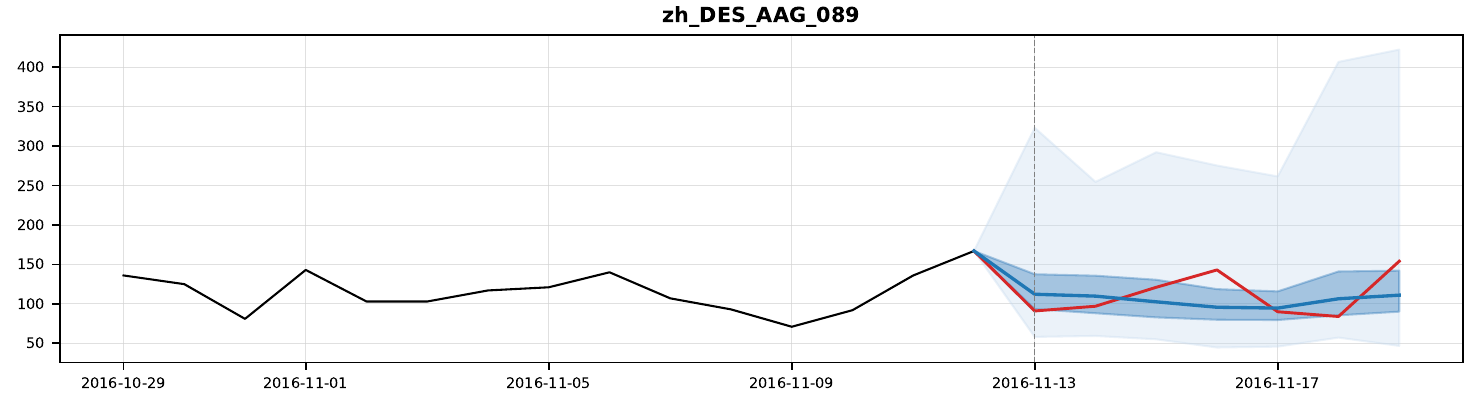}
        \caption{Views/Country/Access/Agent/Topic}
    \end{subfigure}
    \caption{Predictive distributions for the \texttt{Wiki} dataset. Black denotes the observed context, red the realized future, the blue line the median forecast, and the blue ribbons the central 50\% and 95\% prediction intervals. The vertical dashed line marks the forecast origin.}
    \label{fig:wiki_forecasts}
\end{figure}

\begin{figure}[!ht]
    \centering
    \begin{subfigure}[b]{0.48\textwidth}
        \includegraphics[width=\textwidth]{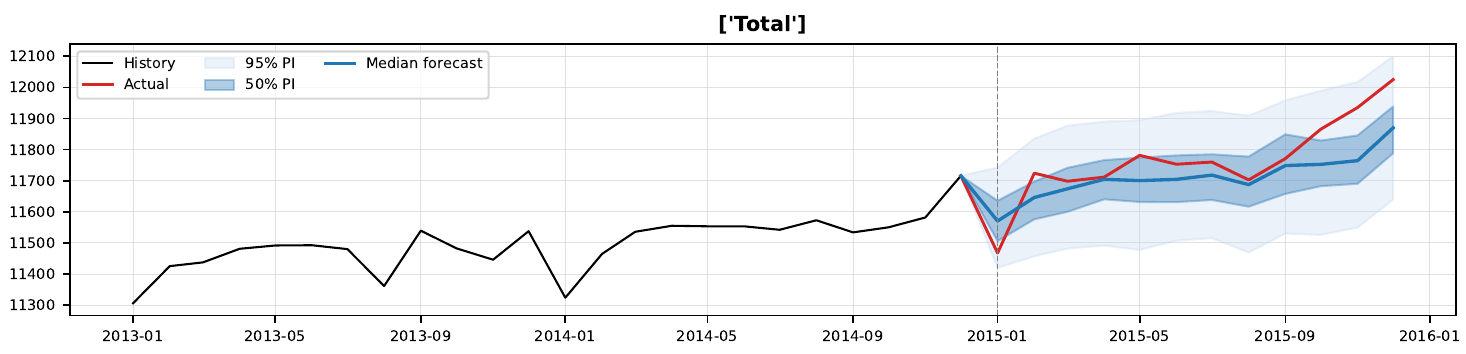}
        \caption{Country}
    \end{subfigure}
    \hfill
    \begin{subfigure}[b]{0.48\textwidth}
        \includegraphics[width=\textwidth]{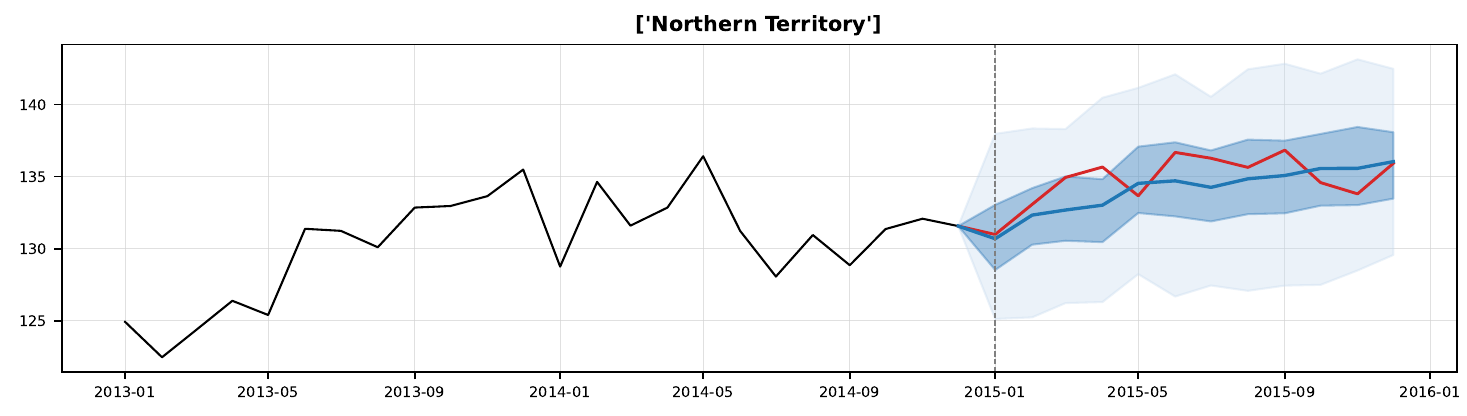}
        \caption{Country/Region}
    \end{subfigure}
    
    \vskip\baselineskip
    
    \begin{subfigure}[b]{0.48\textwidth}
        \includegraphics[width=\textwidth]{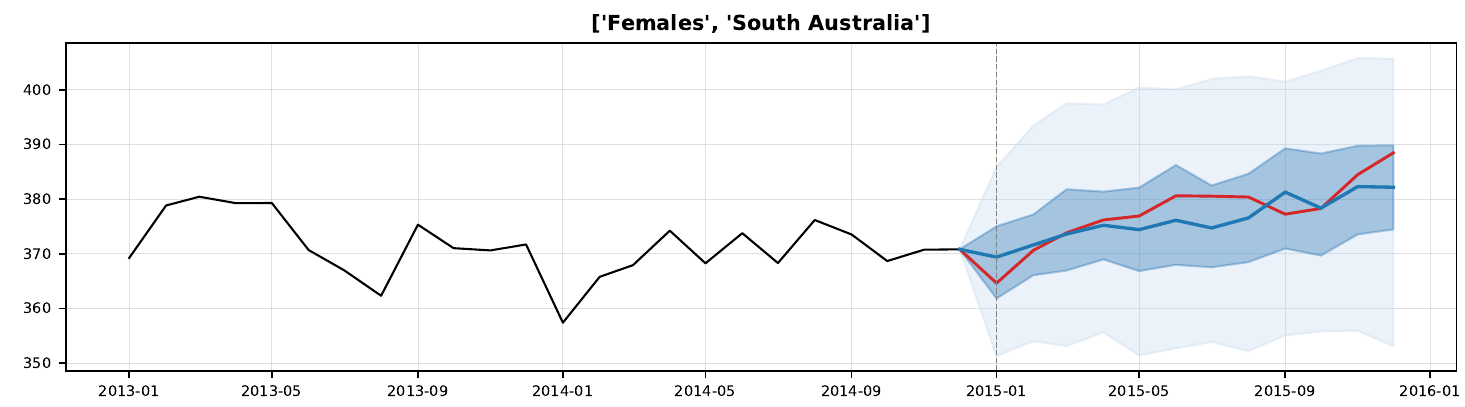}
        \caption{Country/Gender/Region}
    \end{subfigure}
    \hfill
    \begin{subfigure}[b]{0.48\textwidth}
        \includegraphics[width=\textwidth]{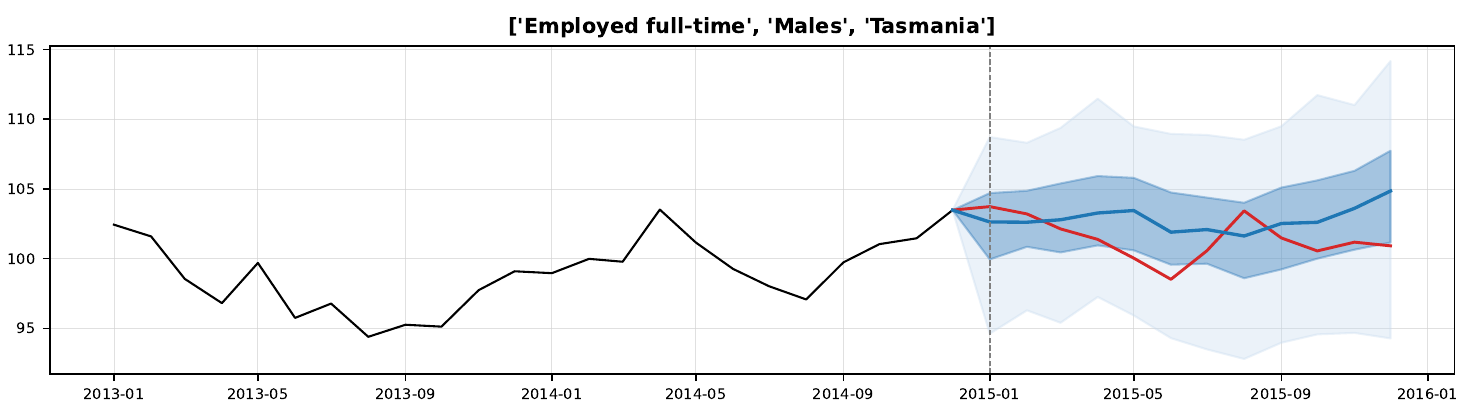}
        \caption{Country/Employment/Gender/Region}
    \end{subfigure}
    \caption{Probabilistic forecasts for the \texttt{Labour} dataset. Black denotes the observed context, red the realized future, the blue line the median forecast, and the blue ribbons the central 50\% and 95\% prediction intervals. The vertical dashed line marks the forecast origin.}
    \label{fig:labour_forecasts}
\end{figure}

We provide exemplar forecast distributions generated by HCFM across all aggregation levels for the \texttt{Tourism-S}, \texttt{Tourism-L}, \texttt{Wiki}, and \texttt{Labour} datasets. In Figures~\ref{fig:tourism_s_forecasts}--\ref{fig:labour_forecasts}, the black curve shows the observed context window, the red curve shows the realized future, the blue line shows the median forecast, and the blue ribbons show the central 50\% and 95\% prediction intervals. A vertical dashed line marks the forecast origin, i.e. the boundary between the observed history and the forecast horizon. No individual sample paths are shown. The plotted examples are randomly selected from each hierarchy and are intended to illustrate the qualitative behavior of the predictive distribution under coherence-guided dynamics.

\section{Additional results}
\label{app:additional_results}

\subsection{Evaluation of point-wise forecasts}
\label{app:point_forecasts}
To complement the probabilistic results in ~\Cref{sec:experiments}, we also evaluate mean forecasts through the relative squared error (relSE). Let $\bar{y}_{[i][h],t}:=(\bar{y}_{[i],1,t},\dots,\bar{y}_{[i],N_h,t})$ denote the mean forecast for series $i$ at forecast time origin $t$ over horizons $h\in\{1,\dots,N_h\}$. relSE compares the squared error of these mean forecasts (aggregated across hierarchy levels) to the squared error of the Naive baseline that uses the last observation $y_{[i],t}$ as a point forecast. Table~\ref{tab:all_relmse} reports relSE across datasets and hierarchy levels.

\begin{table*}[!ht]
\centering
\caption{Empirical evaluation of mean hierarchical forecasts. Each cell reports mean relative squared error (relSE) $\pm$ standard deviation across 3 rolling chained cross-validated windows. Lower is better. HCFM entries use the default soft-guided dynamics in \cref{eq:hcfm_vecfield}. Best and second-best results are determined from the unrounded mean; the reported standard deviations are descriptive and are not used as a tie-breaker.}
\label{tab:all_relmse}
\begin{adjustbox}{max width=\textwidth}
\scriptsize
\begin{tabular}{llccccccc}
\toprule
Dataset & Level / Hierarchy & HCFM-MQCNN & HCFM-UNet & CLOVER & HierE2E & ProbHardE2E & \revision{Hier-Transformer-CNF/FRT} & PERMBU-MinT$^{*}$ \\
\midrule
\multirow{5}{*}{Traffic}& Overall  & \pmnum{1.350834}{1.730367} & \secondbest{\pmnum{0.167560}{0.214281}} & \textbf{\pmnum{0.133387}{0.122759}} & \pmnum{0.382072}{0.283312} & \pmnum{1.061738}{1.581433} & \pmnum{0.598826}{0.178678} & \pmnum{0.673959}{0.213511} \\
& Level1  & \pmnum{2.307892}{3.410663} & \secondbest{\pmnum{0.305388}{0.474320}} & \textbf{\pmnum{0.119082}{0.102556}} & \pmnum{0.394835}{0.345632} & \pmnum{1.699270}{2.785457} & \pmnum{0.592267}{0.184089} & \pmnum{0.518626}{0.403377} \\
& Level2  & \pmnum{2.153010}{3.128273} & \secondbest{\pmnum{0.256587}{0.392593}} & \textbf{\pmnum{0.131771}{0.113305}} & \pmnum{0.497876}{0.520575} & \pmnum{1.836381}{2.961605} & \pmnum{0.602417}{0.174167} & \pmnum{0.839778}{0.297733} \\
& Level3  & \pmnum{0.938729}{0.968708} & \textbf{\pmnum{0.130811}{0.118476}} & \secondbest{\pmnum{0.156503}{0.209739}} & \pmnum{0.382530}{0.275616} & \pmnum{0.852750}{1.025591} & \pmnum{0.604854}{0.172620} & \pmnum{0.639416}{0.142748} \\
& Level4  & \pmnum{0.817125}{0.101515} & \textbf{\pmnum{0.138143}{0.198735}} & \secondbest{\pmnum{0.365847}{0.388070}} & \pmnum{0.633302}{0.207654} & \pmnum{0.857104}{0.135957} & \pmnum{0.818840}{0.103351} & \pmnum{1.104660}{0.467603} \\
\midrule
\multirow{5}{*}{Tourism-S}& Overall & \secondbest{\pmnum{0.254021}{0.187555}} & \pmnum{0.272148}{0.142485} & \textbf{\pmnum{0.231523}{0.095138}} & \pmnum{0.333232}{0.192760} & \pmnum{0.488289}{0.479084} & \pmnum{0.748279}{0.279972} & \pmnum{0.796726}{0.241781} \\
& Country & \secondbest{\pmnum{0.246351}{0.300958}} & \pmnum{0.255809}{0.160925} & \textbf{\pmnum{0.246212}{0.168904}} & \pmnum{0.314147}{0.283990} & \pmnum{0.475816}{0.592994} & \pmnum{0.777818}{0.317011} & \pmnum{0.927554}{0.165238} \\
& Country/Purpose & \pmnum{0.250106}{0.173822} & \secondbest{\pmnum{0.244151}{0.174079}} & \textbf{\pmnum{0.198235}{0.097252}} & \pmnum{0.350231}{0.218518} & \pmnum{0.496356}{0.436427} & \pmnum{0.727681}{0.315438} & \pmnum{0.717934}{0.347390} \\
& Country/Purpose/State & \secondbest{\pmnum{0.262238}{0.139717}} & \pmnum{0.346263}{0.146719} & \textbf{\pmnum{0.246262}{0.095797}} & \pmnum{0.338244}{0.122621} & \pmnum{0.497994}{0.394871} & \pmnum{0.750300}{0.221041} & \pmnum{0.741706}{0.201996} \\
& Country/Purpose/State/CityNonCity & \secondbest{\pmnum{0.262781}{0.125928}} & \pmnum{0.336097}{0.120867} & \textbf{\pmnum{0.250617}{0.100869}} & \pmnum{0.335509}{0.101856} & \pmnum{0.482374}{0.361856} & \pmnum{0.709909}{0.191618} & \pmnum{0.754453}{0.171227} \\
\midrule
\multirow{9}{*}{Tourism-L}& Overall & \secondbest{\pmnum{0.161107}{0.028345}} & \textbf{\pmnum{0.137925}{0.035877}} & \pmnum{0.192794}{0.071218} & \pmnum{2.140274}{3.273854} & \pmnum{0.565783}{0.454817} & \pmnum{0.805926}{0.318803} & -- \\
& Country & \secondbest{\pmnum{0.148987}{0.026571}} & \textbf{\pmnum{0.106890}{0.029313}} & \pmnum{0.210713}{0.137204} & \pmnum{2.961159}{4.652863} & \pmnum{0.559271}{0.432600} & \pmnum{0.992665}{0.470183} & -- \\
& Country/State & \textbf{\pmnum{0.165487}{0.043747}} & \secondbest{\pmnum{0.173170}{0.097106}} & \pmnum{0.212149}{0.059063} & \pmnum{2.406934}{3.672260} & \pmnum{0.620413}{0.447066} & \pmnum{0.865952}{0.402289} & -- \\
& Country/Purpose & \secondbest{\pmnum{0.119364}{0.039306}} & \textbf{\pmnum{0.092304}{0.014997}} & \pmnum{0.130991}{0.061626} & \pmnum{1.560736}{2.372886} & \pmnum{0.469904}{0.413065} & \pmnum{0.682867}{0.248864} & -- \\
& Country/State/Zone & \secondbest{\pmnum{0.247340}{0.035616}} & \textbf{\pmnum{0.244641}{0.075383}} & \pmnum{0.269256}{0.012804} & \pmnum{1.810354}{2.586994} & \pmnum{0.714967}{0.545894} & \pmnum{0.715986}{0.146976} & -- \\
& Country/State/Purpose & \secondbest{\pmnum{0.167058}{0.041574}} & \textbf{\pmnum{0.160302}{0.039779}} & \pmnum{0.176575}{0.025802} & \pmnum{1.287839}{1.841451} & \pmnum{0.593827}{0.535932} & \pmnum{0.649329}{0.200891} & -- \\
& Country/State/Zone/Region & \secondbest{\pmnum{0.292696}{0.062970}} & \textbf{\pmnum{0.286854}{0.081306}} & \pmnum{0.293928}{0.040132} & \pmnum{1.358271}{1.782087} & \pmnum{0.879086}{0.811007} & \pmnum{0.625507}{0.090944} & -- \\
& Country/State/Zone/Purpose & \secondbest{\pmnum{0.262128}{0.044130}} & \textbf{\pmnum{0.259124}{0.058516}} & \pmnum{0.263097}{0.033647} & \pmnum{1.072426}{1.378510} & \pmnum{0.633294}{0.534482} & \pmnum{0.595309}{0.103215} & -- \\
& Country/State/Zone/Region/Purpose & \pmnum{0.323854}{0.078575} & \secondbest{\pmnum{0.319951}{0.075830}} & \textbf{\pmnum{0.306849}{0.060331}} & \pmnum{0.883377}{0.999139} & \pmnum{0.708882}{0.617367} & \pmnum{0.567469}{0.112667} & -- \\
\midrule
\multirow{5}{*}{Labour}& Overall & \pmnum{0.722752}{0.339888} & \pmnum{0.543659}{0.073022} & \pmnum{0.636144}{0.477030} & \secondbest{\pmnum{0.501662}{0.185185}} & \pmnum{2.682517}{0.903612} & \pmnum{1.793156}{0.386069} & \textbf{\pmnum{0.126652}{0.112211}} \\
& Country & \pmnum{0.709685}{0.608425} & \pmnum{0.340118}{0.098388} & \pmnum{0.420212}{0.391267} & \textbf{\pmnum{0.112065}{0.037886}} & \pmnum{2.502344}{0.808860} & \pmnum{1.503643}{0.767367} & \secondbest{\pmnum{0.113697}{0.153344}} \\
& Country/Region & \secondbest{\pmnum{0.635690}{0.171874}} & \pmnum{0.719700}{0.244588} & \pmnum{0.903593}{0.729938} & \pmnum{1.013837}{0.472309} & \pmnum{3.538506}{1.426944} & \pmnum{2.409384}{0.416454} & \textbf{\pmnum{0.104276}{0.061798}} \\
& Country/Gender/Region & \pmnum{0.787186}{0.035851} & \secondbest{\pmnum{0.754129}{0.239970}} & \pmnum{0.828322}{0.539402} & \pmnum{0.901913}{0.255419} & \pmnum{3.093084}{1.350783} & \pmnum{2.054013}{0.140558} & \textbf{\pmnum{0.142978}{0.064686}} \\
& Country/Employment/Gender/Region & \secondbest{\pmnum{0.849609}{0.126344}} & \pmnum{0.857054}{0.191808} & \pmnum{0.933044}{0.321121} & \pmnum{1.002582}{0.248204} & \pmnum{2.134851}{0.349705} & \pmnum{1.913167}{0.106001} & \textbf{\pmnum{0.308656}{0.066918}} \\
\midrule
\multirow{6}{*}{Wiki}& Overall & \secondbest{\pmnum{0.577274}{0.405948}} & \textbf{\pmnum{0.550214}{0.415743}} & \pmnum{1.303601}{0.447122} & \pmnum{1.720796}{0.458189} & \pmnum{2.686044}{1.813796} & \pmnum{4.288215}{3.479733} & \pmnum{3.173877}{3.966721} \\
& Views & \textbf{\pmnum{0.417797}{0.442052}} & \secondbest{\pmnum{0.422524}{0.420250}} & \pmnum{0.894951}{0.536288} & \pmnum{1.239218}{0.376737} & \pmnum{3.103579}{2.712189} & \pmnum{4.598559}{3.575424} & \pmnum{2.698707}{3.691280} \\
& Views/Country & \secondbest{\pmnum{0.619229}{0.374176}} & \textbf{\pmnum{0.587917}{0.424927}} & \pmnum{1.744208}{0.958421} & \pmnum{2.209101}{1.851497} & \pmnum{2.687149}{1.510148} & \pmnum{5.567127}{5.434965} & \pmnum{4.102895}{5.719914} \\
& Views/Country/Access & \secondbest{\pmnum{0.717158}{0.420845}} & \textbf{\pmnum{0.661517}{0.427611}} & \pmnum{1.530287}{0.517834} & \pmnum{1.731354}{0.630067} & \pmnum{2.044494}{1.050448} & \pmnum{3.425313}{2.492826} & \pmnum{2.871170}{2.963798} \\
& Views/Country/Access/Agent & \secondbest{\pmnum{0.716261}{0.402930}} & \textbf{\pmnum{0.657982}{0.405264}} & \pmnum{1.659721}{0.746215} & \pmnum{1.761473}{0.751951} & \pmnum{2.042547}{0.920597} & \pmnum{3.546044}{2.659276} & \pmnum{2.966245}{3.087251} \\
& Views/Country/Access/Agent/Topic & \secondbest{\pmnum{0.715840}{0.324647}} & \textbf{\pmnum{0.664615}{0.353148}} & \pmnum{1.592324}{0.725002} & \pmnum{2.857959}{1.515992} & \pmnum{3.127005}{2.035436} & \pmnum{3.833849}{3.644259} & \pmnum{4.366255}{5.391972} \\
\midrule
\multirow{5}{*}{Favorita}& Overall & \pmnum{0.718476}{0.064808} & \textbf{\textcolor{blue}{\pmnum{0.608174}{0.101009}}} & \secondbest{\pmnum{0.623169}{0.102686}} & \pmnum{1.179469}{0.065761} & \pmnum{1.194003}{0.110069} & \pmnum{2.117915}{0.655839} & \pmnum{0.778953}{0.043187} \\
& Country & \pmnum{0.770394}{0.129694} & \textbf{\textcolor{blue}{\pmnum{0.637631}{0.181436}}} & \secondbest{\pmnum{0.645189}{0.155073}} & \pmnum{1.368943}{0.063933} & \pmnum{1.404887}{0.234135} & \pmnum{2.440025}{1.123107} & \pmnum{0.757268}{0.047359} \\
& Country/State & \pmnum{0.686215}{0.043656} & \secondbest{\textcolor{blue}{\pmnum{0.578376}{0.061079}}} & \textbf{\pmnum{0.598917}{0.078032}} & \pmnum{1.114057}{0.112413} & \pmnum{1.116277}{0.087586} & \pmnum{2.065220}{0.556336} & \pmnum{0.800079}{0.047519} \\
& Country/State/City & \pmnum{0.686512}{0.050950} & \secondbest{\textcolor{blue}{\pmnum{0.577219}{0.061747}}} & \textbf{\pmnum{0.599394}{0.086385}} & \pmnum{1.096243}{0.145752} & \pmnum{1.092354}{0.117715} & \pmnum{2.010582}{0.510521} & \pmnum{0.800538}{0.045532} \\
& Country/State/City/Store & \pmnum{0.651063}{0.026578} & \textbf{\textcolor{blue}{\pmnum{0.620103}{0.021045}}} & \secondbest{\pmnum{0.631272}{0.025728}} & \pmnum{0.742017}{0.039292} & \pmnum{0.746254}{0.017427} & \pmnum{1.275766}{0.481883} & \pmnum{0.894707}{0.062404} \\
\bottomrule
\end{tabular}
\end{adjustbox}
\vspace{0.1cm}
{\footnotesize $^{*}$PERMBU-MinT requires a strict hierarchy and does not support grouped hierarchies like Tourism-L.}
\end{table*}

\subsection{\textcolor{blue}{Additional baseline comparisons}}
\label{app:general_forecasters}

We compare HCFM-UNet (Full Soft) with its Leaves Only ablation and N-HiTS (Bottom-Up)~\citep{NHiTS}. Leaves Only retains our $L_1$ trajectory forecaster and past consistency on the leaves, followed by bottom-up aggregation. Full Soft achieves the lowest overall mean sCRPS on all five datasets (\Cref{tab:HCFM-UNet_leaves_full_vs_nhits_bottom_up}).

\paragraph{N-HiTS (Bottom-Up).}
For each leaf series $i$, the N-HiTS backbone processes its observed history $\mathbf{x}_i$ to produce the horizon output
\[
\mathbf{z}_{i,1:H}=\operatorname{NHiTS}(\mathbf{x}_i).
\]
A learned linear output head maps $\mathbf{z}_{i,1:H}$ to location and scale vectors $\boldsymbol{\mu}_i$, $\boldsymbol{\sigma}_i$, and a factor-loading matrix $\mathbf{F}_i$. Leaf forecast samples are generated as
\[
\widetilde{\mathbf{y}}_i^{(k)}
=\operatorname{ReLU}\!\left(
\boldsymbol{\mu}_i
+\boldsymbol{\sigma}_i\odot\boldsymbol{\epsilon}_i^{(k)}
+\mathbf{F}_i\boldsymbol{\eta}^{(k)}
\right),
\]
where $\boldsymbol{\epsilon}_i^{(k)}$ is series-specific noise and $\boldsymbol{\eta}^{(k)}$ is shared across leaf series for sample $k$. The loadings $\mathbf{F}_i$ couple the leaf forecasts through the shared factors, $\odot$ denotes elementwise multiplication, and ReLU clips negative sampled values to zero. The model is trained with a Monte Carlo CRPS objective. Stacking the leaf trajectories into $\widetilde{\mathbf{Y}}_{\mathrm{bottom}}^{(k)}$, we reconstruct the full-hierarchy forecast by bottom-up aggregation:
\[
\widetilde{\mathbf{Y}}_{\mathrm{all}}^{(k)}
=\mathbf{S}\widetilde{\mathbf{Y}}_{\mathrm{bottom}}^{(k)},
\]
where $\mathbf{S}$ is the summation matrix. This reconstruction yields coherent forecasts at every hierarchy level and forecast step for each sample.

\textcolor{blue}{\textbf{PROFHiT.} We ran the authors’ released PROFHiT implementation ~\citep{Profhit} on five datasets. Model selection was based on validation sCRPS, and we report the corresponding test scores of the selected models. \Cref{tab:profhit_scrps}  summarizes mean overall test sCRPS and standard deviation across the three evaluation windows, alongside the HCFM results from (\Cref{tab:all_scrps_updated}).  HCFM-UNet has lower mean overall test sCRPS on all five datasets.}

\begin{table}[!ht]
\centering
\scriptsize
\caption{\textcolor{blue}{Mean overall sCRPS for PROFHiT and our HCFM models (from \Cref{tab:all_scrps_updated}).}}
\label{tab:profhit_scrps}
{\color{blue}
\begin{tabular}{lccc}
\toprule
Dataset & PROFHiT & HCFM-MQCNN & HCFM-UNet \\
\midrule
\texttt{Labour}    & $0.0281 \pm 0.0030$ & \pmnum{0.009561}{0.001348} & \textbf{\pmnum{0.009255}{0.000289}} \\
\texttt{Traffic}   & $0.0719 \pm 0.0251$ & \pmnum{0.093582}{0.014232} & \textbf{\pmnum{0.024452}{0.012240}} \\
\texttt{Tourism-S} & $0.1264 \pm 0.0243$ & \textbf{\pmnum{0.075194}{0.018304}} & \pmnum{0.080762}{0.011676} \\
\texttt{Tourism-L} & $0.2246 \pm 0.0098$ & \pmnum{0.146600}{0.016484} & \textbf{\pmnum{0.136625}{0.006918}} \\
\texttt{Wiki}      & $0.3910 \pm 0.0151$ & \pmnum{0.190658}{0.099735} & \textbf{\pmnum{0.183756}{0.098082}} \\
\bottomrule
\end{tabular}
}
\end{table}

\begin{table*}[!ht]
\centering
\caption{Comparison of the leaf-only HCFM-UNet configuration, the full soft-guided HCFM-UNet model, and N-HiTS (Bottom-Up). Both HCFM-UNet configurations use the same U-Net backbone. HCFM-UNet (Leaves Only) forecasts only the leaf series and obtains forecasts for all non-leaf nodes by bottom-up aggregation. HCFM-UNet (Full Soft) applies the complete soft-guided HCFM dynamics over all nodes in the hierarchy. N-HiTS (Bottom-Up) uses our probabilistic N-HiTS implementation to generate leaf samples and aggregates them sample-wise through the hierarchy (Appendix~\ref{app:general_forecasters}). Each cell reports mean scaled CRPS (sCRPS) $\pm$ standard deviation across 3 rolling chained cross-validated windows. Lower is better. The best result in each row is determined from the mean and shown in bold; the reported standard deviations are descriptive and are not used as a tie-breaker.}
\label{tab:HCFM-UNet_leaves_full_vs_nhits_bottom_up}
\begin{adjustbox}{max width=\textwidth}
\scriptsize
\begin{tabular}{llccc}
\toprule
Dataset
& Level / Hierarchy
& \shortstack{HCFM-UNet\\(Leaves Only)}
& \shortstack{HCFM-UNet\\(Full Soft)}
& \shortstack{N-HiTS\\(Bottom-Up)} \\
\midrule

\multirow{5}{*}{Traffic}
& Overall
& \pmnum{0.032363}{0.008914}
& \textbf{\pmnum{0.024452}{0.012240}}
& \pmnum{0.091107}{0.025162} \\
& Level1
& \pmnum{0.018902}{0.008518}
& \textbf{\pmnum{0.012471}{0.004978}}
& \pmnum{0.048457}{0.026973} \\
& Level2
& \pmnum{0.018981}{0.008224}
& \textbf{\pmnum{0.012786}{0.004894}}
& \pmnum{0.050454}{0.025720} \\
& Level3
& \pmnum{0.022536}{0.007787}
& \textbf{\pmnum{0.017189}{0.008462}}
& \pmnum{0.058017}{0.016775} \\
& Level4
& \pmnum{0.069033}{0.013052}
& \textbf{\pmnum{0.055362}{0.035576}}
& \pmnum{0.207500}{0.032337} \\

\midrule

\multirow{5}{*}{Tourism-S}
& Overall
& \pmnum{0.086418}{0.009267}
& \textbf{\pmnum{0.080762}{0.011676}}
& \pmnum{0.123813}{0.049384} \\
& Country
& \textbf{\pmnum{0.038807}{0.004997}}
& \pmnum{0.040273}{0.019759}
& \pmnum{0.103373}{0.061470} \\
& Country/Purpose
& \pmnum{0.068634}{0.018780}
& \textbf{\pmnum{0.059164}{0.014335}}
& \pmnum{0.106164}{0.052832} \\
& Country/Purpose/State
& \pmnum{0.108299}{0.011777}
& \textbf{\pmnum{0.101291}{0.009974}}
& \pmnum{0.133124}{0.044384} \\
& Country/Purpose/State/CityNonCity
& \pmnum{0.129930}{0.008889}
& \textbf{\pmnum{0.122321}{0.009462}}
& \pmnum{0.152592}{0.039375} \\

\midrule

\multirow{9}{*}{Tourism-L}
& Overall
& \pmnum{0.146703}{0.010835}
& \textbf{\pmnum{0.136625}{0.006918}}
& \pmnum{0.157041}{0.013747} \\
& Country
& \pmnum{0.055670}{0.007363}
& \textbf{\pmnum{0.052867}{0.006591}}
& \pmnum{0.098296}{0.019822} \\
& Country/State
& \pmnum{0.083126}{0.011391}
& \textbf{\pmnum{0.078742}{0.010043}}
& \pmnum{0.107471}{0.016632} \\
& Country/Purpose
& \pmnum{0.094854}{0.014288}
& \textbf{\pmnum{0.082460}{0.011725}}
& \pmnum{0.114388}{0.020995} \\
& Country/State/Zone
& \pmnum{0.130467}{0.006825}
& \textbf{\pmnum{0.120524}{0.007809}}
& \pmnum{0.137895}{0.011750} \\
& Country/State/Purpose
& \pmnum{0.137558}{0.016621}
& \textbf{\pmnum{0.126873}{0.010693}}
& \pmnum{0.147106}{0.014738} \\
& Country/State/Zone/Region
& \pmnum{0.175370}{0.007816}
& \textbf{\pmnum{0.163752}{0.005323}}
& \pmnum{0.174753}{0.010540} \\
& Country/State/Zone/Purpose
& \pmnum{0.212617}{0.016386}
& \textbf{\pmnum{0.198255}{0.008422}}
& \pmnum{0.206692}{0.011815} \\
& Country/State/Zone/Region/Purpose
& \pmnum{0.283965}{0.017953}
& \textbf{\pmnum{0.269522}{0.005509}}
& \pmnum{0.269730}{0.010016} \\

\midrule

\multirow{5}{*}{Labour}
& Overall
& \pmnum{0.011156}{0.001310}
& \textbf{\pmnum{0.009255}{0.000289}}
& \pmnum{0.010039}{0.000656} \\
& Country
& \pmnum{0.007301}{0.002955}
& \textbf{\pmnum{0.004922}{0.001230}}
& \pmnum{0.006218}{0.000072} \\
& Country/Region
& \pmnum{0.010092}{0.001056}
& \textbf{\pmnum{0.008075}{0.000064}}
& \pmnum{0.008617}{0.000649} \\
& Country/Gender/Region
& \pmnum{0.011106}{0.000907}
& \textbf{\pmnum{0.009483}{0.000389}}
& \pmnum{0.009753}{0.001032} \\
& Country/Employment/Gender/Region
& \pmnum{0.016124}{0.000589}
& \textbf{\pmnum{0.014541}{0.000538}}
& \pmnum{0.015569}{0.001145} \\

\midrule

\multirow{6}{*}{Wiki}
& Overall
& \pmnum{0.187687}{0.084901}
& \textbf{\pmnum{0.183756}{0.098082}}
& \pmnum{0.239863}{0.084162} \\
& Views
& \textbf{\pmnum{0.100068}{0.084663}}
& \pmnum{0.112071}{0.111485}
& \pmnum{0.127359}{0.093549} \\
& Views/Country
& \pmnum{0.153029}{0.084395}
& \textbf{\pmnum{0.152152}{0.105800}}
& \pmnum{0.206957}{0.081043} \\
& Views/Country/Access
& \pmnum{0.198314}{0.086575}
& \textbf{\pmnum{0.189214}{0.095652}}
& \pmnum{0.252338}{0.088766} \\
& Views/Country/Access/Agent
& \pmnum{0.201733}{0.088622}
& \textbf{\pmnum{0.192547}{0.096863}}
& \pmnum{0.256458}{0.089644} \\
& Views/Country/Access/Agent/Topic
& \pmnum{0.285289}{0.080861}
& \textbf{\pmnum{0.272796}{0.080746}}
& \pmnum{0.356206}{0.073803} \\

\bottomrule
\end{tabular}
\end{adjustbox}
\end{table*}

\subsection{Multivariate probabilistic evaluation}
\label{app:multivariate_evaluation}
\textcolor{blue}{sCRPS evaluates marginal forecast distributions for each series and forecast step.} We cannot use the Negative Log-Likelihood (NLL) because HCFM lacks a tractable predictive likelihood, and the baselines evaluated in \Cref{sec:experiments} do not all define a likelihood over the same joint object. We therefore complement our analysis with \revision{three} multivariate proper scoring rules that explicitly target spatial and temporal correlations: the Energy Score (ES) \citep{Gneiting2007}, the \revision{Spatial and Temporal} Variogram Score (VS) \citep{Scheuerer2015}. 

\paragraph{Energy Score}
Let $\mathbf{y}$ be a multivariate target vector (e.g., all series at a given hierarchy level) and let $\widetilde{\mathbf{Y}}$ be the corresponding multivariate forecast distribution with an independent copy $\widetilde{\mathbf{Y}}'$. The Energy Score with exponent 1 is defined as:
\begin{equation}
    \mathrm{ES}(\mathbf{y}, \widetilde{\mathbf{Y}}) = \mathbb{E}\|\widetilde{\mathbf{Y}} - \mathbf{y}\|_2 - \frac{1}{2}\mathbb{E}\|\widetilde{\mathbf{Y}} - \widetilde{\mathbf{Y}}'\|_2,
    \label{eq:energy_score}
\end{equation}
where $\|\cdot\|_2$ denotes the Euclidean norm.

\paragraph{Spatial Variogram Score.}
The spatial Variogram Score with exponent 0.5 is
\begin{equation}
    \mathrm{VS}^{\mathrm{spat}}_{g,\eta} = \sum_{i \in I_g} \sum_{j \in I_g} \left( |y_{i,\ell_0+\eta} - y_{j,\ell_0+\eta}|^{0.5} - \mathbb{E}\Big[|\widetilde{Y}_{i,\ell_0+\eta} - \widetilde{Y}_{j,\ell_0+\eta}|^{0.5}\Big] \right)^2.
    \label{eq:variogram_score}
\end{equation}
\revision{It compares observed and forecast differences between pairs of series at the same step, and therefore targets dependence across series.}  
Because no natural distance metric is defined between hierarchy nodes, we apply uniform weights to all pairs. 

\paragraph{Temporal variogram score.}
\textcolor{blue}{We apply the variogram score to pairs of forecast steps within each series.} For $H \ge 2$, the temporal Variogram Score with exponent 0.5 is
\begin{equation}
    \mathrm{VS}^{\mathrm{temp}}_{g} = \sum_{i \in I_g} \sum_{1 \le \eta < \eta' \le H} \left( |y_{i,\ell_0+\eta} - y_{i,\ell_0+\eta'}|^{0.5} - \mathbb{E}\Big[|\widetilde{Y}_{i,\ell_0+\eta} - \widetilde{Y}_{i,\ell_0+\eta'}|^{0.5}\Big] \right)^2,
    \label{eq:temporal_variogram_score}
\end{equation}
where the expectation is taken under the joint forecast distribution of series $i$ over the horizon. \textcolor{blue}{It compares the observed square-root absolute difference between each pair of forecast steps within a series with its expectation under the generated joint trajectories, thereby assessing pairwise temporal dependence.} As for the spatial VS, all pairs receive uniform weights.

\textcolor{blue}{We report ES and VS alongside marginal sCRPS to assess multivariate forecast quality~\citep{Scheuerer2015, Marcotte2023}. \citet{baron2025efficiently} similarly combine CRPS for marginal accuracy with variogram scores for dependence across forecast steps.} \textcolor{blue}{The expectations} are approximated using the same $K = 200$--$400$ samples used for sCRPS, and we compute \textcolor{blue}{all three scores} at every hierarchy level as well as overall. Results are reported in \Cref{tab:es_comparison,tab:vs_comparison}.

\textcolor{blue}{\paragraph{Spatial evaluation.} An HCFM variant attains the lowest mean leaf-level ES on four of five datasets and spatial VS on all five. With all levels pooled, an HCFM variant attains the lowest mean for both scores on all five datasets.} Margins are largest on \texttt{Traffic}, where the U-Net variant improves the VS by ${\sim}2\times$ over the best baseline ($2.97\mathrm{e}3 \pm 3.11\mathrm{e}3$ vs $5.94\mathrm{e}3 \pm 5.63\mathrm{e}3$) and the ES by ${\sim}2.5\times$ ($29.4 \pm 12.1$ vs $72.2 \pm 45.2$). On \texttt{Wiki} and \texttt{Labour}, HCFM is best under both scores \textcolor{blue}{at the leaf level and with all levels pooled}. On \texttt{Tourism-L}, \textcolor{blue}{the leaf-level mean differences from CLOVER are small relative to the reported across-window variability, while the pooled mean ES and VS favor HCFM-UNet} (ES $2.74\mathrm{e}3 \pm 81$ vs $3.33\mathrm{e}3 \pm 599$). \textcolor{blue}{CLOVER attains the lowest mean leaf-level ES} on \texttt{Tourism-S} ($1.60\mathrm{e}3 \pm 232$ vs $1.75\mathrm{e}3 \pm 168$), which is consistent with its Gaussian factor model explicitly parameterising bottom-level covariance.

\textcolor{blue}{\paragraph{Temporal evaluation.} An HCFM variant attains the lowest pooled mean temporal VS on \texttt{Labour}, \texttt{Traffic}, and \texttt{Wiki}, with comparable performance on \texttt{Tourism-S}; CLOVER attains the lowest mean on \texttt{Tourism-L}. At the leaf level, HCFM variants attain the lowest mean temporal VS on \texttt{Labour}, \texttt{Traffic}, and \texttt{Wiki}, while CLOVER attains the lowest mean on \texttt{Tourism-S} and \texttt{Tourism-L}. On \texttt{Traffic} ($H=7$), HCFM-UNet reduces \textcolor{blue}{mean} pooled temporal VS by approximately $69\%$ relative to CLOVER and $72\%$ relative to HierE2E (\Cref{tab:vs_comparison}), complementing the marginal accuracy results in Table 19(b) and \textcolor{blue}{supporting improved multi-step forecast quality.}}

The energy and variogram scores complement marginal sCRPS by evaluating multivariate forecast quality. The matched-backbone comparison in Table~\ref{tab:multivariate_ablation} examines the contribution of full-hierarchy dynamics.

\begin{table}[!ht]
\centering
\caption{Empirical evaluation of Energy Score. HCFM-MQCNN and
HCFM-UNet are the two backbone instantiations of our proposed model. CLOVER
and HierE2E are the next best competitive end-to-end probabilistic hierarchical baselines. Each cell reports
mean $\pm$ standard deviation across 3 rolling chained cross-validated
windows, on the raw data scale, so scores are comparable within a row but not
across rows. Lower values are better. The best method in each row is determined from the mean and shown in bold; the reported standard deviations are descriptive
and are not used as a tie-breaker.}
\label{tab:es_comparison}
\vspace{2pt}
\footnotesize
\setlength{\tabcolsep}{3pt}
\begin{tabular}{lcccc}
\toprule
Dataset & HCFM-MQCNN & HCFM-UNet & CLOVER & HierE2E \\
\midrule
\multicolumn{5}{l}{\emph{Leaf level}} \\[1pt]
Labour $(\times 10^1)$    & \textbf{4.66 $\pm$ 0.37} & 5.04 $\pm$ 0.30 & 5.07 $\pm$ 0.73 & 5.65 $\pm$ 0.91 \\
Tourism-S $(\times 10^3)$ & 1.75 $\pm$ 0.17 & 1.78 $\pm$ 0.22 & \textbf{1.60 $\pm$ 0.23} & 1.82 $\pm$ 0.30 \\
Tourism-L $(\times 10^3)$ & 0.779 $\pm$ 0.0142 & \textbf{0.749 $\pm$ 0.0168} & 0.762 $\pm$ 0.0568 & 0.866 $\pm$ 0.180 \\
Traffic $(\times 10^1)$   & 3.27 $\pm$ 0.694 & \textbf{1.03 $\pm$ 0.832} & 1.71 $\pm$ 1.44 & 2.91 $\pm$ 0.541 \\
Wiki $(\times 10^4)$      & \textbf{1.03 $\pm$ 0.792} & 1.06 $\pm$ 0.770 & 1.38 $\pm$ 0.584 & 1.83 $\pm$ 0.621 \\
\midrule
\multicolumn{5}{l}{\emph{All levels pooled}} \\[1pt]
Labour $(\times 10^2)$    & \textbf{0.945 $\pm$ 0.223} & 1.10 $\pm$ 0.127 & 1.19 $\pm$ 0.244 & 1.19 $\pm$ 0.241 \\
Tourism-S $(\times 10^3)$ & 4.68 $\pm$ 1.52 & \textbf{4.66 $\pm$ 1.11} & 4.73 $\pm$ 0.874 & 5.29 $\pm$ 1.75 \\
Tourism-L $(\times 10^3)$ & 3.12 $\pm$ 0.306 & \textbf{2.74 $\pm$ 0.081} & 3.33 $\pm$ 0.599 & 5.33 $\pm$ 2.67 \\
Traffic $(\times 10^2)$   & 1.21 $\pm$ 0.606 & \textbf{0.294 $\pm$ 0.121} & 0.722 $\pm$ 0.452 & 0.835 $\pm$ 0.262 \\
Wiki $(\times 10^4)$      & \textbf{2.59 $\pm$ 2.28} & 2.71 $\pm$ 2.24 & 3.10 $\pm$ 0.919 & 3.76 $\pm$ 0.717 \\
\bottomrule
\end{tabular}
\end{table}

\begin{table}[!ht]
\centering
\caption{\revision{Empirical evaluation of the spatial and temporal Variogram Scores (VS). The spatial VS (~\Cref{eq:variogram_score}) compares pairs of series at the same forecast step and so evaluates dependence across series. The temporal VS (~\Cref{eq:temporal_variogram_score}) compares pairs of forecast steps within each series and so evaluates dependence across the forecast horizon $H$. $^{\dagger}$\textcolor{blue}{For \texttt{Traffic}, spatial VS uses the original $H = 1$ experiment, while temporal VS uses separately trained $H = 7$ models for all four methods.}} HCFM-MQCNN and HCFM-UNet are the two backbone instantiations of our proposed model. CLOVER and HierE2E are the next best competitive end-to-end probabilistic hierarchical baselines. Each cell reports mean $\pm$ standard deviation across 3 rolling chained cross-validated windows, on the raw data scale, so scores are comparable within a row but not across rows. Lower values are better. The best method in each row is determined from the mean and shown in bold; the reported standard deviations are descriptive and are not used as a tie-breaker.}
\label{tab:vs_comparison}
\vspace{2pt}
\footnotesize
\setlength{\tabcolsep}{3pt}
\begin{tabular}{lcccc}
\toprule
Dataset & HCFM-MQCNN & HCFM-UNet & CLOVER & HierE2E \\
\midrule
\multicolumn{5}{l}{\revision{\textsc{Spatial Variogram Score}: pairs of series at the same forecast step}} \\[1pt]
\multicolumn{5}{l}{\emph{Leaf level}} \\[1pt]
Labour $(\times 10^3)$    & \textbf{1.50 $\pm$ 0.17} & 1.52 $\pm$ 0.17 & 1.56 $\pm$ 0.28 & 2.07 $\pm$ 0.49 \\
Tourism-S $(\times 10^5)$ & \textbf{1.86 $\pm$ 0.28} & 2.09 $\pm$ 0.31 & 1.90 $\pm$ 0.24 & 2.09 $\pm$ 0.30 \\
Tourism-L $(\times 10^6)$ & 5.39 $\pm$ 0.44 & \textbf{5.31 $\pm$ 0.21} & 5.33 $\pm$ 0.41 & 6.81 $\pm$ 1.80 \\
Traffic $(\times 10^4)$   & 1.24 $\pm$ 0.27 & \textbf{0.29 $\pm$ 0.30} & 0.53 $\pm$ 0.57 & 1.17 $\pm$ 0.21 \\
Wiki $(\times 10^7)$      & 1.19 $\pm$ 0.73 & \textbf{1.13 $\pm$ 0.78} & 1.69 $\pm$ 0.39 & 2.61 $\pm$ 0.53 \\
\midrule
\multicolumn{5}{l}{\emph{All levels pooled}} \\[1pt]
Labour $(\times 10^3)$    & \textbf{3.78 $\pm$ 0.63} & 4.20 $\pm$ 0.41 & 4.14 $\pm$ 1.20 & 5.99 $\pm$ 1.30 \\
Tourism-S $(\times 10^5)$ & \textbf{5.79 $\pm$ 1.30} & 6.36 $\pm$ 0.99 & 5.98 $\pm$ 0.29 & 6.65 $\pm$ 1.20 \\
Tourism-L $(\times 10^7)$ & 2.77 $\pm$ 0.42 & \textbf{2.53 $\pm$ 0.19} & 2.73 $\pm$ 0.35 & 4.50 $\pm$ 2.40 \\
Traffic $(\times 10^4)$   & 1.38 $\pm$ 0.35 & \textbf{0.30 $\pm$ 0.31} & 0.59 $\pm$ 0.56 & 1.28 $\pm$ 0.16 \\
Wiki $(\times 10^7)$      & 3.57 $\pm$ 3.00 & \textbf{3.45 $\pm$ 3.20} & 4.94 $\pm$ 1.00 & 6.36 $\pm$ 0.97 \\
\midrule[\heavyrulewidth]
\multicolumn{5}{l}{\revision{\textsc{Temporal Variogram Score}: pairs of forecast steps within each series}} \\[1pt]
\multicolumn{5}{l}{\revision{\emph{Leaf level}}} \\[1pt]
\revision{Labour, $H{=}12$ $(\times 10^3)$}   & \revision{\textbf{0.96 $\pm$ 0.06}} & \revision{1.54 $\pm$ 0.19} & \revision{1.76 $\pm$ 0.27} & \revision{1.37 $\pm$ 0.23} \\
\revision{Tourism-S, $H{=}4$ $(\times 10^4)$} & \revision{1.37 $\pm$ 0.05} & \revision{1.51 $\pm$ 0.12} & \revision{\textbf{1.26 $\pm$ 0.22}} & \revision{1.43 $\pm$ 0.23} \\
\revision{Tourism-L, $H{=}12$ $(\times 10^4)$} & \revision{8.05 $\pm$ 0.14} & \revision{7.55 $\pm$ 0.25} & \revision{\textbf{7.31 $\pm$ 0.38}} & \revision{9.26 $\pm$ 1.80} \\
\revision{Traffic$^{\dagger}$, $H{=}7$ $(\times 10^2)$} & \revision{6.14 $\pm$ 4.40} & \revision{\textbf{2.01 $\pm$ 0.65}} & \revision{6.23 $\pm$ 3.20} & \revision{6.65 $\pm$ 2.35} \\
\revision{Wiki, $H{=}7$ $(\times 10^5)$}      & \revision{2.29 $\pm$ 1.31} & \revision{\textbf{2.12 $\pm$ 1.46}} & \revision{3.09 $\pm$ 0.66} & \revision{4.35 $\pm$ 0.83} \\
\midrule
\multicolumn{5}{l}{\revision{\emph{All levels pooled}}} \\[1pt]
\revision{Labour, $H{=}12$ $(\times 10^3)$}    & \revision{\textbf{2.10 $\pm$ 0.14}} & \revision{3.86 $\pm$ 0.39} & \revision{7.44 $\pm$ 1.73} & \revision{3.92 $\pm$ 0.74} \\
\revision{Tourism-S, $H{=}4$ $(\times 10^4)$}  & \revision{\textbf{3.18 $\pm$ 0.49}} & \revision{3.37 $\pm$ 0.25} & \revision{3.20 $\pm$ 0.58} & \revision{3.36 $\pm$ 0.38} \\
\revision{Tourism-L, $H{=}12$ $(\times 10^5)$} & \revision{2.58 $\pm$ 0.04} & \revision{2.55 $\pm$ 0.10} & \revision{\textbf{2.41 $\pm$ 0.13}} & \revision{2.96 $\pm$ 0.55} \\
\revision{Traffic$^{\dagger}$, $H{=}7$ $(\times 10^3)$} & \revision{1.05 $\pm$ 0.64} & \revision{\textbf{0.28 $\pm$ 0.10}} & \revision{0.91 $\pm$ 0.43} & \revision{0.99 $\pm$ 0.33} \\
\revision{Wiki, $H{=}7$ $(\times 10^5)$}       & \revision{6.11 $\pm$ 4.40} & \revision{\textbf{5.91 $\pm$ 4.88}} & \revision{7.75 $\pm$ 2.52} & \revision{9.74 $\pm$ 2.78} \\
\bottomrule
\end{tabular}
\end{table}

\subsection{Statistical Significance Tests}
\label{app:significance_tests}
Our \textcolor{blue}{main} evaluation uses three non-overlapping windows per dataset (see \Cref{sec:experiments} for details). While necessary due to high computational cost, it is insufficient to support per-dataset significance claims. We therefore conduct formal statistical tests following standard methodology for comparing forecast performance across multiple datasets~\citep{Demsar2006}.

\textbf{Across Methods.} A Friedman test over the methods evaluated in~\Cref{tab:all_scrps_updated}, using datasets as blocks, rejects the null hypothesis of equal performance (6 methods $\times$ 6 datasets: $\chi^2 = 22.28$, $p = 0.00046$; including PERMBU-MinT on its 5 applicable datasets: $\chi^2 = 25.71$, $p = 0.0003$). HCFM-UNet ranks first with a mean rank of 1.33. CLOVER (2.33) and HierE2E (4.00) are the only competitive baselines. Because no other baseline achieves the best score on any dataset, we restrict our pairwise tests to these two alternatives.

\textbf{Pairwise Tests.} The paired analysis comprises 15 test segments: three windows each from \texttt{Labour}, \texttt{Tourism-S}, \texttt{Tourism-L}, \texttt{Traffic}, and \texttt{Wiki}. All methods share the same segments, and the HCFM variant is selected using validation sCRPS only. \Cref{tab:pairwise_tests} reports 14/15 wins against HierE2E, with a median improvement of 25\% (Holm-adjusted $p=0.0031$), and 11/15 against CLOVER, with a median improvement of 17\% (Holm-adjusted $p=0.0151$). These results describe the five-dataset subset. Segment-level $p$-values are exploratory because windows within a dataset may be dependent; individual dataset rankings are descriptive.

\begin{table}[!ht]
\centering
\caption{Paired analysis across 15 test segments from five datasets. Wilcoxon $p$-values are Holm-adjusted; within-dataset window dependence limits their interpretation.}
\label{tab:pairwise_tests}
\begin{tabular}{lcccc}
\hline
Comparison & Wins & Median improvement & W & Holm-adj $p$ \\
\hline
HCFM vs HierE2E & 14/15 & 25\% & 8 & 0.0031 \\
HCFM vs CLOVER & 11/15 & 17\% & 18 & 0.0151 \\
\hline
\end{tabular}
\end{table}

\textbf{Robustness.} In the same five-dataset subset, aggregated differences favor HCFM against both baselines on 5/5 datasets (exact one-sided sign test $p=0.031$). Table~\ref{tab:robustness_tests} reports leave-one-dataset-out segment-level tests, whose interpretation is limited by within-dataset window dependence. The $p$-values against CLOVER exceed $0.05$ when \texttt{Tourism-L} is excluded. Individual dataset rankings remain descriptive.
{\color{blue}For \texttt{Traffic} ($H=1$ day), the three main test windows forecast 29--31~Dec\ 2008 under the benchmark's sequential daily index, with scores computed over all 207 series. To broaden temporal coverage, we additionally evaluate 21 consecutive daily forecast origins (forecasting 11--31~Dec\ 2008), with one separately trained model per method and origin. \Cref{tab:traffic_extended_origins} summarizes the mean overall sCRPS across these 21 origins. HCFM-UNet achieves lower sCRPS than CLOVER on 21/21 origins and than HierE2E on 20/21 origins.}

\textcolor{blue}{We also separately train and evaluate HCFM-MQCNN, HCFM-UNet, CLOVER, and HierE2E on \texttt{Traffic} at $H=7$. Across three rolling windows, HCFM-UNet achieves the lowest mean overall sCRPS ($0.0162\pm0.0066$), approximately $58\%$ below both CLOVER and HierE2E (\Cref{tab:traffic_h7_scrps}).}

\begin{table*}[!ht]
\centering
\caption{\textcolor{blue}{\texttt{Traffic} robustness checks: performance across multiple forecast origins (left) and under an extended horizon $H{=}7$ (right). Lower sCRPS is better.}}
\label{tab:traffic_origin_vs_horizon}

\begin{subtable}[t]{0.48\textwidth}
\centering
\caption{\textcolor{blue}{Extended-origins evaluation ($H{=}1$). Mean overall sCRPS $\pm$ standard deviation across 21 daily forecast origins (forecasting 11--31 December 2008).}}
\label{tab:traffic_extended_origins}
{\color{blue}
\begin{tabular}{lc}
\toprule
Method & sCRPS \\
\midrule
HCFM-UNet & $0.0138 \pm 0.0080$ \\
HCFM-MQCNN & $0.0528 \pm 0.0357$ \\
CLOVER & $0.0315 \pm 0.0175$ \\
HierE2E & $0.0370 \pm 0.0178$ \\
\bottomrule
\end{tabular}}
\end{subtable}
\hfill
\begin{subtable}[t]{0.48\textwidth}
\centering
\caption{\textcolor{blue}{Extended horizon ($H{=}7$). Mean overall sCRPS $\pm$ standard deviation across 3 rolling chained cross-validated windows.}}
\label{tab:traffic_h7_scrps}
{\color{blue}
\begin{tabular}{lc}
\toprule
Method & sCRPS \\
\midrule
HCFM-UNet & \textbf{$0.0162 \pm 0.0066$} \\
HCFM-MQCNN & $0.0508 \pm 0.0180$ \\
CLOVER & $0.0389 \pm 0.0184$ \\
HierE2E & $0.0386 \pm 0.0119$ \\
\bottomrule
\end{tabular}}
\end{subtable}
\end{table*}

\begin{table}[ht]
\centering
\caption{Leave-one-dataset-out segment-level tests within the five-dataset analysis. Within-dataset window dependence limits the interpretation of the $p$-values.}
\label{tab:robustness_tests}
\begin{tabular}{lcccc}
\hline
Excluded & vs HierE2E (Wins) & $p$ & vs CLOVER (Wins) & $p$ \\
\hline
Tourism-S & 11/12 & 0.0049 & 9/12 & 0.0342 \\
Traffic & 11/12 & 0.0122 & 9/12 & 0.0425 \\
Labour & 11/12 & 0.0049 & 9/12 & 0.0342 \\
Tourism-L & 11/12 & 0.0093 & 8/12 & 0.0640 \\
Wiki & 12/12 & 0.0005 & 9/12 & 0.0068 \\
\hline
\end{tabular}
\end{table}
\section{Conditional Flow Matching Background}
\label{app:cfm_background}

Continuous-time flow models generate samples by integrating an ODE on a state matrix $\mathbf{X}(\tau)$,
\begin{equation}
\frac{d \mathbf{X}(\tau)}{d\tau} = \mathbf{v}_\theta(\tau, \mathbf{X}(\tau)), \qquad \tau \in [0, 1], \qquad \mathbf{X}(0) \sim p_0,
\label{eq:cfm_ode}
\end{equation}
where $p_0$ is a simple base distribution and $\mathbf{v}_\theta$ is a time-dependent vector field. Sampling is performed by numerically integrating \cref{eq:cfm_ode} from $\tau=0$ to $\tau=1$.

Flow matching trains $\mathbf{v}_\theta$ by regressing it to a target velocity along a prescribed path between endpoint samples~\citep{lipman2022flowmatching}. We use the deterministic linear bridge between endpoints. Endpoint pairs are sampled according to a coupling distribution $\pi(\mathbf{X}(0),\mathbf{X}(1))$, whose simplest instance is independent sampling, $\pi(\mathbf{X}(0),\mathbf{X}(1))=p_0(\mathbf{X}(0))\,p_1(\mathbf{X}(1))$. Given $(\mathbf{X}(0), \mathbf{X}(1))\sim\pi$, we sample $\tau \sim \mathcal{U}([0, 1])$, set $\mathbf{X}(\tau) = (1-\tau)\mathbf{X}(0) + \tau \mathbf{X}(1)$, and use the constant target velocity $\mathbf{X}(1) - \mathbf{X}(0)$. The standard squared-loss objective for this bridge is
\begin{equation}
\mathcal{L}^{(2)}_{\mathrm{FM}}(\theta)
= \mathbb{E}_{(\mathbf{X}(0),\mathbf{X}(1))\sim\pi,\,\tau}\Big[\,\big\|\mathbf{v}_\theta(\tau, \mathbf{X}(\tau)) - (\mathbf{X}(1) - \mathbf{X}(0))\big\|_F^2\,\Big],
\label{eq:cfm_fm_l2}
\end{equation}
where $\|\cdot\|_F$ is the Frobenius norm on $\mathbb{R}^{D\times L}$ and the expectation is over $(\mathbf{X}(0), \mathbf{X}(1))\sim\pi$ and $\tau \sim \mathcal{U}([0, 1])$. This objective yields a simulation-free training procedure, while sampling remains a deterministic ODE solve.

\end{document}